%% file: main.tex
\documentclass[10pt,twocolumn,letterpaper]{article}

\usepackage[pagenumbers]{cvpr}

\input{preamble}

\definecolor{cvprblue}{rgb}{0.21,0.49,0.74}
\usepackage[breaklinks,colorlinks,allcolors=cvprblue]{hyperref}

\hypersetup{pdfauthor={Yue Yu, Jingqi Liu, Yun Wang},pdftitle={What Does a Frozen Encoder Cost? A Paired, In-Domain Test of Language Adaptation on Child Head-Camera Video}}

\title{What Does a Frozen Encoder Cost?\\A Paired, In-Domain Test of Language Adaptation on Child Head-Camera Video}

\author{Yue Yu$^{1,2}$\thanks{Equal Contribution, \textsuperscript{\textdagger}Corresponding Author}%
\qquad Jingqi Liu$^{1}$\footnotemark[1]%
\qquad Yun Wang$^{1}$\textsuperscript{\textdagger}\\
$^{1}$Emory University\qquad $^{2}$University of Toronto}

\begin{document}
\maketitle
\input{sec/0_abstract}
\input{sec/1_intro}
\input{sec/2_related}
\input{sec/3_setting}
\input{sec/4_samehome}
\input{sec/5_cost}
\input{sec/6_limits}
\input{sec/7_routes}
\input{sec/8_discussion}
\label{lastmainpage}
\clearpage
\input{sec/9_llm_usage}
{
    \small
    \bibliographystyle{ieeenat_fullname}
    \bibliography{refs}
}
\clearpage
\input{supp/supp}
\label{lastpage}
\end{document}

%% file: preamble.tex
\usepackage{xspace}
\usepackage{iftex}
\ifXeTeX
  \usepackage{fontspec}
\fi
\usepackage{array}
\usepackage{multirow}
\usepackage{colortbl}
\definecolor{rowhl}{RGB}{232,243,246}
\newcommand{\hl}{\rowcolor{rowhl}}
\makeatletter
\def\f@stripplus#1#2\relax{\ifx#1+#2\else#1#2\fi}
\newcommand{\unsigned}[1]{\expandafter\f@stripplus#1\relax}
\makeatother
\input{names}

\input{numbers}

%% file: names.tex
\newcommand{\SameHome}{\textsc{SameHome}\xspace}
\newcommand{\Seen}{\textsc{SameHome-Seen}\xspace}
\newcommand{\NewSplit}{\textsc{SameHome-New}\xspace}
\newcommand{\ChildB}{Child-B\xspace}
\newcommand{\ChildL}{Child-L\xspace}
\newcommand{\WebB}{Web-B\xspace}
\newcommand{\WebL}{Web-L\xspace}
\newcommand{\ChildBho}{Child-B$^\dagger$\xspace}
\newcommand{\stdreadout}{standard readout\xspace}
\newcommand{\strongreadout}{strong readout\xspace}
\newcommand{\frozenctl}{frozen control\xspace}
\newcommand{\judge}{referential judge\xspace}
\newcommand{\verifier}{verifier\xspace}

%% file: numbers.tex
\newcommand{\accAuditAllLoraStrongChildBNewFourSc}{66.4}
\newcommand{\accAuditAllLoraStrongChildBSeenTwoSc}{88.4}
\newcommand{\accAuditAllLoraStrongWebBNewFourSc}{83.3}
\newcommand{\accAuditAllLoraStrongWebBSeenTwoSc}{97.4}
\newcommand{\accAuditAllStdChildBNewFourSc}{47.3}
\newcommand{\accAuditAllStdChildBSeenTwoSc}{75.4}
\newcommand{\accAuditAllStdWebBNewFourSc}{56.2}
\newcommand{\accAuditAllStdWebBSeenTwoSc}{85.1}
\newcommand{\accAuditAllStdWebLNewFourSc}{65.1}
\newcommand{\accAuditAllStdWebLSeenTwoSc}{87.3}
\newcommand{\accAuditAllStrongFrozenChildBNewFourSc}{57.6}
\newcommand{\accAuditAllStrongFrozenChildBSeenTwoSc}{82.3}
\newcommand{\accAuditAllStrongFrozenWebBNewFourSc}{74.1}
\newcommand{\accAuditAllStrongFrozenWebBSeenTwoSc}{90.8}
\newcommand{\accAuditAllZsClipNewFourSc}{62.2}
\newcommand{\accAuditAllZsClipSeenTwoSc}{80.0}
\newcommand{\accAuditAllZsPeNewFourSc}{84.7}
\newcommand{\accAuditAllZsPeSeenTwoSc}{96.2}
\newcommand{\accAuditAllZsSiglipNewFourSc}{89.8}
\newcommand{\accAuditAllZsSiglipSeenTwoSc}{97.2}
\newcommand{\accAuditBothLoraStrongChildBNewFourSc}{68.7}
\newcommand{\accAuditBothLoraStrongChildBSeenTwoSc}{90.7}
\newcommand{\accAuditBothLoraStrongWebBNewFourSc}{85.9}
\newcommand{\accAuditBothLoraStrongWebBSeenTwoSc}{97.8}
\newcommand{\accAuditBothStdChildBNewFourSc}{46.7}
\newcommand{\accAuditBothStdChildBSeenTwoSc}{76.9}
\newcommand{\accAuditBothStdWebBNewFourSc}{55.3}
\newcommand{\accAuditBothStdWebBSeenTwoSc}{88.8}
\newcommand{\accAuditBothStdWebLNewFourSc}{66.1}
\newcommand{\accAuditBothStdWebLSeenTwoSc}{89.6}
\newcommand{\accAuditBothStrongFrozenChildBNewFourSc}{58.3}
\newcommand{\accAuditBothStrongFrozenChildBSeenTwoSc}{84.4}
\newcommand{\accAuditBothStrongFrozenWebBNewFourSc}{75.8}
\newcommand{\accAuditBothStrongFrozenWebBSeenTwoSc}{95.4}
\newcommand{\accAuditBothZsClipNewFourSc}{61.6}
\newcommand{\accAuditBothZsClipSeenTwoSc}{82.6}
\newcommand{\accAuditBothZsPeNewFourSc}{86.2}
\newcommand{\accAuditBothZsPeSeenTwoSc}{97.3}
\newcommand{\accAuditBothZsSiglipNewFourSc}{90.6}
\newcommand{\accAuditBothZsSiglipSeenTwoSc}{98.2}
\newcommand{\accAuditInvalidLoraStrongChildBNewFourSc}{53.5}
\newcommand{\accAuditInvalidLoraStrongChildBSeenTwoSc}{81.6}
\newcommand{\accAuditInvalidLoraStrongWebBNewFourSc}{68.8}
\newcommand{\accAuditInvalidLoraStrongWebBSeenTwoSc}{96.5}
\newcommand{\accAuditInvalidStdChildBNewFourSc}{51.1}
\newcommand{\accAuditInvalidStdChildBSeenTwoSc}{71.1}
\newcommand{\accAuditInvalidStdWebBNewFourSc}{60.9}
\newcommand{\accAuditInvalidStdWebBSeenTwoSc}{74.0}
\newcommand{\accAuditInvalidStdWebLNewFourSc}{59.2}
\newcommand{\accAuditInvalidStdWebLSeenTwoSc}{80.6}
\newcommand{\accAuditInvalidStrongFrozenChildBNewFourSc}{53.5}
\newcommand{\accAuditInvalidStrongFrozenChildBSeenTwoSc}{76.2}
\newcommand{\accAuditInvalidStrongFrozenWebBNewFourSc}{64.9}
\newcommand{\accAuditInvalidStrongFrozenWebBSeenTwoSc}{77.2}
\newcommand{\accAuditInvalidZsClipNewFourSc}{65.2}
\newcommand{\accAuditInvalidZsClipSeenTwoSc}{72.4}
\newcommand{\accAuditInvalidZsPeNewFourSc}{76.1}
\newcommand{\accAuditInvalidZsPeSeenTwoSc}{92.8}
\newcommand{\accAuditInvalidZsSiglipNewFourSc}{85.9}
\newcommand{\accAuditInvalidZsSiglipSeenTwoSc}{94.1}
\newcommand{\accConfirmedLoraStrongChildBNewFourSc}{64.3}
\newcommand{\accConfirmedStrongFrozenChildBNewFourSc}{60.5}
\newcommand{\accFrozenAllPairsStdNew}{48.7}
\newcommand{\accFrozenAllPairsStdSeen}{75.8}
\newcommand{\accFrozenClipStdNew}{45.4}
\newcommand{\accFrozenClipStdSeen}{74.1}
\newcommand{\accFrozenOneJudgeStdNew}{45.8}
\newcommand{\accFrozenOneJudgeStdSeen}{75.7}
\newcommand{\accFrozenTrankStdNew}{37.2}
\newcommand{\accFrozenTrankStdSeen}{69.9}
\newcommand{\accFrozenTwoJudgeStdNew}{47.0}
\newcommand{\accFrozenTwoJudgeStdSeen}{76.7}
\newcommand{\accFrozenTwoJudgeStrongNew}{57.3}
\newcommand{\accFrozenTwoJudgeStrongSeen}{82.0}
\newcommand{\accFrozenWebTwoJudgeStdNew}{65.5}
\newcommand{\accFrozenWebTwoJudgeStdSeen}{87.6}
\newcommand{\accFrozenWebTwoJudgeStrongNew}{73.5}
\newcommand{\accFrozenWebTwoJudgeStrongSeen}{92.3}
\newcommand{\accHoFrozenStdKonkle}{35.8}
\newcommand{\accHoFrozenStdNewFourSc}{40.1}
\newcommand{\accHoFrozenStdSeenTwoSc}{74.8}
\newcommand{\accHoFrozenStdSelectedKonkle}{48.0}
\newcommand{\accHoFrozenStdSelectedNewFourSc}{45.6}
\newcommand{\accHoFrozenStdSelectedSeenTwoSc}{77.0}
\newcommand{\accHoFrozenStrongKonkle}{51.4}
\newcommand{\accHoFrozenStrongNewFourSc}{56.3}
\newcommand{\accHoFrozenStrongSeenTwoSc}{81.6}
\newcommand{\accHoLoraStdKonkle}{50.7}
\newcommand{\accHoLoraStdNewFourSc}{53.4}
\newcommand{\accHoLoraStdSeenTwoSc}{83.5}
\newcommand{\accHoLoraStrongKonkle}{51.4}
\newcommand{\accHoLoraStrongNewFourSc}{63.7}
\newcommand{\accHoLoraStrongSeenTwoSc}{88.5}
\newcommand{\accHomeLovoChildBFour}{38.4}
\newcommand{\accHomeLovoChildBTwo}{63.7}
\newcommand{\accHomeLovoChildLFour}{38.4}
\newcommand{\accHomeLovoChildLTwo}{63.7}
\newcommand{\accHomeLovoWebBFour}{37.2}
\newcommand{\accHomeLovoWebBTwo}{62.4}
\newcommand{\accHomeLovoWebLFour}{37.9}
\newcommand{\accHomeLovoWebLTwo}{62.5}
\newcommand{\accHomeOnlyChildBNewFourPool}{25.4}
\newcommand{\accHomeOnlyChildBSeenFourPool}{41.3}
\newcommand{\accHomeOnlyChildLSeenFourPool}{41.3}
\newcommand{\accHomeOnlyWebLNewFourPool}{31.0}
\newcommand{\accHomeOnlyWebLSeenFourPool}{41.6}
\newcommand{\accHomeXvChildBFour}{40.7}
\newcommand{\accHomeXvChildLFour}{40.8}
\newcommand{\accHomeXvWebBFour}{40.3}
\newcommand{\accHomeXvWebLFour}{40.8}
\newcommand{\accKonkleHoPublicMeasured}{37.6}
\newcommand{\accKonkleHoStd}{35.8}
\newcommand{\accKonkleHoStdSeedOne}{35.5}
\newcommand{\accKonkleHoStdSeedZero}{36.2}
\newcommand{\accKonkleOneNNHo}{76.7}
\newcommand{\accKonkleOneNNPubChild}{76.3}
\newcommand{\accKonkleOneNNPubWeb}{99.1}
\newcommand{\accKonkleRegisteredRef}{37.6}
\newcommand{\accKonkleSslPublicGate}{33.8}
\newcommand{\accKonkleSslRefStrong}{38.1}
\newcommand{\accKonkleSslSensLargeStrong}{35.3}
\newcommand{\accKonkleSslStockGate}{34.1}
\newcommand{\accKonkleSslStockStrong}{49.7}
\newcommand{\accKonkleZsClip}{99.3}
\newcommand{\accLevelLoraChildBSeedsZeroToTwoNewFourSc}{63.8}
\newcommand{\accLevelLoraChildBSeedsZeroToTwoNewTwoSc}{81.5}
\newcommand{\accLevelLoraChildBSeedsZeroToTwoSeenFourSc}{77.8}
\newcommand{\accLevelLoraChildBSeedsZeroToTwoSeenTwoSc}{89.1}
\newcommand{\accLevelLoraWebBSeedsZeroToTwoNewFourSc}{83.9}
\newcommand{\accLevelLoraWebBSeedsZeroToTwoNewTwoSc}{92.0}
\newcommand{\accLevelLoraWebBSeedsZeroToTwoSeenFourSc}{93.1}
\newcommand{\accLevelLoraWebBSeedsZeroToTwoSeenTwoSc}{96.5}
\newcommand{\accLevelStrongChildBSeedsZeroToTwoNewFourSc}{57.4}
\newcommand{\accLevelStrongChildBSeedsZeroToTwoNewTwoSc}{76.5}
\newcommand{\accLevelStrongChildBSeedsZeroToTwoSeenFourSc}{65.4}
\newcommand{\accLevelStrongChildBSeedsZeroToTwoSeenTwoSc}{82.0}
\newcommand{\accLevelStrongWebBSeedsZeroToTwoNewFourSc}{73.5}
\newcommand{\accLevelStrongWebBSeedsZeroToTwoNewTwoSc}{86.8}
\newcommand{\accLevelStrongWebBSeedsZeroToTwoSeenFourSc}{84.0}
\newcommand{\accLevelStrongWebBSeedsZeroToTwoSeenTwoSc}{92.3}
\newcommand{\accLineHoAccept}{34.6}
\newcommand{\accLineHoStop}{32.6}
\newcommand{\accLoraAllPairsStdNew}{51.1}
\newcommand{\accLoraAllPairsStdSeen}{78.2}
\newcommand{\accLoraClipStdNew}{47.0}
\newcommand{\accLoraClipStdSeen}{77.5}
\newcommand{\accLoraOneJudgeStdNew}{51.4}
\newcommand{\accLoraOneJudgeStdSeen}{82.6}
\newcommand{\accLoraTrankStdNew}{38.5}
\newcommand{\accLoraTrankStdSeen}{71.4}
\newcommand{\accLoraTwoJudgeStdNew}{54.4}
\newcommand{\accLoraTwoJudgeStdSeen}{83.3}
\newcommand{\accLoraTwoJudgeStrongNew}{63.9}
\newcommand{\accLoraTwoJudgeStrongSeen}{89.0}
\newcommand{\accLoraWebTwoJudgeStdNew}{77.2}
\newcommand{\accLoraWebTwoJudgeStdSeen}{94.1}
\newcommand{\accLoraWebTwoJudgeStrongNew}{83.9}
\newcommand{\accLoraWebTwoJudgeStrongSeen}{96.5}
\newcommand{\accPfxStdFrozenChildBNoSharedNewFourSc}{40.9}
\newcommand{\accPfxStdFrozenChildBSharedNewFourSc}{42.3}
\newcommand{\accPfxStrongFrozenChildBNoSharedNewFourSc}{59.6}
\newcommand{\accPfxStrongFrozenChildBSharedNewFourSc}{56.0}
\newcommand{\accProbeOneNNOrigChildBKonkle}{76.3}
\newcommand{\accProbeOneNNOrigWebBKonkle}{99.1}
\newcommand{\accProbeOneNNTunedChildBKonkle}{75.5}
\newcommand{\accProbeOneNNTunedWebBKonkle}{99.3}
\newcommand{\accProbeProtoOrigChildBNew}{53.0}
\newcommand{\accProbeProtoOrigChildBSeen}{75.7}
\newcommand{\accProbeProtoOrigWebBNew}{50.4}
\newcommand{\accProbeProtoOrigWebBSeen}{67.2}
\newcommand{\accProbeProtoTunedChildBNew}{66.2}
\newcommand{\accProbeProtoTunedChildBSeen}{89.5}
\newcommand{\accProbeProtoTunedWebBNew}{78.7}
\newcommand{\accProbeProtoTunedWebBSeen}{93.6}
\newcommand{\accSslPostHocStockNewFourSc}{62.1}
\newcommand{\accSslPostHocStockSeenTwoSc}{87.0}
\newcommand{\accSslRefStrongNewFourSc}{40.2}
\newcommand{\accSslRefStrongSeenTwoSc}{72.9}
\newcommand{\accSslSensLargeStrongNewFourSc}{36.3}
\newcommand{\accSslSensLargeStrongSeenTwoSc}{69.4}
\newcommand{\accSslStockStrongNewFourSc}{55.8}
\newcommand{\accSslStockStrongSeenTwoSc}{80.2}
\newcommand{\accStdChildBKonkle}{37.6}
\newcommand{\accStdChildBNewFourPool}{40.0}
\newcommand{\accStdChildBNewFourSc}{41.8}
\newcommand{\accStdChildBSeenFourPool}{59.9}
\newcommand{\accStdChildBSeenFourSc}{55.2}
\newcommand{\accStdChildBSeenTwoSc}{75.3}
\newcommand{\accStdChildLKonkle}{37.3}
\newcommand{\accStdChildLNewFourPool}{40.5}
\newcommand{\accStdChildLNewFourSc}{40.5}
\newcommand{\accStdChildLSeenFourPool}{58.9}
\newcommand{\accStdChildLSeenFourSc}{54.8}
\newcommand{\accStdChildLSeenTwoSc}{74.6}
\newcommand{\accStdWebBKonkle}{66.8}
\newcommand{\accStdWebBNewFourPool}{54.6}
\newcommand{\accStdWebBNewFourSc}{55.6}
\newcommand{\accStdWebBSeenFourPool}{72.1}
\newcommand{\accStdWebBSeenFourSc}{69.3}
\newcommand{\accStdWebBSeenTwoSc}{84.4}
\newcommand{\accStdWebLKonkle}{76.7}
\newcommand{\accStdWebLNewFourPool}{62.0}
\newcommand{\accStdWebLNewFourSc}{62.8}
\newcommand{\accStdWebLSeenFourPool}{77.6}
\newcommand{\accStdWebLSeenFourSc}{76.2}
\newcommand{\accStdWebLSeenTwoSc}{87.8}
\newcommand{\accTopZsClipNewFourSc}{58.2}
\newcommand{\accTopZsClipSeenFourSc}{69.7}
\newcommand{\accTopZsClipSeenTwoSc}{83.6}
\newcommand{\accTopZsPeNewFourSc}{82.0}
\newcommand{\accTopZsPeSeenFourSc}{92.5}
\newcommand{\accTopZsPeSeenTwoSc}{96.7}
\newcommand{\accTopZsSiglipNewFourSc}{87.5}
\newcommand{\accTopZsSiglipSeenFourSc}{93.9}
\newcommand{\accTopZsSiglipSeenTwoSc}{97.1}

\newcommand{\auditKappaA}{0.37}
\newcommand{\auditKappaB}{0.46}
\newcommand{\auditRawNewFourA}{0.89}
\newcommand{\auditRawNewFourB}{0.91}
\newcommand{\auditRawSeenFourA}{0.72}
\newcommand{\auditRawSeenFourB}{0.75}
\newcommand{\auditRawSeenTwoA}{0.81}
\newcommand{\auditRawSeenTwoB}{0.85}
\newcommand{\ciAccHomeOnlyChildBNewFourPool}{[21.5, 28.9]}
\newcommand{\ciAccHomeOnlyChildBSeenFourPool}{[36.4, 47.0]}
\newcommand{\ciAccHomeOnlyWebLNewFourPool}{[25.6, 35.2]}
\newcommand{\ciAccKonkleZsClip}{[98.7, 99.8]}
\newcommand{\ciAccLevelLoraChildBSeedsZeroToTwoNewFourSc}{[61.5, 65.8]}
\newcommand{\ciAccLevelLoraChildBSeedsZeroToTwoNewTwoSc}{[79.2, 83.3]}
\newcommand{\ciAccLevelLoraChildBSeedsZeroToTwoSeenFourSc}{[75.3, 79.4]}
\newcommand{\ciAccLevelLoraChildBSeedsZeroToTwoSeenTwoSc}{[87.7, 90.1]}
\newcommand{\ciAccLevelLoraWebBSeedsZeroToTwoNewFourSc}{[82.3, 85.3]}
\newcommand{\ciAccLevelLoraWebBSeedsZeroToTwoNewTwoSc}{[90.9, 93.0]}
\newcommand{\ciAccLevelLoraWebBSeedsZeroToTwoSeenFourSc}{[91.2, 94.3]}
\newcommand{\ciAccLevelLoraWebBSeedsZeroToTwoSeenTwoSc}{[95.3, 97.3]}
\newcommand{\ciAccLevelStrongChildBSeedsZeroToTwoNewFourSc}{[55.1, 59.9]}
\newcommand{\ciAccLevelStrongChildBSeedsZeroToTwoNewTwoSc}{[74.8, 78.1]}
\newcommand{\ciAccLevelStrongChildBSeedsZeroToTwoSeenFourSc}{[61.5, 68.7]}
\newcommand{\ciAccLevelStrongChildBSeedsZeroToTwoSeenTwoSc}{[79.5, 83.8]}
\newcommand{\ciAccLevelStrongWebBSeedsZeroToTwoNewFourSc}{[72.1, 74.8]}
\newcommand{\ciAccLevelStrongWebBSeedsZeroToTwoNewTwoSc}{[85.5, 87.9]}
\newcommand{\ciAccLevelStrongWebBSeedsZeroToTwoSeenFourSc}{[81.6, 85.4]}
\newcommand{\ciAccLevelStrongWebBSeedsZeroToTwoSeenTwoSc}{[90.7, 93.2]}
\newcommand{\ciDecompCumulativeChildBKonkle}{[10.6, 21.6]}
\newcommand{\ciDecompCumulativeChildBNewFourSc}{[18.9, 24.7]}
\newcommand{\ciDecompCumulativeChildBNewTwoSc}{[14.0, 19.6]}
\newcommand{\ciDecompCumulativeChildBSeenTwoSc}{[11.8, 16.1]}
\newcommand{\ciDecompCumulativeWebBKonkle}{[17.3, 29.4]}
\newcommand{\ciDecompCumulativeWebBNewFourSc}{[25.6, 31.1]}
\newcommand{\ciDecompCumulativeWebBNewTwoSc}{[15.0, 18.7]}
\newcommand{\ciDecompCumulativeWebBSeenTwoSc}{[10.5, 14.2]}
\newcommand{\ciDecompFourLoraChildBKonkle}{[$-$1.9, 6.8]}
\newcommand{\ciDecompFourLoraChildBNewFourSc}{[3.8, 8.9]}
\newcommand{\ciDecompFourLoraChildBSeenTwoSc}{[5.7, 8.7]}
\newcommand{\ciDecompFourLoraWebBKonkle}{[3.6, 9.0]}
\newcommand{\ciDecompFourLoraWebBNewFourSc}{[8.9, 12.1]}
\newcommand{\ciDecompFourLoraWebBSeenTwoSc}{[3.4, 5.2]}
\newcommand{\ciDecompOneLengthChildBKonkle}{[$-$4.5, 4.6]}
\newcommand{\ciDecompOneLengthChildBNewFourSc}{[4.7, 9.3]}
\newcommand{\ciDecompOneLengthChildBSeenTwoSc}{[$-$0.8, 2.1]}
\newcommand{\ciDecompOneTwoCombinedWebBKonkle}{[11.8, 22.0]}
\newcommand{\ciDecompOneTwoCombinedWebBNewFourSc}{[7.4, 12.6]}
\newcommand{\ciDecompOneTwoCombinedWebBSeenTwoSc}{[2.0, 4.4]}
\newcommand{\ciDecompThreeCellsChildBNewFourSc}{[8.4, 11.9]}
\newcommand{\ciDecompThreeCellsChildBSeenTwoSc}{[3.4, 6.6]}
\newcommand{\ciDecompThreeFormChildBNewFourSc}{[0.5, 2.9]}
\newcommand{\ciDecompThreeFormChildBSeenTwoSc}{[$-$0.1, 1.4]}
\newcommand{\ciDecompThreeInterChildBNewFourSc}{[$-$2.0, 1.1]}
\newcommand{\ciDecompThreeInterChildBSeenTwoSc}{[0.2, 3.0]}
\newcommand{\ciDecompThreeRecipeChildBNewFourSc}{[6.9, 11.0]}
\newcommand{\ciDecompThreeRecipeChildBSeenTwoSc}{[1.6, 3.9]}
\newcommand{\ciDecompThreeStrongChildBKonkle}{[$-$0.7, 7.6]}
\newcommand{\ciDecompThreeStrongChildBNewFourSc}{[8.2, 12.1]}
\newcommand{\ciDecompThreeStrongChildBSeenTwoSc}{[3.8, 7.1]}
\newcommand{\ciDecompThreeStrongWebBKonkle}{[$-$2.5, 2.8]}
\newcommand{\ciDecompThreeStrongWebBNewFourSc}{[6.9, 8.9]}
\newcommand{\ciDecompThreeStrongWebBSeenTwoSc}{[3.6, 5.9]}
\newcommand{\ciDecompTwoSelectChildBKonkle}{[4.8, 15.7]}
\newcommand{\ciDecompTwoSelectChildBNewFourSc}{[$-$3.9, 0.9]}
\newcommand{\ciDecompTwoSelectChildBSeenTwoSc}{[$-$1.2, 2.6]}
\newcommand{\ciDidAuditAllStdNewFourSc}{[$-$16.1, 0.3]}
\newcommand{\ciDidAuditAllStdSeenTwoSc}{[$-$7.4, $-$0.1]}
\newcommand{\ciDidAuditAllStrongNewFourSc}{[$-$6.4, 6.0]}
\newcommand{\ciDidAuditAllStrongSeenTwoSc}{[$-$3.2, 1.6]}
\newcommand{\ciDidAuditBothStdNewFourSc}{[$-$15.6, 0.8]}
\newcommand{\ciDidAuditBothStdSeenTwoSc}{[$-$1.3, 5.5]}
\newcommand{\ciDidAuditBothStrongNewFourSc}{[$-$5.3, 6.5]}
\newcommand{\ciDidAuditBothStrongSeenTwoSc}{[0.3, 7.4]}
\newcommand{\ciDidAuditInvalidStdNewFourSc}{[$-$22.7, 2.8]}
\newcommand{\ciDidAuditInvalidStdSeenTwoSc}{[$-$35.9, $-$7.8]}
\newcommand{\ciDidAuditInvalidStrongNewFourSc}{[$-$15.5, 7.5]}
\newcommand{\ciDidAuditInvalidStrongSeenTwoSc}{[$-$26.6, $-$6.0]}
\newcommand{\ciDiffProtoHoMinusPubChildNewFourSc}{[$-$3.3, 0.7]}
\newcommand{\ciDiffProtoHoMinusPubChildNewTwoSc}{[$-$1.9, 1.7]}
\newcommand{\ciDiffProtoHoMinusPubChildSeenFourSc}{[$-$2.2, $-$0.4]}
\newcommand{\ciDiffProtoHoMinusPubChildSeenTwoSc}{[$-$2.8, $-$0.6]}
\newcommand{\ciDiffProtoTIntTunedWebMinusPubChildNewFourSc}{[8.8, 14.6]}
\newcommand{\ciDiffProtoTIntTunedWebMinusPubChildNewTwoSc}{[3.0, 7.7]}
\newcommand{\ciDiffProtoTIntTunedWebMinusPubChildSeenFourSc}{[5.1, 13.2]}
\newcommand{\ciDiffProtoTIntTunedWebMinusPubChildSeenTwoSc}{[1.8, 5.8]}
\newcommand{\ciDiffProtoTIntWebMinusPubChildNewFourSc}{[$-$5.3, 0.8]}
\newcommand{\ciDiffProtoTIntWebMinusPubChildNewTwoSc}{[$-$2.5, 1.8]}
\newcommand{\ciDiffProtoTIntWebMinusPubChildSeenFourSc}{[$-$15.1, $-$7.3]}
\newcommand{\ciDiffProtoTIntWebMinusPubChildSeenTwoSc}{[$-$12.4, $-$5.3]}
\newcommand{\ciDiffProtoTunedWebMinusPubChildNewFourSc}{[10.6, 14.3]}
\newcommand{\ciDiffProtoTunedWebMinusPubChildNewTwoSc}{[4.4, 7.3]}
\newcommand{\ciDiffProtoTunedWebMinusPubChildSeenFourSc}{[5.5, 12.2]}
\newcommand{\ciDiffProtoTunedWebMinusPubChildSeenTwoSc}{[2.0, 5.8]}
\newcommand{\ciDiffProtoWebMinusHoNewFourSc}{[$-$3.3, 1.0]}
\newcommand{\ciDiffProtoWebMinusHoNewTwoSc}{[$-$2.1, 1.1]}
\newcommand{\ciDiffProtoWebMinusHoSeenFourSc}{[$-$14.2, $-$5.3]}
\newcommand{\ciDiffProtoWebMinusHoSeenTwoSc}{[$-$10.1, $-$4.1]}
\newcommand{\ciDiffProtoWebMinusPubChildNewFourSc}{[$-$4.6, $-$0.7]}
\newcommand{\ciDiffProtoWebMinusPubChildNewTwoSc}{[$-$2.1, 0.9]}
\newcommand{\ciDiffProtoWebMinusPubChildSeenFourSc}{[$-$15.5, $-$6.5]}
\newcommand{\ciDiffProtoWebMinusPubChildSeenTwoSc}{[$-$11.3, $-$6.1]}
\newcommand{\ciDiffPubHoFrozenStdNewFourSc}{[$-$1.1, 4.5]}
\newcommand{\ciDiffPubHoFrozenStdSeenTwoSc}{[$-$1.0, 1.7]}
\newcommand{\ciDiffPubHoFrozenStdSelectedNewFourSc}{[$-$0.6, 3.5]}
\newcommand{\ciDiffPubHoFrozenStdSelectedSeenTwoSc}{[$-$1.4, 1.2]}
\newcommand{\ciDiffPubHoFrozenStrongNewFourSc}{[$-$0.8, 2.4]}
\newcommand{\ciDiffPubHoFrozenStrongSeenTwoSc}{[$-$0.7, 1.1]}
\newcommand{\ciDiffSslDOneStdNewFourSc}{[$-$10.2, $-$4.3]}
\newcommand{\ciDiffSslDOneStdSeenTwoSc}{[$-$5.3, $-$1.0]}
\newcommand{\ciDiffSslDOneStdSelectedNewFourSc}{[$-$13.2, $-$6.4]}
\newcommand{\ciDiffSslDOneStdSelectedSeenTwoSc}{[$-$9.6, $-$5.4]}
\newcommand{\ciDiffSslDOneStrongNewFourSc}{[$-$18.3, $-$13.1]}
\newcommand{\ciDiffSslDOneStrongSeenTwoSc}{[$-$9.7, $-$5.0]}
\newcommand{\ciDiffSslDThreeStrongNewFourSc}{[$-$26.7, $-$19.9]}
\newcommand{\ciDiffSslDThreeStrongSeenTwoSc}{[$-$19.7, $-$13.8]}
\newcommand{\ciDiffSslDTwoStrongNewFourSc}{[$-$25.3, $-$18.2]}
\newcommand{\ciDiffSslDTwoStrongSeenTwoSc}{[$-$17.0, $-$11.5]}
\newcommand{\ciDiffSslDTwoVsLoraArmStrongNewFourSc}{[$-$24.6, $-$19.8]}
\newcommand{\ciDiffSslDTwoVsLoraArmStrongSeenTwoSc}{[$-$17.6, $-$13.2]}
\newcommand{\ciDiffSslProtoNewFourSc}{[$-$7.3, $-$5.0]}
\newcommand{\ciDiffSslProtoSeenTwoSc}{[0.0, 4.3]}
\newcommand{\ciDiffSslSensLargeStrongNewFourSc}{[$-$23.0, $-$17.0]}
\newcommand{\ciDiffSslSensLargeStrongSeenTwoSc}{[$-$12.9, $-$9.4]}
\newcommand{\ciDiffSslStockPublicStrongNewFourSc}{[$-$2.7, 1.5]}
\newcommand{\ciDiffSslStockPublicStrongSeenTwoSc}{[$-$0.4, 1.7]}
\newcommand{\ciExcessHomeLovoChildBFour}{[8.3, 19.3]}
\newcommand{\ciExcessNullPermChildB}{[$-$0.9, 1.3]}
\newcommand{\ciExcessNullPermWebB}{[$-$1.0, 1.4]}
\newcommand{\ciExcessNullShufChildB}{[$-$2.5, 4.2]}
\newcommand{\ciExcessNullShufWebB}{[$-$3.0, 2.5]}
\newcommand{\ciExcessPfxHomeStdChildBDeltaNewFourPool}{[$-$7.4, 7.2]}
\newcommand{\ciGainAllPairsStdNew}{[1.5, 3.1]}
\newcommand{\ciGainAllPairsStdSeen}{[1.4, 3.2]}
\newcommand{\ciGainAuditBothStdChildBNewFourSc}{[2.3, 11.2]}
\newcommand{\ciGainAuditBothStdChildBSeenTwoSc}{[2.9, 9.8]}
\newcommand{\ciGainAuditBothStdWebBNewFourSc}{[8.6, 21.2]}
\newcommand{\ciGainAuditBothStdWebBSeenTwoSc}{[1.7, 6.7]}
\newcommand{\ciGainAuditBothStrongChildBNewFourSc}{[7.8, 13.1]}
\newcommand{\ciGainAuditBothStrongChildBSeenTwoSc}{[3.0, 9.6]}
\newcommand{\ciGainAuditBothStrongWebBNewFourSc}{[5.8, 14.9]}
\newcommand{\ciGainAuditBothStrongWebBSeenTwoSc}{[0.4, 4.2]}
\newcommand{\ciGainAuditInvalidStdChildBNewFourSc}{[$-$4.6, 10.4]}
\newcommand{\ciGainAuditInvalidStdChildBSeenTwoSc}{[$-$9.1, 4.5]}
\newcommand{\ciGainAuditInvalidStdWebBNewFourSc}{[4.7, 22.8]}
\newcommand{\ciGainAuditInvalidStdWebBSeenTwoSc}{[8.9, 30.7]}
\newcommand{\ciGainAuditInvalidStrongChildBNewFourSc}{[$-$6.1, 7.0]}
\newcommand{\ciGainAuditInvalidStrongChildBSeenTwoSc}{[1.3, 11.8]}
\newcommand{\ciGainAuditInvalidStrongWebBNewFourSc}{[$-$5.5, 15.4]}
\newcommand{\ciGainAuditInvalidStrongWebBSeenTwoSc}{[10.5, 32.3]}
\newcommand{\ciGainChildWtStdChildBNewFourSc}{[5.1, 8.1]}
\newcommand{\ciGainChildWtStdChildBSeenTwoSc}{[4.8, 9.9]}
\newcommand{\ciGainChildWtStdWebBNewFourSc}{[9.7, 13.3]}
\newcommand{\ciGainChildWtStdWebBSeenTwoSc}{[6.6, 10.5]}
\newcommand{\ciGainChildWtStrongChildBNewFourSc}{[2.2, 7.7]}
\newcommand{\ciGainChildWtStrongChildBNewNoSharedFourSc}{[$-$1.8, 4.3]}
\newcommand{\ciGainChildWtStrongChildBNewSharedFourSc}{[6.3, 11.1]}
\newcommand{\ciGainChildWtStrongChildBSeenTwoSc}{[5.1, 9.3]}
\newcommand{\ciGainChildWtStrongWebBNewFourSc}{[8.4, 12.2]}
\newcommand{\ciGainChildWtStrongWebBSeenTwoSc}{[4.1, 8.5]}
\newcommand{\ciGainClipStdNew}{[$-$0.3, 3.2]}
\newcommand{\ciGainClipStdSeen}{[2.1, 5.3]}

\newcommand{\ciGainConfirmedStdChildBNewFourSc}{[3.5, 13.4]}
\newcommand{\ciGainConfirmedStdWebBNewFourSc}{[8.1, 20.6]}
\newcommand{\ciGainConfirmedStrongChildBNewFourSc}{[$-$0.6, 8.2]}
\newcommand{\ciGainConfirmedStrongWebBNewFourSc}{[5.6, 24.7]}
\newcommand{\ciGainDiagHomeCenteringChildBNew}{[$-$0.9, 0.8]}
\newcommand{\ciGainDiagHomeCenteringChildBSeen}{[$-$1.8, 0.0]}
\newcommand{\ciGainDiagHomeCenteringWebBNew}{[$-$1.1, 0.7]}
\newcommand{\ciGainDiagHomeCenteringWebBSeen}{[$-$0.9, 0.1]}
\newcommand{\ciGainDiagLinearMapChildBNew}{[$-$1.4, 3.4]}
\newcommand{\ciGainDiagLinearMapChildBSeen}{[$-$0.8, 1.3]}
\newcommand{\ciGainDiagObjectCropsChildBNew}{[$-$3.4, 0.4]}
\newcommand{\ciGainDiagObjectCropsChildBSeen}{[$-$6.3, $-$1.5]}
\newcommand{\ciGainDiagObjectCropsWebBNew}{[$-$7.6, $-$1.3]}
\newcommand{\ciGainDiagObjectCropsWebBSeen}{[$-$5.6, $-$2.4]}
\newcommand{\ciGainDiagSameHomeNegChildBNew}{[$-$0.9, 0.8]}
\newcommand{\ciGainDiagSameHomeNegChildBSeen}{[$-$0.9, 0.6]}
\newcommand{\ciGainDiagSameHomeNegWebBNew}{[$-$2.1, 0.2]}
\newcommand{\ciGainDiagSameHomeNegWebBSeen}{[$-$0.3, 1.0]}
\newcommand{\ciGainDiagWhiteningChildBNew}{[$-$4.0, $-$0.8]}
\newcommand{\ciGainDiagWhiteningChildBSeen}{[$-$2.9, $-$0.4]}
\newcommand{\ciGainDiagWhiteningWebBNew}{[$-$3.5, $-$0.3]}
\newcommand{\ciGainDiagWhiteningWebBSeen}{[$-$1.2, $-$0.2]}

\newcommand{\ciGainEndToEndChildBOverWebLStdNewFourSc}{[$-$1.6, 4.4]}
\newcommand{\ciGainEndToEndChildBOverWebLStdSeenTwoSc}{[$-$0.4, 3.1]}
\newcommand{\ciGainGapDaysStdChildBSeenFourSc}{[7.0, 20.6]}
\newcommand{\ciGainGapDaysStdChildBSeenTwoSc}{[5.1, 17.3]}
\newcommand{\ciGainGapDaysStrongChildBSeenFourSc}{[0.5, 28.6]}
\newcommand{\ciGainGapDaysStrongChildBSeenTwoSc}{[0.0, 15.3]}
\newcommand{\ciGainHoStdNewFourSc}{[4.6, 10.7]}
\newcommand{\ciGainHoStdSeenTwoSc}{[5.1, 8.3]}
\newcommand{\ciGainHoStrongNewFourSc}{[4.0, 11.2]}
\newcommand{\ciGainHoStrongSeenTwoSc}{[5.8, 8.2]}
\newcommand{\ciGainItemWtStdChildBNewFourSc}{[5.4, 9.1]}
\newcommand{\ciGainItemWtStdChildBSeenTwoSc}{[5.0, 8.5]}
\newcommand{\ciGainItemWtStdWebBNewFourSc}{[10.0, 13.3]}
\newcommand{\ciGainItemWtStdWebBSeenTwoSc}{[5.4, 8.0]}
\newcommand{\ciGainItemWtStrongChildBNewFourSc}{[3.8, 8.9]}
\newcommand{\ciGainItemWtStrongChildBNewNoSharedFourSc}{[$-$1.4, 4.7]}
\newcommand{\ciGainItemWtStrongChildBNewSharedFourSc}{[6.6, 11.6]}
\newcommand{\ciGainItemWtStrongChildBNewTwoSc}{[2.7, 6.8]}
\newcommand{\ciGainItemWtStrongChildBSeenFourSc}{[9.8, 14.8]}
\newcommand{\ciGainItemWtStrongChildBSeenTwoSc}{[5.7, 8.7]}
\newcommand{\ciGainItemWtStrongWebBNewFourSc}{[8.9, 12.1]}
\newcommand{\ciGainItemWtStrongWebBSeenTwoSc}{[3.4, 5.2]}
\newcommand{\ciGainOneJudgeStdNew}{[3.5, 7.5]}
\newcommand{\ciGainOneJudgeStdSeen}{[4.7, 9.3]}
\newcommand{\ciGainPfxEndToEndChildBNoSharedNewFourSc}{[13.3, 27.0]}
\newcommand{\ciGainPfxEndToEndChildBSharedNewFourSc}{[20.2, 25.2]}
\newcommand{\ciGainPfxStdChildBNoSharedNewFourSc}{[3.3, 6.4]}
\newcommand{\ciGainPfxStrongChildBNoSharedNewFourSc}{[$-$1.4, 4.7]}
\newcommand{\ciGainPfxStrongChildBSharedNewFourSc}{[6.6, 11.6]}
\newcommand{\ciGainPfxStrongWebBDeltaNewFourSc}{[$-$2.3, 4.7]}
\newcommand{\ciGainProbeFreshStrongChildBNew}{[3.2, 8.7]}
\newcommand{\ciGainProbeFreshStrongChildBSeen}{[5.3, 8.4]}
\newcommand{\ciGainProbeOneNNChildBKonkle}{[$-$2.7, 1.3]}
\newcommand{\ciGainProbeOneNNWebBKonkle}{[$-$0.4, 0.7]}
\newcommand{\ciGainProbeProtoChildBNew}{[10.2, 15.4]}
\newcommand{\ciGainProbeProtoChildBSeen}{[12.3, 15.3]}
\newcommand{\ciGainProbeProtoWebBNew}{[24.6, 31.3]}
\newcommand{\ciGainProbeProtoWebBSeen}{[24.2, 28.8]}
\newcommand{\ciGainSameDayStdChildBSeenFourSc}{[8.1, 12.2]}
\newcommand{\ciGainSameDayStdChildBSeenTwoSc}{[4.8, 8.2]}
\newcommand{\ciGainSameDayStrongChildBSeenFourSc}{[9.6, 14.4]}
\newcommand{\ciGainSameDayStrongChildBSeenTwoSc}{[5.6, 8.6]}
\newcommand{\ciGainSplitCatDiffTwoSc}{[$-$0.5, 7.6]}
\newcommand{\ciGainSplitCatKnownTwoSc}{[6.0, 9.5]}
\newcommand{\ciGainSplitCatNovelTwoSc}{[0.5, 7.7]}
\newcommand{\ciGainSplitHeadDiffFourSc}{[1.4, 15.9]}
\newcommand{\ciGainThreeAFullChildBSeen}{[3.6, 7.5]}
\newcommand{\ciGainThreeALoraChildBSeen}{[5.1, 8.7]}
\newcommand{\ciGainThreeALpFtChildBSeen}{[2.9, 6.3]}
\newcommand{\ciGainTrankStdNew}{[0.3, 2.2]}
\newcommand{\ciGainTrankStdSeen}{[0.7, 2.2]}
\newcommand{\ciGainTwoJudgeStdNew}{[5.1, 9.4]}
\newcommand{\ciGainTwoJudgeStdSeen}{[4.8, 8.7]}
\newcommand{\ciGainTwoJudgeStrongNew}{[3.4, 9.3]}
\newcommand{\ciGainTwoJudgeStrongSeen}{[5.5, 8.9]}
\newcommand{\ciGainWebTwoJudgeStdNew}{[10.0, 13.3]}
\newcommand{\ciGainWebTwoJudgeStdSeen}{[5.4, 8.0]}
\newcommand{\ciGainWebTwoJudgeStrongNew}{[8.9, 12.1]}
\newcommand{\ciGainWebTwoJudgeStrongSeen}{[3.4, 5.2]}
\newcommand{\ciGapKonkleChangeStdToLoraSeedsZeroOne}{[$-$1.7, 15.9]}
\newcommand{\ciGapKonkleChangeStdToStrongSeedsZeroOne}{[$-$3.6, 12.0]}
\newcommand{\ciGapKonkleChangeStrongToLoraSeedsZeroOne}{[$-$2.7, 8.5]}
\newcommand{\ciGapKonkleStageLoraSeedsZeroOne}{[30.4, 41.8]}
\newcommand{\ciGapKonkleStageStdSeedsZeroOne}{[20.6, 37.4]}
\newcommand{\ciGapKonkleStageStrongSeedsZeroOne}{[25.5, 40.7]}
\newcommand{\ciGapPfxStdFrozenWebLChildBDeltaNewFourSc}{[$-$6.1, 11.7]}
\newcommand{\ciGapRecNewFourPool}{[17.2, 26.3]}
\newcommand{\ciGapRecNewFourSc}{[16.2, 25.0]}
\newcommand{\ciGapRecSeenFourPool}{[15.3, 20.8]}
\newcommand{\ciGapRecSeenFourSc}{[18.3, 23.9]}
\newcommand{\ciGapSslWebStockStrongNewFourSc}{[7.5, 11.3]}
\newcommand{\ciGapSslWebStockStrongSeenTwoSc}{[6.4, 9.7]}
\newcommand{\ciGtItemWtDidStrongSeedsZeroOneNewFourSc}{[$-$6.8, $-$0.8]}
\newcommand{\ciGtItemWtDidStrongSeedsZeroOneNewTwoSc}{[$-$2.3, 2.0]}
\newcommand{\ciGtItemWtDidStrongSeedsZeroOneSeenFourSc}{[1.6, 5.7]}
\newcommand{\ciGtItemWtDidStrongSeedsZeroOneSeenTwoSc}{[1.6, 4.4]}
\newcommand{\ciGtItemWtGapLoraStrongSeedsZeroOneNewFourSc}{[18.3, 21.4]}
\newcommand{\ciGtItemWtGapLoraStrongSeedsZeroOneNewTwoSc}{[9.0, 12.2]}
\newcommand{\ciGtItemWtGapLoraStrongSeedsZeroOneSeenFourSc}{[13.3, 17.3]}
\newcommand{\ciGtItemWtGapLoraStrongSeedsZeroOneSeenTwoSc}{[6.2, 8.7]}
\newcommand{\ciGtItemWtGapLoraStrongSeedsZeroToTwoNewFourSc}{[18.5, 21.7]}
\newcommand{\ciGtItemWtGapLoraStrongSeedsZeroToTwoNewTwoSc}{[9.3, 12.2]}
\newcommand{\ciGtItemWtGapLoraStrongSeedsZeroToTwoSeenFourSc}{[13.4, 17.2]}
\newcommand{\ciGtItemWtGapLoraStrongSeedsZeroToTwoSeenTwoSc}{[6.2, 8.5]}
\newcommand{\ciGtItemWtGapStdSeedsZeroOneNewFourSc}{[9.8, 17.7]}
\newcommand{\ciGtItemWtGapStdSeedsZeroOneNewTwoSc}{[7.5, 14.2]}
\newcommand{\ciGtItemWtGapStdSeedsZeroOneSeenFourSc}{[11.5, 17.0]}
\newcommand{\ciGtItemWtGapStdSeedsZeroOneSeenTwoSc}{[7.2, 11.0]}
\newcommand{\ciGtItemWtGapStrongSeedsZeroOneNewFourSc}{[13.5, 18.8]}
\newcommand{\ciGtItemWtGapStrongSeedsZeroOneNewTwoSc}{[9.1, 11.9]}
\newcommand{\ciGtItemWtGapStrongSeedsZeroOneSeenFourSc}{[15.6, 22.0]}
\newcommand{\ciGtItemWtGapStrongSeedsZeroOneSeenTwoSc}{[8.6, 12.3]}
\newcommand{\ciGtItemWtGapStrongSeedsZeroToTwoNewFourSc}{[13.6, 18.6]}
\newcommand{\ciGtItemWtGapStrongSeedsZeroToTwoNewTwoSc}{[8.9, 11.7]}
\newcommand{\ciGtItemWtGapStrongSeedsZeroToTwoSeenFourSc}{[15.4, 21.7]}
\newcommand{\ciGtItemWtGapStrongSeedsZeroToTwoSeenTwoSc}{[8.7, 12.2]}
\newcommand{\ciGtTIntDidStrongSeedsZeroOneNewFourSc}{[$-$8.2, $-$2.2]}
\newcommand{\ciGtTIntDidStrongSeedsZeroOneNewTwoSc}{[$-$4.3, 1.7]}
\newcommand{\ciGtTIntDidStrongSeedsZeroOneSeenFourSc}{[$-$3.4, 4.5]}
\newcommand{\ciGtTIntDidStrongSeedsZeroOneSeenTwoSc}{[$-$0.8, 3.8]}
\newcommand{\ciGtTIntGapLoraStrongSeedsZeroOneNewFourSc}{[16.2, 22.9]}
\newcommand{\ciGtTIntGapLoraStrongSeedsZeroOneNewTwoSc}{[8.3, 13.6]}
\newcommand{\ciGtTIntGapLoraStrongSeedsZeroOneSeenFourSc}{[13.8, 20.0]}
\newcommand{\ciGtTIntGapLoraStrongSeedsZeroOneSeenTwoSc}{[6.9, 10.7]}
\newcommand{\ciGtTIntGapLoraStrongSeedsZeroToTwoNewFourSc}{[16.4, 23.2]}
\newcommand{\ciGtTIntGapLoraStrongSeedsZeroToTwoNewTwoSc}{[8.7, 13.4]}
\newcommand{\ciGtTIntGapLoraStrongSeedsZeroToTwoSeenFourSc}{[14.0, 20.1]}
\newcommand{\ciGtTIntGapLoraStrongSeedsZeroToTwoSeenTwoSc}{[6.9, 10.6]}
\newcommand{\ciGtTIntGapStdSeedsZeroOneNewFourSc}{[8.6, 17.0]}
\newcommand{\ciGtTIntGapStdSeedsZeroOneNewTwoSc}{[6.6, 14.4]}
\newcommand{\ciGtTIntGapStdSeedsZeroOneSeenFourSc}{[10.6, 17.7]}
\newcommand{\ciGtTIntGapStdSeedsZeroOneSeenTwoSc}{[6.3, 13.1]}
\newcommand{\ciGtTIntGapStrongSeedsZeroOneNewFourSc}{[10.8, 18.0]}
\newcommand{\ciGtTIntGapStrongSeedsZeroOneNewTwoSc}{[7.0, 12.3]}
\newcommand{\ciGtTIntGapStrongSeedsZeroOneSeenFourSc}{[13.3, 21.7]}
\newcommand{\ciGtTIntGapStrongSeedsZeroOneSeenTwoSc}{[8.2, 12.5]}
\newcommand{\ciGtTIntGapStrongSeedsZeroToTwoNewFourSc}{[11.1, 17.7]}
\newcommand{\ciGtTIntGapStrongSeedsZeroToTwoNewTwoSc}{[7.1, 11.8]}
\newcommand{\ciGtTIntGapStrongSeedsZeroToTwoSeenFourSc}{[13.2, 21.7]}
\newcommand{\ciGtTIntGapStrongSeedsZeroToTwoSeenTwoSc}{[8.1, 12.4]}
\newcommand{\ciInfBcaDidStrongNewFourSc}{[$-$8.1, $-$2.9]}
\newcommand{\ciInfBcaDidStrongSeenTwoSc}{[$-$0.7, 3.4]}
\newcommand{\ciInfBcaGroupStdChildBDeltaNewFourSc}{[0.9, 5.8]}
\newcommand{\ciInfBcaGroupStrongChildBDeltaNewFourSc}{[3.5, 11.3]}
\newcommand{\ciInfBcaGroupStrongChildBDeltaNewTwoSc}{[0.6, 8.8]}
\newcommand{\ciInfBcaGroupStrongChildBNoSharedNewFourSc}{[$-$1.7, 4.5]}
\newcommand{\ciInfBcaLoraStdChildBNewFourSc}{[5.1, 8.1]}
\newcommand{\ciInfBcaLoraStdChildBNewTwoSc}{[2.6, 6.4]}
\newcommand{\ciInfBcaLoraStrongChildBNewFourSc}{[2.1, 7.6]}
\newcommand{\ciInfBcaLoraStrongChildBNewTwoSc}{[1.2, 5.8]}
\newcommand{\ciInfBcaLoraStrongWebBNewFourSc}{[8.5, 12.3]}
\newcommand{\ciInfBcaSelVsAllPairsNewFourSc}{[2.9, 6.9]}
\newcommand{\ciInfBcaSelVsAllPairsSeenTwoSc}{[2.1, 8.3]}
\newcommand{\ciInfBcaSelVsClipNewFourSc}{[4.4, 8.9]}
\newcommand{\ciInfBcaSelVsTrankNewFourSc}{[4.2, 8.2]}
\newcommand{\ciInfBcaStepOneThreeMinusFourNewFourSc}{[8.4, 20.6]}
\newcommand{\ciInfBcaStepOneThreeMinusFourSeenTwoSc}{[$-$2.8, 5.5]}
\newcommand{\ciInfBcaStepThreeMinusFourNewFourSc}{[2.2, 10.2]}
\newcommand{\ciInfBcaStepThreeMinusFourSeenTwoSc}{[$-$3.9, 2.3]}
\newcommand{\ciInfItemWtDidStrongNewFourSc}{[$-$6.9, $-$1.3]}
\newcommand{\ciInfItemWtDidStrongSeenTwoSc}{[1.7, 4.3]}
\newcommand{\ciInfItemWtGroupStdChildBDeltaNewFourSc}{[1.6, 6.5]}
\newcommand{\ciInfItemWtGroupStrongChildBDeltaNewFourSc}{[3.1, 11.2]}
\newcommand{\ciInfItemWtGroupStrongChildBDeltaNewTwoSc}{[0.3, 7.7]}
\newcommand{\ciInfItemWtGroupStrongChildBNoSharedNewFourSc}{[$-$1.4, 4.7]}
\newcommand{\ciInfItemWtLoraStdChildBNewFourSc}{[5.4, 9.1]}
\newcommand{\ciInfItemWtLoraStdChildBNewTwoSc}{[4.6, 7.3]}
\newcommand{\ciInfItemWtLoraStrongChildBNewFourSc}{[3.8, 8.9]}
\newcommand{\ciInfItemWtLoraStrongChildBNewTwoSc}{[2.7, 6.8]}
\newcommand{\ciInfItemWtLoraStrongWebBNewFourSc}{[8.9, 12.1]}
\newcommand{\ciInfItemWtSelVsAllPairsNewFourSc}{[3.2, 7.3]}
\newcommand{\ciInfItemWtSelVsAllPairsSeenTwoSc}{[2.7, 6.0]}
\newcommand{\ciInfItemWtSelVsClipNewFourSc}{[3.4, 8.7]}
\newcommand{\ciInfItemWtSelVsTrankNewFourSc}{[4.1, 8.5]}
\newcommand{\ciInfItemWtStepOneThreeMinusFourNewFourSc}{[6.6, 15.2]}
\newcommand{\ciInfItemWtStepOneThreeMinusFourSeenTwoSc}{[$-$3.7, 1.5]}
\newcommand{\ciInfItemWtStepThreeMinusFourNewFourSc}{[0.7, 7.0]}
\newcommand{\ciInfItemWtStepThreeMinusFourSeenTwoSc}{[$-$3.5, 0.1]}
\newcommand{\ciInfTIntDidStrongNewFourSc}{[$-$8.4, $-$2.5]}
\newcommand{\ciInfTIntDidStrongSeenTwoSc}{[$-$0.7, 3.7]}
\newcommand{\ciInfTIntGroupStdChildBDeltaNewFourSc}{[0.6, 6.6]}
\newcommand{\ciInfTIntGroupStrongChildBDeltaNewFourSc}{[2.8, 12.3]}
\newcommand{\ciInfTIntGroupStrongChildBDeltaNewTwoSc}{[$-$0.4, 9.4]}
\newcommand{\ciInfTIntGroupStrongChildBNoSharedNewFourSc}{[$-$3.0, 5.4]}
\newcommand{\ciInfTIntGroupStrongChildBSharedNewFourSc}{[5.5, 12.0]}
\newcommand{\ciInfTIntLoraStdChildBNewFourSc}{[4.8, 8.3]}
\newcommand{\ciInfTIntLoraStdChildBNewTwoSc}{[3.1, 7.1]}
\newcommand{\ciInfTIntLoraStrongChildBNewFourSc}{[1.8, 8.1]}
\newcommand{\ciInfTIntLoraStrongChildBNewTwoSc}{[0.8, 6.2]}
\newcommand{\ciInfTIntLoraStrongWebBNewFourSc}{[8.0, 12.5]}
\newcommand{\ciInfTIntSelVsAllPairsNewFourSc}{[2.6, 7.2]}
\newcommand{\ciInfTIntSelVsAllPairsSeenTwoSc}{[1.5, 8.1]}
\newcommand{\ciInfTIntSelVsClipNewFourSc}{[4.0, 9.2]}
\newcommand{\ciInfTIntSelVsTrankNewFourSc}{[4.0, 8.6]}
\newcommand{\ciInfTIntStepOneThreeMinusFourNewFourSc}{[6.9, 20.6]}
\newcommand{\ciInfTIntStepOneThreeMinusFourSeenTwoSc}{[$-$3.9, 4.9]}
\newcommand{\ciInfTIntStepThreeMinusFourNewFourSc}{[1.4, 10.7]}
\newcommand{\ciInfTIntStepThreeMinusFourSeenTwoSc}{[$-$4.6, 2.2]}
\newcommand{\ciInflAllZsClipNewFour}{[$-$0.3, 3.9]}
\newcommand{\ciInflAllZsClipSeenFour}{[$-$1.4, 3.5]}
\newcommand{\ciInflAllZsPeNewFour}{[$-$0.9, 3.0]}
\newcommand{\ciInflAllZsPeSeenFour}{[$-$0.8, 1.2]}
\newcommand{\ciInflAllZsSiglipNewFour}{[$-$2.3, 1.8]}
\newcommand{\ciInflAllZsSiglipSeenFour}{[$-$1.2, 0.6]}
\newcommand{\ciInflArmStrongChildBSeenFour}{[0.3, 3.2]}
\newcommand{\ciInflAuditStdChildBNewFour}{[$-$10.2, $-$0.8]}
\newcommand{\ciInflAuditStdChildBSeenFour}{[3.5, 11.7]}
\newcommand{\ciInflAuditStdChildLNewFour}{[$-$4.6, 3.7]}
\newcommand{\ciInflAuditStdChildLSeenFour}{[$-$3.1, 9.9]}
\newcommand{\ciInflAuditStdWebBNewFour}{[$-$5.9, 3.3]}
\newcommand{\ciInflAuditStdWebBSeenFour}{[$-$0.8, 7.1]}
\newcommand{\ciInflAuditStdWebLNewFour}{[$-$5.7, 3.0]}
\newcommand{\ciInflAuditStdWebLSeenFour}{[$-$3.2, 5.6]}
\newcommand{\ciInflAuditStrongChildBNewFour}{[$-$7.7, 4.4]}
\newcommand{\ciInflAuditStrongChildBSeenFour}{[$-$0.4, 10.1]}
\newcommand{\ciInflAuditStrongWebBNewFour}{[$-$4.2, 5.6]}
\newcommand{\ciInflAuditStrongWebBSeenFour}{[0.0, 5.9]}
\newcommand{\ciInflAuditValidStdChildBNewFour}{[$-$9.8, $-$1.1]}
\newcommand{\ciInflAuditValidStdChildBSeenFour}{[2.6, 12.5]}
\newcommand{\ciInflAuditValidStdChildLNewFour}{[$-$4.2, 4.1]}
\newcommand{\ciInflAuditValidStdChildLSeenFour}{[$-$4.6, 12.5]}
\newcommand{\ciInflAuditValidStdWebBNewFour}{[$-$5.9, 3.5]}
\newcommand{\ciInflAuditValidStdWebBSeenFour}{[$-$0.5, 8.0]}
\newcommand{\ciInflAuditValidStdWebLNewFour}{[$-$6.1, 3.0]}
\newcommand{\ciInflAuditValidStdWebLSeenFour}{[$-$3.0, 5.9]}
\newcommand{\ciInflAuditValidStrongChildBNewFour}{[$-$7.5, 4.6]}
\newcommand{\ciInflAuditValidStrongChildBSeenFour}{[$-$0.3, 10.4]}
\newcommand{\ciInflAuditValidStrongWebBNewFour}{[$-$4.1, 5.8]}
\newcommand{\ciInflAuditValidStrongWebBSeenFour}{[$-$0.8, 5.5]}
\newcommand{\ciInflAuditValidZsClipNewFour}{[$-$2.6, 3.3]}
\newcommand{\ciInflAuditValidZsClipSeenFour}{[$-$2.5, 8.8]}
\newcommand{\ciInflAuditValidZsPeNewFour}{[$-$1.5, 4.2]}
\newcommand{\ciInflAuditValidZsPeSeenFour}{[$-$1.9, 4.6]}
\newcommand{\ciInflAuditValidZsSiglipNewFour}{[$-$4.5, 4.1]}
\newcommand{\ciInflAuditValidZsSiglipSeenFour}{[$-$0.7, 4.4]}
\newcommand{\ciInflAuditZsClipNewFour}{[$-$2.4, 3.7]}
\newcommand{\ciInflAuditZsClipSeenFour}{[$-$1.5, 10.1]}
\newcommand{\ciInflAuditZsPeNewFour}{[$-$1.4, 4.1]}
\newcommand{\ciInflAuditZsPeSeenFour}{[$-$0.5, 5.6]}
\newcommand{\ciInflAuditZsSiglipNewFour}{[$-$4.7, 3.9]}
\newcommand{\ciInflAuditZsSiglipSeenFour}{[$-$0.8, 3.8]}
\newcommand{\ciInflChgStdChildBSeenFour}{[$-$3.1, $-$0.3]}
\newcommand{\ciInflChgStrongChildBSeenFour}{[$-$3.0, 0.2]}
\newcommand{\ciInflCtlStrongChildBSeenFour}{[0.6, 5.8]}
\newcommand{\ciInflPfxStdChildBDeltaNewFour}{[$-$2.4, 7.0]}
\newcommand{\ciJudgePrecStrict}{[0.466, 0.603]}
\newcommand{\ciLevelAllPairsStd}{95}
\newcommand{\ciLevelClipStd}{95}
\newcommand{\ciLevelHoGain}{97.5}
\newcommand{\ciLevelLever}{99}
\newcommand{\ciLevelOneJudgeStd}{97.5}
\newcommand{\ciLevelSslDOne}{97.5}
\newcommand{\ciLevelTrankStd}{95}
\newcommand{\ciLevelTwoJudgeStd}{97.5}
\newcommand{\ciLevelTwoJudgeStrong}{97.5}
\newcommand{\ciLevelWebTwoJudgeStd}{95}
\newcommand{\ciLevelWebTwoJudgeStrong}{95}
\newcommand{\ciLogitChildMeanLoraDidStrongPubSeedsZeroToTwoNewFourSc}{[$-$0.62, $-$0.26]}
\newcommand{\ciLogitChildMeanLoraDidStrongPubSeedsZeroToTwoNewTwoSc}{[$-$0.58, $-$0.09]}
\newcommand{\ciLogitChildMeanLoraDidStrongPubSeedsZeroToTwoSeenFourSc}{[$-$0.41, 0.10]}
\newcommand{\ciLogitChildMeanLoraDidStrongPubSeedsZeroToTwoSeenTwoSc}{[$-$0.39, 0.13]}
\newcommand{\ciLogitItemWtGapChangeStdToLoraPubSeedsZeroOneNewFourSc}{[0.09, 0.59]}
\newcommand{\ciLogitItemWtGapChangeStdToLoraPubSeedsZeroOneNewTwoSc}{[$-$0.10, 0.49]}
\newcommand{\ciLogitItemWtGapChangeStdToLoraPubSeedsZeroOneSeenFourSc}{[0.47, 0.82]}
\newcommand{\ciLogitItemWtGapChangeStdToLoraPubSeedsZeroOneSeenTwoSc}{[0.36, 0.69]}
\newcommand{\ciLogitItemWtGapLoraPubSeedsZeroOneNewFourSc}{[1.12, 1.31]}
\newcommand{\ciLogitItemWtGapLoraPubSeedsZeroOneNewTwoSc}{[0.99, 1.27]}
\newcommand{\ciLogitItemWtGapLoraPubSeedsZeroOneSeenFourSc}{[1.18, 1.62]}
\newcommand{\ciLogitItemWtGapLoraPubSeedsZeroOneSeenTwoSc}{[1.03, 1.55]}
\newcommand{\ciLogitItemWtGapStdPubSeedsZeroOneNewFourSc}{[0.61, 1.13]}
\newcommand{\ciLogitItemWtGapStdPubSeedsZeroOneNewTwoSc}{[0.63, 1.23]}
\newcommand{\ciLogitItemWtGapStdPubSeedsZeroOneSeenFourSc}{[0.62, 0.93]}
\newcommand{\ciLogitItemWtGapStdPubSeedsZeroOneSeenTwoSc}{[0.60, 0.92]}
\newcommand{\ciLogitItemWtGapStrongPubSeedsZeroOneNewFourSc}{[0.74, 1.03]}
\newcommand{\ciLogitItemWtGapStrongPubSeedsZeroOneNewTwoSc}{[0.80, 1.04]}
\newcommand{\ciLogitItemWtGapStrongPubSeedsZeroOneSeenFourSc}{[0.97, 1.33]}
\newcommand{\ciLogitItemWtGapStrongPubSeedsZeroOneSeenTwoSc}{[0.94, 1.29]}
\newcommand{\ciLogitItemWtLoraDidStrongPubSeedsZeroOneNewFourSc}{[$-$0.52, $-$0.16]}
\newcommand{\ciLogitItemWtLoraDidStrongPubSeedsZeroOneNewTwoSc}{[$-$0.41, $-$0.03]}
\newcommand{\ciLogitItemWtLoraDidStrongPubSeedsZeroOneSeenFourSc}{[$-$0.39, $-$0.09]}
\newcommand{\ciLogitItemWtLoraDidStrongPubSeedsZeroOneSeenTwoSc}{[$-$0.38, 0.02]}
\newcommand{\ciOneSidedAuditAllSeedsZeroToTwoNewFourSc}{[1.7, 12.2]}
\newcommand{\ciOneSidedAuditAllSeedsZeroToTwoNewTwoSc}{[2.5, 7.4]}
\newcommand{\ciOneSidedAuditAllSeedsZeroToTwoSeenFourSc}{[$-$1.1, 9.4]}
\newcommand{\ciOneSidedAuditAllSeedsZeroToTwoSeenTwoSc}{[$-$1.1, 5.8]}
\newcommand{\ciOneSidedAuditBothSeedsZeroOneNewFourSc}{[0.5, 10.9]}
\newcommand{\ciOneSidedAuditBothSeedsZeroOneNewTwoSc}{[0.9, 7.1]}
\newcommand{\ciOneSidedAuditBothSeedsZeroOneSeenFourSc}{[$-$0.2, 12.3]}
\newcommand{\ciOneSidedAuditBothSeedsZeroOneSeenTwoSc}{[1.7, 8.5]}
\newcommand{\ciOneSidedAuditBothSeedsZeroToTwoNewFourSc}{[1.7, 11.2]}
\newcommand{\ciOneSidedAuditBothSeedsZeroToTwoNewTwoSc}{[2.2, 7.4]}
\newcommand{\ciOneSidedAuditBothSeedsZeroToTwoSeenFourSc}{[$-$0.4, 11.3]}
\newcommand{\ciOneSidedAuditBothSeedsZeroToTwoSeenTwoSc}{[1.3, 7.7]}
\newcommand{\ciOneSidedAuditTIntBothSeedsZeroOneNewFourSc}{[$-$0.4, 13.8]}
\newcommand{\ciOneSidedAuditTIntBothSeedsZeroOneNewTwoSc}{[0.5, 9.3]}
\newcommand{\ciOneSidedAuditTIntBothSeedsZeroOneSeenFourSc}{[$-$5.3, 15.2]}
\newcommand{\ciOneSidedAuditTIntBothSeedsZeroOneSeenTwoSc}{[$-$0.6, 11.2]}
\newcommand{\ciOneSidedAuditTIntBothSeedsZeroToTwoNewFourSc}{[0.7, 13.1]}
\newcommand{\ciOneSidedAuditTIntBothSeedsZeroToTwoNewTwoSc}{[1.8, 9.5]}
\newcommand{\ciOneSidedAuditTIntBothSeedsZeroToTwoSeenFourSc}{[$-$5.3, 14.1]}
\newcommand{\ciOneSidedAuditTIntBothSeedsZeroToTwoSeenTwoSc}{[$-$1.1, 10.3]}
\newcommand{\ciOneSidedItemWtChildBSeedsZeroOneNewFourSc}{[7.4, 11.3]}
\newcommand{\ciOneSidedItemWtChildBSeedsZeroOneNewTwoSc}{[4.0, 6.8]}
\newcommand{\ciOneSidedItemWtChildBSeedsZeroOneSeenFourSc}{[4.3, 7.9]}
\newcommand{\ciOneSidedItemWtChildBSeedsZeroOneSeenTwoSc}{[2.0, 4.2]}
\newcommand{\ciOneSidedItemWtChildBSeedsZeroToTwoNewFourSc}{[7.8, 11.7]}
\newcommand{\ciOneSidedItemWtChildBSeedsZeroToTwoNewTwoSc}{[4.0, 6.9]}
\newcommand{\ciOneSidedItemWtChildBSeedsZeroToTwoSeenFourSc}{[4.4, 8.0]}
\newcommand{\ciOneSidedItemWtChildBSeedsZeroToTwoSeenTwoSc}{[2.0, 4.1]}
\newcommand{\ciOneSidedItemWtHoChildSeedsZeroOneNewFourSc}{[8.4, 11.1]}
\newcommand{\ciOneSidedItemWtHoChildSeedsZeroOneNewTwoSc}{[5.3, 8.5]}
\newcommand{\ciOneSidedItemWtHoChildSeedsZeroOneSeenFourSc}{[5.4, 8.8]}
\newcommand{\ciOneSidedItemWtHoChildSeedsZeroOneSeenTwoSc}{[2.5, 4.9]}
\newcommand{\ciOneSidedTIntChildBSeedsZeroOneNewFourSc}{[5.2, 12.9]}
\newcommand{\ciOneSidedTIntChildBSeedsZeroOneNewTwoSc}{[3.3, 8.5]}
\newcommand{\ciOneSidedTIntChildBSeedsZeroOneSeenFourSc}{[1.5, 9.8]}
\newcommand{\ciOneSidedTIntChildBSeedsZeroOneSeenTwoSc}{[0.1, 5.0]}
\newcommand{\ciOneSidedTIntChildBSeedsZeroToTwoNewFourSc}{[5.7, 13.4]}
\newcommand{\ciOneSidedTIntChildBSeedsZeroToTwoNewTwoSc}{[3.5, 8.4]}
\newcommand{\ciOneSidedTIntChildBSeedsZeroToTwoSeenFourSc}{[1.7, 10.2]}
\newcommand{\ciOneSidedTIntChildBSeedsZeroToTwoSeenTwoSc}{[0.3, 5.0]}
\newcommand{\ciOneSidedTIntHoChildSeedsZeroOneNewFourSc}{[6.7, 12.4]}
\newcommand{\ciOneSidedTIntHoChildSeedsZeroOneNewTwoSc}{[4.7, 9.7]}
\newcommand{\ciOneSidedTIntHoChildSeedsZeroOneSeenFourSc}{[2.2, 10.0]}
\newcommand{\ciOneSidedTIntHoChildSeedsZeroOneSeenTwoSc}{[1.0, 5.2]}
\newcommand{\ciPoolDiffChildBNewFour}{[$-$4.6, 0.3]}
\newcommand{\ciPoolDiffChildBSeenFour}{[2.0, 7.0]}
\newcommand{\ciPoolDiffChildLNewFour}{[$-$2.3, 2.3]}
\newcommand{\ciPoolDiffChildLSeenFour}{[0.7, 6.6]}
\newcommand{\ciPoolDiffWebBNewFour}{[$-$3.7, 1.6]}
\newcommand{\ciPoolDiffWebBSeenFour}{[0.8, 5.1]}
\newcommand{\ciPoolDiffWebLNewFour}{[$-$3.5, 1.4]}
\newcommand{\ciPoolDiffWebLSeenFour}{[$-$0.2, 3.1]}
\newcommand{\ciProtoAccHoNewFourSc}{[50.1, 53.8]}
\newcommand{\ciProtoAccHoNewTwoSc}{[70.0, 74.0]}
\newcommand{\ciProtoAccHoSeenFourSc}{[52.3, 58.9]}
\newcommand{\ciProtoAccHoSeenTwoSc}{[71.8, 76.2]}
\newcommand{\ciProtoAccPubChildNewFourSc}{[50.4, 55.9]}
\newcommand{\ciProtoAccPubChildNewTwoSc}{[69.5, 74.1]}
\newcommand{\ciProtoAccPubChildSeenFourSc}{[53.6, 60.1]}
\newcommand{\ciProtoAccPubChildSeenTwoSc}{[73.6, 77.5]}
\newcommand{\ciProtoAccPubWebNewFourSc}{[48.2, 52.7]}
\newcommand{\ciProtoAccPubWebNewTwoSc}{[70.0, 72.6]}
\newcommand{\ciProtoAccPubWebSeenFourSc}{[42.0, 49.2]}
\newcommand{\ciProtoAccPubWebSeenTwoSc}{[64.1, 69.5]}
\newcommand{\ciProtoAccTunedPubChildNewFourSc}{[63.9, 67.8]}
\newcommand{\ciProtoAccTunedPubChildNewTwoSc}{[80.6, 84.3]}
\newcommand{\ciProtoAccTunedPubChildSeenFourSc}{[74.7, 80.4]}
\newcommand{\ciProtoAccTunedPubChildSeenTwoSc}{[87.8, 90.9]}
\newcommand{\ciProtoAccTunedPubWebNewFourSc}{[75.9, 80.8]}
\newcommand{\ciProtoAccTunedPubWebNewTwoSc}{[86.5, 90.1]}
\newcommand{\ciProtoAccTunedPubWebSeenFourSc}{[83.8, 88.8]}
\newcommand{\ciProtoAccTunedPubWebSeenTwoSc}{[91.6, 94.9]}
\newcommand{\ciScopeCumulativeHoNewFourSc}{[19.9, 27.1]}
\newcommand{\ciScopeCumulativePubTwoSeedsNewFourSc}{[19.0, 25.0]}
\newcommand{\ciScopeItemWtDiffPubHoStrongGroupNoSharedNewFourSc}{[$-$4.7, $-$0.7]}
\newcommand{\ciScopeItemWtDiffPubHoStrongGroupSharedNewFourSc}{[$-$2.6, 4.9]}
\newcommand{\ciScopeItemWtHoStrongGroupDeltaNewFourSc}{[$-$2.4, 7.8]}
\newcommand{\ciScopeItemWtHoStrongGroupNoSharedNewFourSc}{[3.4, 7.4]}
\newcommand{\ciScopeItemWtHoStrongGroupSharedNewFourSc}{[3.7, 13.1]}
\newcommand{\ciScopeItemWtHoStrongSplitCatKnownMinusNovelSeenTwoSc}{[$-$2.7, 4.2]}
\newcommand{\ciScopeItemWtHoStrongSplitHeadKnownMinusNovelSeenTwoSc}{[$-$0.9, 5.2]}
\newcommand{\ciScopeItemWtPubTwoSeedsStrongGroupDeltaNewFourSc}{[2.2, 10.4]}
\newcommand{\ciScopeItemWtPubTwoSeedsStrongGroupNoSharedNewFourSc}{[$-$0.6, 5.6]}
\newcommand{\ciScopeItemWtPubTwoSeedsStrongGroupSharedNewFourSc}{[6.3, 11.8]}
\newcommand{\ciScopeItemWtPubTwoSeedsStrongSplitCatKnownMinusNovelSeenTwoSc}{[$-$1.6, 7.6]}
\newcommand{\ciScopeItemWtPubTwoSeedsStrongSplitHeadKnownMinusNovelSeenTwoSc}{[$-$2.0, 10.1]}
\newcommand{\ciScopeKonkleGainHoStrong}{[$-$3.6, 4.0]}
\newcommand{\ciScopeKonkleGainPubTwoSeedsStrong}{[$-$1.1, 7.8]}
\newcommand{\ciScopeTIntDiffPubHoStrongGroupNoSharedNewFourSc}{[$-$6.3, 0.3]}
\newcommand{\ciScopeTIntHoStdNewFourSc}{[4.1, 9.0]}
\newcommand{\ciScopeTIntHoStrongGroupNoSharedNewFourSc}{[2.2, 7.6]}
\newcommand{\ciScopeTIntHoStrongGroupSharedNewFourSc}{[1.4, 12.5]}
\newcommand{\ciScopeTIntHoStrongNewFourSc}{[3.2, 8.6]}
\newcommand{\ciScopeTIntPubTwoSeedsStdNewFourSc}{[5.0, 8.9]}
\newcommand{\ciScopeTIntPubTwoSeedsStrongGroupNoSharedNewFourSc}{[$-$2.7, 6.6]}
\newcommand{\ciScopeTIntPubTwoSeedsStrongGroupSharedNewFourSc}{[5.2, 12.2]}
\newcommand{\ciScopeTIntPubTwoSeedsStrongNewFourSc}{[2.1, 8.5]}
\newcommand{\decompCumulativeChildBKonkle}{+16.2}
\newcommand{\decompCumulativeChildBNewFourSc}{+22.1}
\newcommand{\decompCumulativeChildBNewTwoSc}{+16.8}
\newcommand{\decompCumulativeChildBSeenTwoSc}{+13.8}
\newcommand{\decompCumulativeWebBKonkle}{+23.1}
\newcommand{\decompCumulativeWebBNewFourSc}{+28.3}
\newcommand{\decompCumulativeWebBNewTwoSc}{+16.5}
\newcommand{\decompCumulativeWebBSeenTwoSc}{+12.2}
\newcommand{\decompFourLoraChildBKonkle}{+2.4}
\newcommand{\decompFourLoraChildBNewFourSc}{+6.6}
\newcommand{\decompFourLoraChildBSeenTwoSc}{+7.1}
\newcommand{\decompFourLoraWebBKonkle}{+6.2}
\newcommand{\decompFourLoraWebBNewFourSc}{+10.4}
\newcommand{\decompFourLoraWebBSeenTwoSc}{+4.3}
\newcommand{\decompOneLengthChildBKonkle}{+0.2}
\newcommand{\decompOneLengthChildBNewFourSc}{+6.9}
\newcommand{\decompOneLengthChildBSeenTwoSc}{+0.5}
\newcommand{\decompOneTwoCombinedWebBKonkle}{+16.8}
\newcommand{\decompOneTwoCombinedWebBNewFourSc}{+9.9}
\newcommand{\decompOneTwoCombinedWebBSeenTwoSc}{+3.2}
\newcommand{\decompSumOneToThreeChildBNewFourSc}{+15.5}
\newcommand{\decompSumOneToThreeChildBSeenTwoSc}{+6.7}
\newcommand{\decompThreeCellsChildBNewFourSc}{+10.2}
\newcommand{\decompThreeCellsChildBSeenTwoSc}{+4.8}
\newcommand{\decompThreeFormChildBNewFourSc}{+1.6}
\newcommand{\decompThreeFormChildBSeenTwoSc}{+0.6}
\newcommand{\decompThreeInterChildBNewFourSc}{$-$0.5}
\newcommand{\decompThreeInterChildBSeenTwoSc}{+1.5}
\newcommand{\decompThreeRecipeChildBNewFourSc}{+9.0}
\newcommand{\decompThreeRecipeChildBSeenTwoSc}{+2.8}
\newcommand{\decompThreeStrongChildBKonkle}{+3.4}
\newcommand{\decompThreeStrongChildBNewFourSc}{+10.3}
\newcommand{\decompThreeStrongChildBSeenTwoSc}{+5.3}
\newcommand{\decompThreeStrongWebBKonkle}{+0.2}
\newcommand{\decompThreeStrongWebBNewFourSc}{+8.0}
\newcommand{\decompThreeStrongWebBSeenTwoSc}{+4.7}
\newcommand{\decompTwoSelectChildBKonkle}{+10.2}
\newcommand{\decompTwoSelectChildBNewFourSc}{$-$1.8}
\newcommand{\decompTwoSelectChildBSeenTwoSc}{+0.9}
\newcommand{\didAuditAllStdNewFourSc}{$-$7.9}
\newcommand{\didAuditAllStdSeenTwoSc}{$-$3.0}
\newcommand{\didAuditAllStrongNewFourSc}{$-$0.1}
\newcommand{\didAuditAllStrongSeenTwoSc}{$-$0.9}
\newcommand{\didAuditBothStdNewFourSc}{$-$7.4}
\newcommand{\didAuditBothStdSeenTwoSc}{+2.3}
\newcommand{\didAuditBothStrongNewFourSc}{+0.5}
\newcommand{\didAuditBothStrongSeenTwoSc}{+3.9}
\newcommand{\didAuditInvalidStdNewFourSc}{$-$10.5}
\newcommand{\didAuditInvalidStdSeenTwoSc}{$-$18.6}
\newcommand{\didAuditInvalidStrongNewFourSc}{$-$3.6}
\newcommand{\didAuditInvalidStrongSeenTwoSc}{$-$14.9}

\newcommand{\diffProtoHoMinusPubChildNewFourSc}{$-$1.3}
\newcommand{\diffProtoHoMinusPubChildNewTwoSc}{$-$0.1}
\newcommand{\diffProtoHoMinusPubChildSeenFourSc}{$-$1.2}
\newcommand{\diffProtoHoMinusPubChildSeenTwoSc}{$-$1.7}
\newcommand{\diffProtoTIntTunedWebMinusPubChildNewFourSc}{+11.7}
\newcommand{\diffProtoTIntTunedWebMinusPubChildNewTwoSc}{+5.3}
\newcommand{\diffProtoTIntTunedWebMinusPubChildSeenFourSc}{+9.2}
\newcommand{\diffProtoTIntTunedWebMinusPubChildSeenTwoSc}{+3.8}
\newcommand{\diffProtoTIntWebMinusPubChildNewFourSc}{$-$2.2}
\newcommand{\diffProtoTIntWebMinusPubChildNewTwoSc}{$-$0.4}
\newcommand{\diffProtoTIntWebMinusPubChildSeenFourSc}{$-$11.2}
\newcommand{\diffProtoTIntWebMinusPubChildSeenTwoSc}{$-$8.9}
\newcommand{\diffProtoTunedWebMinusPubChildNewFourSc}{+12.5}
\newcommand{\diffProtoTunedWebMinusPubChildNewTwoSc}{+5.8}
\newcommand{\diffProtoTunedWebMinusPubChildSeenFourSc}{+9.1}
\newcommand{\diffProtoTunedWebMinusPubChildSeenTwoSc}{+4.1}
\newcommand{\diffProtoWebMinusHoNewFourSc}{$-$1.3}
\newcommand{\diffProtoWebMinusHoNewTwoSc}{$-$0.7}
\newcommand{\diffProtoWebMinusHoSeenFourSc}{$-$9.2}
\newcommand{\diffProtoWebMinusHoSeenTwoSc}{$-$6.8}
\newcommand{\diffProtoWebMinusPubChildNewFourSc}{$-$2.7}
\newcommand{\diffProtoWebMinusPubChildNewTwoSc}{$-$0.8}
\newcommand{\diffProtoWebMinusPubChildSeenFourSc}{$-$10.4}
\newcommand{\diffProtoWebMinusPubChildSeenTwoSc}{$-$8.6}
\newcommand{\diffPubHoFrozenStdKonkle}{+1.7}
\newcommand{\diffPubHoFrozenStdNewFourSc}{+1.7}
\newcommand{\diffPubHoFrozenStdSeenTwoSc}{+0.5}
\newcommand{\diffPubHoFrozenStdSelectedKonkle}{+0.8}
\newcommand{\diffPubHoFrozenStdSelectedNewFourSc}{+1.4}
\newcommand{\diffPubHoFrozenStdSelectedSeenTwoSc}{+0.1}
\newcommand{\diffPubHoFrozenStrongKonkle}{$-$0.4}
\newcommand{\diffPubHoFrozenStrongNewFourSc}{+0.9}
\newcommand{\diffPubHoFrozenStrongSeenTwoSc}{+0.3}
\newcommand{\diffSslDOneStdKonkle}{$-$0.7}
\newcommand{\diffSslDOneStdNewFourSc}{$-$7.3}
\newcommand{\diffSslDOneStdSeenTwoSc}{$-$3.2}
\newcommand{\diffSslDOneStdSelectedKonkle}{$-$9.6}
\newcommand{\diffSslDOneStdSelectedNewFourSc}{$-$9.5}
\newcommand{\diffSslDOneStdSelectedSeenTwoSc}{$-$7.7}
\newcommand{\diffSslDOneStrongKonkle}{$-$11.7}
\newcommand{\diffSslDOneStrongKonkleSeedOne}{$-$13.4}
\newcommand{\diffSslDOneStrongKonkleSeedZero}{$-$9.9}
\newcommand{\diffSslDOneStrongNewFourSc}{$-$15.5}
\newcommand{\diffSslDOneStrongNewFourScSeedOne}{$-$15.9}
\newcommand{\diffSslDOneStrongNewFourScSeedZero}{$-$15.2}
\newcommand{\diffSslDOneStrongSeenTwoSc}{$-$7.3}
\newcommand{\diffSslDOneStrongSeenTwoScSeedOne}{$-$7.6}
\newcommand{\diffSslDOneStrongSeenTwoScSeedZero}{$-$7.0}
\newcommand{\diffSslDThreeStrongNewFourSc}{$-$23.4}
\newcommand{\diffSslDThreeStrongSeenTwoSc}{$-$16.6}
\newcommand{\diffSslDTwoStrongNewFourSc}{$-$21.9}
\newcommand{\diffSslDTwoStrongSeenTwoSc}{$-$14.1}
\newcommand{\diffSslDTwoVsLoraArmStrongNewFourSc}{$-$22.3}
\newcommand{\diffSslDTwoVsLoraArmStrongSeenTwoSc}{$-$15.4}
\newcommand{\diffSslOneNNKonkle}{$-$4.5}
\newcommand{\diffSslProtoNewFourSc}{$-$6.2}
\newcommand{\diffSslProtoSeenTwoSc}{+2.3}
\newcommand{\diffSslSensLargeStrongKonkle}{$-$15.0}
\newcommand{\diffSslSensLargeStrongNewFourSc}{$-$19.5}
\newcommand{\diffSslSensLargeStrongSeenTwoSc}{$-$11.1}
\newcommand{\diffSslStockPublicStrongNewFourSc}{$-$0.5}
\newcommand{\diffSslStockPublicStrongSeenTwoSc}{+0.6}
\newcommand{\excessHomeLovoChildBFour}{13.4}
\newcommand{\excessNullPermChildB}{0.0}
\newcommand{\excessNullPermWebB}{0.0}
\newcommand{\excessNullShufChildB}{0.8}
\newcommand{\excessNullShufWebB}{$-$0.3}
\newcommand{\excessPfxHomeStdChildBDeltaNewFourPool}{+0.4}
\newcommand{\gainAllPairsStdKonkle}{+2.3}
\newcommand{\gainAllPairsStdNew}{+2.4}
\newcommand{\gainAllPairsStdSeen}{+2.3}
\newcommand{\gainAuditBothStdChildBNewFourSc}{+6.7}
\newcommand{\gainAuditBothStdChildBSeenTwoSc}{+6.3}
\newcommand{\gainAuditBothStdWebBNewFourSc}{+14.5}
\newcommand{\gainAuditBothStdWebBSeenTwoSc}{+4.0}
\newcommand{\gainAuditBothStrongChildBNewFourSc}{+10.4}
\newcommand{\gainAuditBothStrongChildBSeenTwoSc}{+6.2}
\newcommand{\gainAuditBothStrongWebBNewFourSc}{+10.1}
\newcommand{\gainAuditBothStrongWebBSeenTwoSc}{+2.4}
\newcommand{\gainAuditInvalidStdChildBNewFourSc}{+2.2}
\newcommand{\gainAuditInvalidStdChildBSeenTwoSc}{$-$1.6}
\newcommand{\gainAuditInvalidStdWebBNewFourSc}{+13.8}
\newcommand{\gainAuditInvalidStdWebBSeenTwoSc}{+17.1}
\newcommand{\gainAuditInvalidStrongChildBNewFourSc}{0.0}
\newcommand{\gainAuditInvalidStrongChildBSeenTwoSc}{+5.4}
\newcommand{\gainAuditInvalidStrongWebBNewFourSc}{+4.0}
\newcommand{\gainAuditInvalidStrongWebBSeenTwoSc}{+19.3}
\newcommand{\gainChildWtStdChildBNewFourSc}{+6.6}
\newcommand{\gainChildWtStdChildBSeenTwoSc}{+7.2}
\newcommand{\gainChildWtStdWebBNewFourSc}{+11.4}
\newcommand{\gainChildWtStdWebBSeenTwoSc}{+8.5}
\newcommand{\gainChildWtStrongChildBNewFourSc}{+5.0}
\newcommand{\gainChildWtStrongChildBNewNoSharedFourSc}{+1.2}
\newcommand{\gainChildWtStrongChildBNewSharedFourSc}{+8.7}
\newcommand{\gainChildWtStrongChildBSeenTwoSc}{+7.3}
\newcommand{\gainChildWtStrongWebBNewFourSc}{+10.2}
\newcommand{\gainChildWtStrongWebBSeenTwoSc}{+6.1}
\newcommand{\gainClipStdKonkle}{+1.2}
\newcommand{\gainClipStdNew}{+1.6}
\newcommand{\gainClipStdSeen}{+3.5}

\newcommand{\gainConfirmedStdChildBNewFourSc}{+8.3}
\newcommand{\gainConfirmedStdWebBNewFourSc}{+12.9}
\newcommand{\gainConfirmedStrongChildBNewFourSc}{+3.8}
\newcommand{\gainConfirmedStrongWebBNewFourSc}{+15.6}
\newcommand{\gainDiagHomeCenteringChildBKonkle}{$-$1.0}
\newcommand{\gainDiagHomeCenteringChildBNew}{$-$0.1}
\newcommand{\gainDiagHomeCenteringChildBSeen}{$-$0.9}
\newcommand{\gainDiagHomeCenteringWebBKonkle}{+0.5}
\newcommand{\gainDiagHomeCenteringWebBNew}{$-$0.1}
\newcommand{\gainDiagHomeCenteringWebBSeen}{$-$0.4}
\newcommand{\gainDiagLinearMapChildBKonkle}{$-$0.4}
\newcommand{\gainDiagLinearMapChildBNew}{+1.3}
\newcommand{\gainDiagLinearMapChildBSeen}{+0.1}
\newcommand{\gainDiagObjectCropsChildBKonkle}{+11.3}
\newcommand{\gainDiagObjectCropsChildBNew}{$-$1.6}
\newcommand{\gainDiagObjectCropsChildBSeen}{$-$4.2}
\newcommand{\gainDiagObjectCropsWebBKonkle}{+8.7}
\newcommand{\gainDiagObjectCropsWebBNew}{$-$4.5}
\newcommand{\gainDiagObjectCropsWebBSeen}{$-$4.2}
\newcommand{\gainDiagSameHomeNegChildBKonkle}{$-$1.1}
\newcommand{\gainDiagSameHomeNegChildBNew}{$-$0.1}
\newcommand{\gainDiagSameHomeNegChildBSeen}{$-$0.2}
\newcommand{\gainDiagSameHomeNegWebBKonkle}{$-$0.8}
\newcommand{\gainDiagSameHomeNegWebBNew}{$-$0.9}
\newcommand{\gainDiagSameHomeNegWebBSeen}{+0.2}
\newcommand{\gainDiagWhiteningChildBKonkle}{$-$4.3}
\newcommand{\gainDiagWhiteningChildBNew}{$-$2.5}
\newcommand{\gainDiagWhiteningChildBSeen}{$-$1.7}
\newcommand{\gainDiagWhiteningWebBKonkle}{$-$3.8}
\newcommand{\gainDiagWhiteningWebBNew}{$-$1.9}
\newcommand{\gainDiagWhiteningWebBSeen}{$-$0.7}

\newcommand{\gainEndToEndChildBOverWebLStdNewFourSc}{+1.1}
\newcommand{\gainEndToEndChildBOverWebLStdSeenTwoSc}{+1.3}
\newcommand{\gainGapDaysStdChildBSeenFourSc}{+15.6}
\newcommand{\gainGapDaysStdChildBSeenTwoSc}{+11.1}
\newcommand{\gainGapDaysStrongChildBSeenFourSc}{+18.3}
\newcommand{\gainGapDaysStrongChildBSeenTwoSc}{+9.7}
\newcommand{\gainHoStdKonkle}{+2.7}
\newcommand{\gainHoStdNewFourSc}{+7.8}
\newcommand{\gainHoStdNewFourScSeedOne}{+7.7}
\newcommand{\gainHoStdNewFourScSeedZero}{+7.8}
\newcommand{\gainHoStdSeenTwoSc}{+6.5}
\newcommand{\gainHoStdSeenTwoScSeedOne}{+6.6}
\newcommand{\gainHoStdSeenTwoScSeedZero}{+6.5}
\newcommand{\gainHoStrongKonkle}{0.0}
\newcommand{\gainHoStrongNewFourSc}{+7.4}
\newcommand{\gainHoStrongNewFourScSeedOne}{+6.9}
\newcommand{\gainHoStrongNewFourScSeedZero}{+7.9}
\newcommand{\gainHoStrongSeenTwoSc}{+6.9}
\newcommand{\gainHoStrongSeenTwoScSeedOne}{+7.1}
\newcommand{\gainHoStrongSeenTwoScSeedZero}{+6.7}
\newcommand{\gainItemWtStdChildBNewFourSc}{+7.4}
\newcommand{\gainItemWtStdChildBSeenTwoSc}{+6.6}
\newcommand{\gainItemWtStdWebBNewFourSc}{+11.7}
\newcommand{\gainItemWtStdWebBSeenTwoSc}{+6.5}
\newcommand{\gainItemWtStrongChildBNewFourSc}{+6.6}
\newcommand{\gainItemWtStrongChildBNewNoSharedFourSc}{+2.3}
\newcommand{\gainItemWtStrongChildBNewSharedFourSc}{+9.0}
\newcommand{\gainItemWtStrongChildBNewTwoSc}{+4.8}
\newcommand{\gainItemWtStrongChildBSeenFourSc}{+12.4}
\newcommand{\gainItemWtStrongChildBSeenTwoSc}{+7.1}
\newcommand{\gainItemWtStrongWebBNewFourSc}{+10.4}
\newcommand{\gainItemWtStrongWebBSeenTwoSc}{+4.3}
\newcommand{\gainOneJudgeStdKonkle}{+1.0}
\newcommand{\gainOneJudgeStdNew}{+5.6}
\newcommand{\gainOneJudgeStdSeen}{+6.9}
\newcommand{\gainPfxEndToEndChildBNoSharedNewFourSc}{+21.0}
\newcommand{\gainPfxEndToEndChildBSharedNewFourSc}{+22.7}
\newcommand{\gainPfxStdChildBDeltaNewFourSc}{+4.3}
\newcommand{\gainPfxStdChildBNoSharedNewFourSc}{+4.7}
\newcommand{\gainPfxStdChildBSharedNewFourSc}{+9.0}
\newcommand{\gainPfxStrongChildBNoSharedNewFourSc}{+2.3}
\newcommand{\gainPfxStrongChildBSharedNewFourSc}{+9.0}
\newcommand{\gainPfxStrongWebBDeltaNewFourSc}{+1.5}
\newcommand{\gainProbeCoTrainedChildBNew}{+6.8}
\newcommand{\gainProbeCoTrainedChildBSeen}{+7.2}
\newcommand{\gainProbeFreshAllChildBNew}{+5.7}
\newcommand{\gainProbeFreshStdChildBNew}{+9.3}
\newcommand{\gainProbeFreshStrongChildBKonkle}{+1.8}
\newcommand{\gainProbeFreshStrongChildBNew}{+6.4}
\newcommand{\gainProbeFreshStrongChildBSeen}{+6.7}
\newcommand{\gainProbeOneNNChildBKonkle}{$-$0.8}
\newcommand{\gainProbeOneNNWebBKonkle}{+0.1}
\newcommand{\gainProbeProtoChildBNew}{+13.2}
\newcommand{\gainProbeProtoChildBSeen}{+13.8}
\newcommand{\gainProbeProtoWebBNew}{+28.4}
\newcommand{\gainProbeProtoWebBSeen}{+26.5}
\newcommand{\gainSameDayStdChildBSeenFourSc}{+10.1}
\newcommand{\gainSameDayStdChildBSeenTwoSc}{+6.4}
\newcommand{\gainSameDayStrongChildBSeenFourSc}{+12.1}
\newcommand{\gainSameDayStrongChildBSeenTwoSc}{+6.9}
\newcommand{\gainSplitCatDiffTwoSc}{+3.5}
\newcommand{\gainSplitCatKnownTwoSc}{+7.6}
\newcommand{\gainSplitCatNovelTwoSc}{+4.1}
\newcommand{\gainSplitHeadDiffFourSc}{+8.2}
\newcommand{\gainThreeAFullChildBSeen}{+5.4}
\newcommand{\gainThreeALoraChildBSeen}{+6.7}
\newcommand{\gainThreeALpFtChildBSeen}{+4.4}
\newcommand{\gainTrankStdKonkle}{+3.0}
\newcommand{\gainTrankStdNew}{+1.3}
\newcommand{\gainTrankStdSeen}{+1.5}
\newcommand{\gainTwoJudgeStdKonkle}{+1.9}
\newcommand{\gainTwoJudgeStdNew}{+7.4}
\newcommand{\gainTwoJudgeStdSeen}{+6.6}
\newcommand{\gainTwoJudgeStrongKonkle}{+2.4}
\newcommand{\gainTwoJudgeStrongNew}{+6.6}
\newcommand{\gainTwoJudgeStrongSeen}{+7.1}
\newcommand{\gainWebTwoJudgeStdKonkle}{+3.2}
\newcommand{\gainWebTwoJudgeStdNew}{+11.7}
\newcommand{\gainWebTwoJudgeStdSeen}{+6.5}
\newcommand{\gainWebTwoJudgeStrongKonkle}{+6.2}
\newcommand{\gainWebTwoJudgeStrongNew}{+10.4}
\newcommand{\gainWebTwoJudgeStrongSeen}{+4.3}
\newcommand{\gapDaysMaxSeen}{9}
\newcommand{\gapDaysMedianSeen}{0}
\newcommand{\gapDaysPNinetyFiveSeen}{1}
\newcommand{\gapDaysPNinetySeen}{0}
\newcommand{\gapKonkleChangeStdToLoraSeedsZeroOne}{+6.9}
\newcommand{\gapKonkleChangeStdToStrongSeedsZeroOne}{+4.0}
\newcommand{\gapKonkleChangeStrongToLoraSeedsZeroOne}{+2.9}
\newcommand{\gapKonkleStageLoraSeedsZeroOne}{36.2}
\newcommand{\gapKonkleStageStdSeedsZeroOne}{29.3}
\newcommand{\gapKonkleStageStrongSeedsZeroOne}{33.3}
\newcommand{\gapPfxStdFrozenWebLChildBDeltaNewFourSc}{+2.9}
\newcommand{\gapRecNewFourPool}{21.9}
\newcommand{\gapRecNewFourSc}{21.0}
\newcommand{\gapRecSeenFourPool}{17.8}
\newcommand{\gapRecSeenFourSc}{21.0}
\newcommand{\gapSslWebStockStrongNewFourSc}{+9.5}
\newcommand{\gapSslWebStockStrongSeenTwoSc}{+8.0}
\newcommand{\gtItemWtDidStrongSeedsZeroOneNewFourSc}{$-$3.7}
\newcommand{\gtItemWtDidStrongSeedsZeroOneNewTwoSc}{0.0}
\newcommand{\gtItemWtDidStrongSeedsZeroOneSeenFourSc}{+3.7}
\newcommand{\gtItemWtDidStrongSeedsZeroOneSeenTwoSc}{+2.9}
\newcommand{\gtItemWtGapLoraStrongSeedsZeroOneNewFourSc}{19.8}
\newcommand{\gtItemWtGapLoraStrongSeedsZeroOneNewTwoSc}{10.5}
\newcommand{\gtItemWtGapLoraStrongSeedsZeroOneSeenFourSc}{15.2}
\newcommand{\gtItemWtGapLoraStrongSeedsZeroOneSeenTwoSc}{7.4}
\newcommand{\gtItemWtGapLoraStrongSeedsZeroToTwoNewFourSc}{20.1}
\newcommand{\gtItemWtGapLoraStrongSeedsZeroToTwoNewTwoSc}{10.6}
\newcommand{\gtItemWtGapLoraStrongSeedsZeroToTwoSeenFourSc}{15.3}
\newcommand{\gtItemWtGapLoraStrongSeedsZeroToTwoSeenTwoSc}{7.4}
\newcommand{\gtItemWtGapStdSeedsZeroOneNewFourSc}{13.8}
\newcommand{\gtItemWtGapStdSeedsZeroOneNewTwoSc}{11.1}
\newcommand{\gtItemWtGapStdSeedsZeroOneSeenFourSc}{14.1}
\newcommand{\gtItemWtGapStdSeedsZeroOneSeenTwoSc}{9.1}
\newcommand{\gtItemWtGapStrongSeedsZeroOneNewFourSc}{16.2}
\newcommand{\gtItemWtGapStrongSeedsZeroOneNewTwoSc}{10.5}
\newcommand{\gtItemWtGapStrongSeedsZeroOneSeenFourSc}{18.9}
\newcommand{\gtItemWtGapStrongSeedsZeroOneSeenTwoSc}{10.3}
\newcommand{\gtItemWtGapStrongSeedsZeroToTwoNewFourSc}{16.1}
\newcommand{\gtItemWtGapStrongSeedsZeroToTwoNewTwoSc}{10.3}
\newcommand{\gtItemWtGapStrongSeedsZeroToTwoSeenFourSc}{18.6}
\newcommand{\gtItemWtGapStrongSeedsZeroToTwoSeenTwoSc}{10.3}
\newcommand{\gtTIntDidStrongSeedsZeroOneNewFourSc}{$-$5.2}
\newcommand{\gtTIntDidStrongSeedsZeroOneNewTwoSc}{$-$1.3}
\newcommand{\gtTIntDidStrongSeedsZeroOneSeenFourSc}{+0.6}
\newcommand{\gtTIntDidStrongSeedsZeroOneSeenTwoSc}{+1.5}
\newcommand{\gtTIntGapLoraStrongSeedsZeroOneNewFourSc}{19.6}
\newcommand{\gtTIntGapLoraStrongSeedsZeroOneNewTwoSc}{11.0}
\newcommand{\gtTIntGapLoraStrongSeedsZeroOneSeenFourSc}{16.9}
\newcommand{\gtTIntGapLoraStrongSeedsZeroOneSeenTwoSc}{8.8}
\newcommand{\gtTIntGapLoraStrongSeedsZeroToTwoNewFourSc}{19.8}
\newcommand{\gtTIntGapLoraStrongSeedsZeroToTwoNewTwoSc}{11.1}
\newcommand{\gtTIntGapLoraStrongSeedsZeroToTwoSeenFourSc}{17.1}
\newcommand{\gtTIntGapLoraStrongSeedsZeroToTwoSeenTwoSc}{8.7}
\newcommand{\gtTIntGapStdSeedsZeroOneNewFourSc}{12.8}
\newcommand{\gtTIntGapStdSeedsZeroOneNewTwoSc}{10.5}
\newcommand{\gtTIntGapStdSeedsZeroOneSeenFourSc}{14.1}
\newcommand{\gtTIntGapStdSeedsZeroOneSeenTwoSc}{9.7}
\newcommand{\gtTIntGapStrongSeedsZeroOneNewFourSc}{14.4}
\newcommand{\gtTIntGapStrongSeedsZeroOneNewTwoSc}{9.7}
\newcommand{\gtTIntGapStrongSeedsZeroOneSeenFourSc}{17.5}
\newcommand{\gtTIntGapStrongSeedsZeroOneSeenTwoSc}{10.3}
\newcommand{\gtTIntGapStrongSeedsZeroToTwoNewFourSc}{14.4}
\newcommand{\gtTIntGapStrongSeedsZeroToTwoNewTwoSc}{9.4}
\newcommand{\gtTIntGapStrongSeedsZeroToTwoSeenFourSc}{17.4}
\newcommand{\gtTIntGapStrongSeedsZeroToTwoSeenTwoSc}{10.3}
\newcommand{\hoursPerChildPfxNoShared}{19.2}
\newcommand{\hoursPerChildPfxShared}{68.8}
\newcommand{\infItemWtDidStrongNewFourSc}{$-$4.0}
\newcommand{\infItemWtDidStrongSeenTwoSc}{+2.9}
\newcommand{\infItemWtGroupStdChildBDeltaNewFourSc}{+4.3}
\newcommand{\infItemWtGroupStrongChildBDeltaNewFourSc}{+6.7}
\newcommand{\infItemWtGroupStrongChildBDeltaNewTwoSc}{+3.6}
\newcommand{\infItemWtGroupStrongChildBNoSharedNewFourSc}{+2.3}
\newcommand{\infItemWtLoraStdChildBNewFourSc}{+7.4}
\newcommand{\infItemWtLoraStdChildBNewTwoSc}{+6.0}
\newcommand{\infItemWtLoraStrongChildBNewFourSc}{+6.6}
\newcommand{\infItemWtLoraStrongChildBNewTwoSc}{+4.8}
\newcommand{\infItemWtLoraStrongWebBNewFourSc}{+10.4}
\newcommand{\infItemWtSelVsAllPairsNewFourSc}{+5.3}
\newcommand{\infItemWtSelVsAllPairsSeenTwoSc}{+4.1}
\newcommand{\infItemWtSelVsClipNewFourSc}{+6.1}
\newcommand{\infItemWtSelVsTrankNewFourSc}{+6.4}
\newcommand{\infItemWtStepOneThreeMinusFourNewFourSc}{+10.7}
\newcommand{\infItemWtStepOneThreeMinusFourSeenTwoSc}{$-$1.3}
\newcommand{\infItemWtStepThreeMinusFourNewFourSc}{+3.8}
\newcommand{\infItemWtStepThreeMinusFourSeenTwoSc}{$-$1.8}
\newcommand{\infSignFlipPDidStrongNewFourSc}{0.002}
\newcommand{\infSignFlipPDidStrongSeenTwoSc}{0.161}
\newcommand{\infSignFlipPGroupStdChildBDeltaNewFourSc}{0.026}
\newcommand{\infSignFlipPGroupStrongChildBDeltaNewFourSc}{0.008}
\newcommand{\infSignFlipPGroupStrongChildBDeltaNewTwoSc}{0.070}
\newcommand{\infSignFlipPGroupStrongChildBNoSharedNewFourSc}{0.484}
\newcommand{\infSignFlipPLoraStdChildBNewFourSc}{$<$0.001}
\newcommand{\infSignFlipPLoraStdChildBNewTwoSc}{$<$0.001}
\newcommand{\infSignFlipPLoraStrongChildBNewFourSc}{0.006}
\newcommand{\infSignFlipPLoraStrongChildBNewTwoSc}{0.016}
\newcommand{\infSignFlipPLoraStrongWebBNewFourSc}{$<$0.001}
\newcommand{\infSignFlipPSelVsAllPairsNewFourSc}{$<$0.001}
\newcommand{\infSignFlipPSelVsAllPairsSeenTwoSc}{0.004}
\newcommand{\infSignFlipPSelVsClipNewFourSc}{$<$0.001}
\newcommand{\infSignFlipPSelVsTrankNewFourSc}{$<$0.001}
\newcommand{\infSignFlipPStepOneThreeMinusFourNewFourSc}{$<$0.001}
\newcommand{\infSignFlipPStepOneThreeMinusFourSeenTwoSc}{0.816}
\newcommand{\infSignFlipPStepThreeMinusFourNewFourSc}{0.016}
\newcommand{\infSignFlipPStepThreeMinusFourSeenTwoSc}{0.474}
\newcommand{\infTIntDidStrongNewFourSc}{$-$5.4}
\newcommand{\infTIntDidStrongSeenTwoSc}{+1.5}
\newcommand{\infTIntGroupStdChildBDeltaNewFourSc}{+3.6}
\newcommand{\infTIntGroupStrongChildBDeltaNewFourSc}{+7.6}
\newcommand{\infTIntGroupStrongChildBDeltaNewTwoSc}{+4.5}
\newcommand{\infTIntGroupStrongChildBNoSharedNewFourSc}{+1.2}
\newcommand{\infTIntGroupStrongChildBSharedNewFourSc}{+8.7}
\newcommand{\infTIntLoraStdChildBNewFourSc}{+6.6}
\newcommand{\infTIntLoraStdChildBNewTwoSc}{+5.1}
\newcommand{\infTIntLoraStrongChildBNewFourSc}{+5.0}
\newcommand{\infTIntLoraStrongChildBNewTwoSc}{+3.5}
\newcommand{\infTIntLoraStrongWebBNewFourSc}{+10.2}
\newcommand{\infTIntSelVsAllPairsNewFourSc}{+4.9}
\newcommand{\infTIntSelVsAllPairsSeenTwoSc}{+4.8}
\newcommand{\infTIntSelVsClipNewFourSc}{+6.6}
\newcommand{\infTIntSelVsTrankNewFourSc}{+6.3}
\newcommand{\infTIntStepOneThreeMinusFourNewFourSc}{+13.8}
\newcommand{\infTIntStepOneThreeMinusFourSeenTwoSc}{+0.5}
\newcommand{\infTIntStepThreeMinusFourNewFourSc}{+6.0}
\newcommand{\infTIntStepThreeMinusFourSeenTwoSc}{$-$1.2}
\newcommand{\inflAllZsClipNewFour}{+1.7}
\newcommand{\inflAllZsClipSeenFour}{+1.0}
\newcommand{\inflAllZsPeNewFour}{+0.8}
\newcommand{\inflAllZsPeSeenFour}{+0.1}
\newcommand{\inflAllZsSiglipNewFour}{$-$0.5}
\newcommand{\inflAllZsSiglipSeenFour}{$-$0.3}
\newcommand{\inflArmStrongChildBSeenFour}{+1.7}
\newcommand{\inflAuditStdChildBNewFour}{$-$5.0}
\newcommand{\inflAuditStdChildBSeenFour}{+8.3}
\newcommand{\inflAuditStdChildLNewFour}{$-$0.2}
\newcommand{\inflAuditStdChildLSeenFour}{+4.8}
\newcommand{\inflAuditStdWebBNewFour}{$-$1.3}
\newcommand{\inflAuditStdWebBSeenFour}{+3.8}
\newcommand{\inflAuditStdWebLNewFour}{$-$1.2}
\newcommand{\inflAuditStdWebLSeenFour}{+1.5}
\newcommand{\inflAuditStrongChildBNewFour}{$-$0.8}
\newcommand{\inflAuditStrongChildBSeenFour}{+5.8}
\newcommand{\inflAuditStrongWebBNewFour}{+0.7}
\newcommand{\inflAuditStrongWebBSeenFour}{+3.2}
\newcommand{\inflAuditValidStdChildBNewFour}{$-$5.0}
\newcommand{\inflAuditValidStdChildBSeenFour}{+8.0}
\newcommand{\inflAuditValidStdChildLNewFour}{+0.1}
\newcommand{\inflAuditValidStdChildLSeenFour}{+5.0}
\newcommand{\inflAuditValidStdWebBNewFour}{$-$1.2}
\newcommand{\inflAuditValidStdWebBSeenFour}{+4.3}
\newcommand{\inflAuditValidStdWebLNewFour}{$-$1.4}
\newcommand{\inflAuditValidStdWebLSeenFour}{+2.0}
\newcommand{\inflAuditValidStrongChildBNewFour}{$-$0.5}
\newcommand{\inflAuditValidStrongChildBSeenFour}{+5.8}
\newcommand{\inflAuditValidStrongWebBNewFour}{+0.9}
\newcommand{\inflAuditValidStrongWebBSeenFour}{+2.6}
\newcommand{\inflAuditValidZsClipNewFour}{+0.3}
\newcommand{\inflAuditValidZsClipSeenFour}{+2.8}
\newcommand{\inflAuditValidZsPeNewFour}{+0.9}
\newcommand{\inflAuditValidZsPeSeenFour}{+1.4}
\newcommand{\inflAuditValidZsSiglipNewFour}{$-$0.3}
\newcommand{\inflAuditValidZsSiglipSeenFour}{+1.4}
\newcommand{\inflAuditZsClipNewFour}{+0.7}
\newcommand{\inflAuditZsClipSeenFour}{+3.7}
\newcommand{\inflAuditZsPeNewFour}{+0.8}
\newcommand{\inflAuditZsPeSeenFour}{+2.3}
\newcommand{\inflAuditZsSiglipNewFour}{$-$0.5}
\newcommand{\inflAuditZsSiglipSeenFour}{+1.2}
\newcommand{\inflChgStdChildBSeenFour}{$-$1.6}
\newcommand{\inflChgStrongChildBSeenFour}{$-$1.6}
\newcommand{\inflCtlStrongChildBSeenFour}{+3.3}
\newcommand{\inflPfxStdChildBDeltaNewFour}{+2.6}
\newcommand{\judgePrecAdjusted}{0.508}
\newcommand{\judgePrecLenient}{0.91}
\newcommand{\judgePrecStrict}{0.535}
\newcommand{\konkleTolerance}{2.0}

\newcommand{\labelSslStockGate}{accepted}
\newcommand{\logitChildMeanLoraDidStrongPubSeedsZeroToTwoNewFourSc}{$-$0.44}
\newcommand{\logitChildMeanLoraDidStrongPubSeedsZeroToTwoNewTwoSc}{$-$0.33}
\newcommand{\logitChildMeanLoraDidStrongPubSeedsZeroToTwoSeenFourSc}{$-$0.16}
\newcommand{\logitChildMeanLoraDidStrongPubSeedsZeroToTwoSeenTwoSc}{$-$0.13}
\newcommand{\logitItemWtGapChangeStdToLoraPubSeedsZeroOneNewFourSc}{0.34}
\newcommand{\logitItemWtGapChangeStdToLoraPubSeedsZeroOneNewTwoSc}{0.18}
\newcommand{\logitItemWtGapChangeStdToLoraPubSeedsZeroOneSeenFourSc}{0.65}
\newcommand{\logitItemWtGapChangeStdToLoraPubSeedsZeroOneSeenTwoSc}{0.54}
\newcommand{\logitItemWtGapLoraPubSeedsZeroOneNewFourSc}{1.21}
\newcommand{\logitItemWtGapLoraPubSeedsZeroOneNewTwoSc}{1.13}
\newcommand{\logitItemWtGapLoraPubSeedsZeroOneSeenFourSc}{1.41}
\newcommand{\logitItemWtGapLoraPubSeedsZeroOneSeenTwoSc}{1.30}
\newcommand{\logitItemWtGapStdPubSeedsZeroOneNewFourSc}{0.87}
\newcommand{\logitItemWtGapStdPubSeedsZeroOneNewTwoSc}{0.94}
\newcommand{\logitItemWtGapStdPubSeedsZeroOneSeenFourSc}{0.76}
\newcommand{\logitItemWtGapStdPubSeedsZeroOneSeenTwoSc}{0.76}
\newcommand{\logitItemWtGapStrongPubSeedsZeroOneNewFourSc}{0.88}
\newcommand{\logitItemWtGapStrongPubSeedsZeroOneNewTwoSc}{0.92}
\newcommand{\logitItemWtGapStrongPubSeedsZeroOneSeenFourSc}{1.17}
\newcommand{\logitItemWtGapStrongPubSeedsZeroOneSeenTwoSc}{1.12}
\newcommand{\logitItemWtLoraDidStrongPubSeedsZeroOneNewFourSc}{$-$0.33}
\newcommand{\logitItemWtLoraDidStrongPubSeedsZeroOneNewTwoSc}{$-$0.20}
\newcommand{\logitItemWtLoraDidStrongPubSeedsZeroOneSeenFourSc}{$-$0.25}
\newcommand{\logitItemWtLoraDidStrongPubSeedsZeroOneSeenTwoSc}{$-$0.18}
\newcommand{\looMaxStdChildBNewFour}{+4.9}
\newcommand{\looMaxStrongChildBNewFour}{+7.9}
\newcommand{\looMinStdChildBNewFour}{+3.5}
\newcommand{\looMinStrongChildBNewFour}{+5.7}
\newcommand{\loraAlpha}{32}
\newcommand{\loraEncoderLr}{$10^{-4}$}
\newcommand{\loraRank}{16}
\newcommand{\nAuditAccAllChildrenNewFourSc}{14}
\newcommand{\nAuditAccAllChildrenSeenTwoSc}{21}
\newcommand{\nAuditAccAllTrialsNewFourSc}{600}
\newcommand{\nAuditAccAllTrialsSeenTwoSc}{600}
\newcommand{\nAuditAccBothChildrenNewFourSc}{14}
\newcommand{\nAuditAccBothChildrenSeenTwoSc}{19}
\newcommand{\nAuditAccBothTrialsNewFourSc}{508}
\newcommand{\nAuditAccBothTrialsSeenTwoSc}{448}
\newcommand{\nAuditAccInvalidChildrenNewFourSc}{13}
\newcommand{\nAuditAccInvalidChildrenSeenTwoSc}{20}
\newcommand{\nAuditAccInvalidTrialsNewFourSc}{92}
\newcommand{\nAuditAccInvalidTrialsSeenTwoSc}{152}
\newcommand{\nAuditFoilRatedSeenPool}{28}
\newcommand{\nAuditFoilSlotsSeenPool}{1,800}
\newcommand{\nAuditSampleTrialsSeenTwo}{600}
\newcommand{\nAuditTargetsSeen}{150}
\newcommand{\nCatNew}{228}
\newcommand{\nCatSeen}{585}
\newcommand{\nChildAllStrongNewFourSc}{14}
\newcommand{\nChildPosStrongNewFourSc}{10}
\newcommand{\nChildWtStrongChildBNewFourSc}{14}
\newcommand{\nChildWtStrongChildBSeenTwoSc}{23}
\newcommand{\nChildrenHoPool}{37}
\newcommand{\nChildrenNew}{14}
\newcommand{\nChildrenPublic}{51}
\newcommand{\nChildrenSeen}{26}
\newcommand{\nChildrenSeenDev}{23}
\newcommand{\nChildrenSeenGapDays}{11}
\newcommand{\nChildrenSeenSameDay}{25}
\newcommand{\nChildrenTrain}{31}
\newcommand{\nConfirmedNew}{500}
\newcommand{\nEpochs}{20}
\newcommand{\nFoilDraws}{4}
\newcommand{\nFramesHoPool}{6,647,371}
\newcommand{\nHoldoutInherited}{210}
\newcommand{\nHoldoutNewFinal}{1,074}
\newcommand{\nHoldoutPerChildFewestMax}{3}
\newcommand{\nHoldoutTotalFirst}{923}
\newcommand{\nHoursHoPool}{1,848.3}
\newcommand{\nHoursPublic}{2,701}
\newcommand{\nItemsNewAll}{1,169}
\newcommand{\nItemsNewTest}{1,169}
\newcommand{\nItemsNewTestCap}{1,100}
\newcommand{\nItemsSeenAll}{1,920}
\newcommand{\nItemsSeenDev}{572}
\newcommand{\nItemsSeenGapDays}{67}
\newcommand{\nItemsSeenSameDay}{1,234}
\newcommand{\nItemsSeenTest}{1,348}
\newcommand{\nItemsSeenTestCap}{1,301}
\newcommand{\nJudgeCardHumanLabels}{99}
\newcommand{\nJudgeCardPairs}{200}
\newcommand{\nLogitChildMeanChildrenNew}{14}
\newcommand{\nLogitChildMeanChildrenSeen}{15}

\newcommand{\nLogitDidRows}{24}
\newcommand{\nLogitGapCellsPub}{12}
\newcommand{\nMinPairsHeadNoun}{5}
\newcommand{\nNewNoShared}{7}
\newcommand{\nNewShared}{7}
\newcommand{\nPairsOneJudge}{70,460}
\newcommand{\nPairsTrainKnown}{736,899}
\newcommand{\nPairsTwoJudge}{41,408}
\newcommand{\nPermSplits}{3,432}
\newcommand{\nPermStatsTried}{28}
\newcommand{\nScopeChildPosHoStrongNewFourSc}{13}
\newcommand{\nScopeChildPosPubTwoSeedsStrongNewFourSc}{11}
\newcommand{\nSeedsAllPairsStd}{3}
\newcommand{\nSeedsClipStd}{3}
\newcommand{\nSeedsOneJudgeStd}{5}
\newcommand{\nSeedsTrankStd}{3}
\newcommand{\nSeedsTwoJudgeStd}{5}
\newcommand{\nSeedsTwoJudgeStrong}{5}
\newcommand{\nSeedsWebTwoJudgeStd}{3}
\newcommand{\nSeedsWebTwoJudgeStrong}{3}
\newcommand{\nSplitCatKnown}{1,104}
\newcommand{\nSplitCatNovel}{197}
\newcommand{\nSplitHeadKnown}{1,183}
\newcommand{\nSplitHeadNovel}{118}
\newcommand{\nVideosHeldout}{1,284}
\newcommand{\nVideosHoPool}{10,883}
\newcommand{\nVideosPool}{7,352}
\newcommand{\nVideosSeenItems}{510}

\newcommand{\oneSidedAuditAllSeedsZeroToTwoNewFourSc}{+7.7}
\newcommand{\oneSidedAuditAllSeedsZeroToTwoNewTwoSc}{+5.1}
\newcommand{\oneSidedAuditAllSeedsZeroToTwoSeenFourSc}{+4.8}
\newcommand{\oneSidedAuditAllSeedsZeroToTwoSeenTwoSc}{+2.3}
\newcommand{\oneSidedAuditBothSeedsZeroOneNewFourSc}{+6.0}
\newcommand{\oneSidedAuditBothSeedsZeroOneNewTwoSc}{+4.3}
\newcommand{\oneSidedAuditBothSeedsZeroOneSeenFourSc}{+7.3}
\newcommand{\oneSidedAuditBothSeedsZeroOneSeenTwoSc}{+5.1}
\newcommand{\oneSidedAuditBothSeedsZeroToTwoNewFourSc}{+6.9}
\newcommand{\oneSidedAuditBothSeedsZeroToTwoNewTwoSc}{+4.9}
\newcommand{\oneSidedAuditBothSeedsZeroToTwoSeenFourSc}{+6.6}
\newcommand{\oneSidedAuditBothSeedsZeroToTwoSeenTwoSc}{+4.5}
\newcommand{\oneSidedAuditTIntBothSeedsZeroOneNewFourSc}{+6.7}
\newcommand{\oneSidedAuditTIntBothSeedsZeroOneNewTwoSc}{+4.9}
\newcommand{\oneSidedAuditTIntBothSeedsZeroOneSeenFourSc}{+4.9}
\newcommand{\oneSidedAuditTIntBothSeedsZeroOneSeenTwoSc}{+5.3}
\newcommand{\oneSidedAuditTIntBothSeedsZeroToTwoNewFourSc}{+6.9}
\newcommand{\oneSidedAuditTIntBothSeedsZeroToTwoNewTwoSc}{+5.6}
\newcommand{\oneSidedAuditTIntBothSeedsZeroToTwoSeenFourSc}{+4.4}
\newcommand{\oneSidedAuditTIntBothSeedsZeroToTwoSeenTwoSc}{+4.6}
\newcommand{\oneSidedItemWtChildBSeedsZeroOneNewFourSc}{+9.3}
\newcommand{\oneSidedItemWtChildBSeedsZeroOneNewTwoSc}{+5.2}
\newcommand{\oneSidedItemWtChildBSeedsZeroOneSeenFourSc}{+6.1}
\newcommand{\oneSidedItemWtChildBSeedsZeroOneSeenTwoSc}{+3.1}
\newcommand{\oneSidedItemWtChildBSeedsZeroToTwoNewFourSc}{+9.6}
\newcommand{\oneSidedItemWtChildBSeedsZeroToTwoNewTwoSc}{+5.3}
\newcommand{\oneSidedItemWtChildBSeedsZeroToTwoSeenFourSc}{+6.2}
\newcommand{\oneSidedItemWtChildBSeedsZeroToTwoSeenTwoSc}{+3.1}
\newcommand{\oneSidedItemWtHoChildSeedsZeroOneNewFourSc}{+9.7}
\newcommand{\oneSidedItemWtHoChildSeedsZeroOneNewTwoSc}{+6.7}
\newcommand{\oneSidedItemWtHoChildSeedsZeroOneSeenFourSc}{+7.1}
\newcommand{\oneSidedItemWtHoChildSeedsZeroOneSeenTwoSc}{+3.7}
\newcommand{\oneSidedTIntChildBSeedsZeroOneNewFourSc}{+9.0}
\newcommand{\oneSidedTIntChildBSeedsZeroOneNewTwoSc}{+5.9}
\newcommand{\oneSidedTIntChildBSeedsZeroOneSeenFourSc}{+5.6}
\newcommand{\oneSidedTIntChildBSeedsZeroOneSeenTwoSc}{+2.5}
\newcommand{\oneSidedTIntChildBSeedsZeroToTwoNewFourSc}{+9.6}
\newcommand{\oneSidedTIntChildBSeedsZeroToTwoNewTwoSc}{+6.0}
\newcommand{\oneSidedTIntChildBSeedsZeroToTwoSeenFourSc}{+5.9}
\newcommand{\oneSidedTIntChildBSeedsZeroToTwoSeenTwoSc}{+2.7}
\newcommand{\oneSidedTIntHoChildSeedsZeroOneNewFourSc}{+9.6}
\newcommand{\oneSidedTIntHoChildSeedsZeroOneNewTwoSc}{+7.2}
\newcommand{\oneSidedTIntHoChildSeedsZeroOneSeenFourSc}{+6.1}
\newcommand{\oneSidedTIntHoChildSeedsZeroOneSeenTwoSc}{+3.1}
\newcommand{\pctAuditValidBothNewFour}{84.7}
\newcommand{\pctAuditValidBothNewTwo}{93.7}
\newcommand{\pctAuditValidBothSeenFour}{62.0}
\newcommand{\pctAuditValidBothSeenTwo}{74.7}
\newcommand{\pctChildCap}{15}
\newcommand{\pctControlFalseRejectionNewCumQwen}{10.6}
\newcommand{\pctControlFalseRejectionNewCumSonnet}{10.4}
\newcommand{\pctControlFalseRejectionNewRoundOne}{11.9}
\newcommand{\pctControlFalseRejectionNewRoundThree}{11.5}
\newcommand{\pctControlFalseRejectionNewRoundTwo}{10.0}
\newcommand{\pctControlFalseRejectionSeenCumQwen}{6.0}
\newcommand{\pctControlFalseRejectionSeenRoundOne}{6.3}
\newcommand{\pctControlFalseRejectionSeenRoundThree}{5.7}
\newcommand{\pctControlFalseRejectionSeenRoundTwo}{5.6}
\newcommand{\pctFoilRejectionNewAuditA}{3.1}
\newcommand{\pctFoilRejectionNewAuditB}{2.9}
\newcommand{\pctFoilRejectionNewAuditBoth}{4.7}
\newcommand{\pctFoilRejectionNewCumQwen}{23.0}
\newcommand{\pctFoilRejectionNewCumSonnet}{12.0}
\newcommand{\pctFoilRejectionNewRoundOne}{11.5}
\newcommand{\pctFoilRejectionNewRoundThree}{45.0}
\newcommand{\pctFoilRejectionNewRoundTwo}{28.8}
\newcommand{\pctFoilRejectionSeenAuditA}{6.7}
\newcommand{\pctFoilRejectionSeenAuditB}{6.2}
\newcommand{\pctFoilRejectionSeenAuditBoth}{9.7}
\newcommand{\pctFoilRejectionSeenCumQwen}{23.3}
\newcommand{\pctFoilRejectionSeenRoundOne}{18.7}
\newcommand{\pctFoilRejectionSeenRoundThree}{56.3}
\newcommand{\pctFoilRejectionSeenRoundTwo}{41.7}
\newcommand{\pctHoPoolOfPublic}{68.3}
\newcommand{\pctHoldoutFinalDraw}{15}
\newcommand{\pctHoldoutFirstDraw}{10}
\newcommand{\pctOwnSensitivityNewCumQwen}{98.7}
\newcommand{\pctOwnSensitivityNewCumSonnet}{99.8}
\newcommand{\pctOwnSensitivityNewRoundOne}{98.3}
\newcommand{\pctOwnSensitivityNewRoundThree}{98.5}
\newcommand{\pctOwnSensitivityNewRoundTwo}{98.8}
\newcommand{\pctOwnSensitivitySeenCumQwen}{94.8}
\newcommand{\pctOwnSensitivitySeenRoundOne}{94.7}
\newcommand{\pctOwnSensitivitySeenRoundThree}{94.6}
\newcommand{\pctOwnSensitivitySeenRoundTwo}{95.0}
\newcommand{\pctSameDaySeen}{94.8}
\newcommand{\pctSameDayVideosSeen}{94.9}
\newcommand{\pctTwoJudge}{5.6}

\newcommand{\permPChildMeanSeedsAllFiveTwoSidedStdNewFourSc}{0.026}
\newcommand{\permPChildMeanSeedsAllFiveTwoSidedStdNewTwoSc}{0.006}
\newcommand{\permPChildMeanSeedsAllFiveTwoSidedStrongNewFourSc}{0.008}
\newcommand{\permPChildMeanSeedsAllFiveTwoSidedStrongNewTwoSc}{0.070}

\newcommand{\permPChildMeanSeedsZeroOneTwoSidedStdNewFourSc}{0.123}
\newcommand{\permPChildMeanSeedsZeroOneTwoSidedStdNewTwoSc}{0.236}
\newcommand{\permPChildMeanSeedsZeroOneTwoSidedStrongNewFourSc}{0.018}
\newcommand{\permPChildMeanSeedsZeroOneTwoSidedStrongNewTwoSc}{0.119}

\newcommand{\permPChildMeanSeedsZeroToTwoTwoSidedStdNewFourSc}{0.094}
\newcommand{\permPChildMeanSeedsZeroToTwoTwoSidedStdNewTwoSc}{0.037}
\newcommand{\permPChildMeanSeedsZeroToTwoTwoSidedStrongNewFourSc}{0.014}
\newcommand{\permPChildMeanSeedsZeroToTwoTwoSidedStrongNewTwoSc}{0.057}

\newcommand{\permPItemWtSeedsAllFiveTwoSidedStdNewFourSc}{0.030}
\newcommand{\permPItemWtSeedsAllFiveTwoSidedStdNewTwoSc}{0.002}
\newcommand{\permPItemWtSeedsAllFiveTwoSidedStrongNewFourSc}{0.005}
\newcommand{\permPItemWtSeedsAllFiveTwoSidedStrongNewTwoSc}{0.114}

\newcommand{\permPItemWtSeedsZeroOneTwoSidedStdNewFourSc}{0.111}
\newcommand{\permPItemWtSeedsZeroOneTwoSidedStdNewTwoSc}{0.087}
\newcommand{\permPItemWtSeedsZeroOneTwoSidedStrongNewFourSc}{0.019}
\newcommand{\permPItemWtSeedsZeroOneTwoSidedStrongNewTwoSc}{0.147}

\newcommand{\permPItemWtSeedsZeroToTwoTwoSidedStdNewFourSc}{0.090}
\newcommand{\permPItemWtSeedsZeroToTwoTwoSidedStdNewTwoSc}{0.009}
\newcommand{\permPItemWtSeedsZeroToTwoTwoSidedStrongNewFourSc}{0.010}
\newcommand{\permPItemWtSeedsZeroToTwoTwoSidedStrongNewTwoSc}{0.099}
\newcommand{\poolDiffChildBNewFour}{$-$1.8}
\newcommand{\poolDiffChildBSeenFour}{+4.7}
\newcommand{\poolDiffChildLNewFour}{0.0}
\newcommand{\poolDiffChildLSeenFour}{+4.1}
\newcommand{\poolDiffWebBNewFour}{$-$1.0}
\newcommand{\poolDiffWebBSeenFour}{+2.9}
\newcommand{\poolDiffWebLNewFour}{$-$0.8}
\newcommand{\poolDiffWebLSeenFour}{+1.5}
\newcommand{\precNewFour}{0.84}
\newcommand{\precNewTwo}{0.90}
\newcommand{\precRequired}{0.80}
\newcommand{\precSeenFour}{0.66}
\newcommand{\precSeenTwo}{0.83}
\newcommand{\protoAccHoNewFourSc}{51.7}
\newcommand{\protoAccHoNewTwoSc}{72.0}
\newcommand{\protoAccHoSeenFourSc}{55.5}
\newcommand{\protoAccHoSeenTwoSc}{74.0}
\newcommand{\protoAccPubChildNewFourSc}{53.0}
\newcommand{\protoAccPubChildNewTwoSc}{72.1}
\newcommand{\protoAccPubChildSeenFourSc}{56.7}
\newcommand{\protoAccPubChildSeenTwoSc}{75.7}
\newcommand{\protoAccPubWebNewFourSc}{50.4}
\newcommand{\protoAccPubWebNewTwoSc}{71.3}
\newcommand{\protoAccPubWebSeenFourSc}{46.3}
\newcommand{\protoAccPubWebSeenTwoSc}{67.2}
\newcommand{\protoAccTunedPubChildNewFourSc}{66.2}
\newcommand{\protoAccTunedPubChildNewTwoSc}{82.7}
\newcommand{\protoAccTunedPubChildSeenFourSc}{77.9}
\newcommand{\protoAccTunedPubChildSeenTwoSc}{89.5}
\newcommand{\protoAccTunedPubWebNewFourSc}{78.7}
\newcommand{\protoAccTunedPubWebNewTwoSc}{88.5}
\newcommand{\protoAccTunedPubWebSeenFourSc}{86.9}
\newcommand{\protoAccTunedPubWebSeenTwoSc}{93.6}
\newcommand{\scopeCumulativeHoNewFourSc}{+23.6}
\newcommand{\scopeCumulativePubTwoSeedsNewFourSc}{+22.2}
\newcommand{\scopeGapLoraStrongHoNewFourSc}{20.2}
\newcommand{\scopeGapLoraStrongPubTwoSeedsNewFourSc}{19.8}
\newcommand{\scopeGapStdHoNewFourSc}{15.5}
\newcommand{\scopeGapStdPubTwoSeedsNewFourSc}{13.8}
\newcommand{\scopeGapStrongHoNewFourSc}{17.1}
\newcommand{\scopeGapStrongPubTwoSeedsNewFourSc}{16.2}
\newcommand{\scopeItemWtDiffPubHoStrongGroupNoSharedNewFourSc}{$-$2.7}
\newcommand{\scopeItemWtDiffPubHoStrongGroupSharedNewFourSc}{+0.7}
\newcommand{\scopeItemWtHoStrongGroupDeltaNewFourSc}{+2.6}
\newcommand{\scopeItemWtHoStrongGroupNoSharedNewFourSc}{+5.8}
\newcommand{\scopeItemWtHoStrongGroupSharedNewFourSc}{+8.3}
\newcommand{\scopeItemWtHoStrongSplitCatKnownMinusNovelSeenTwoSc}{+0.6}
\newcommand{\scopeItemWtHoStrongSplitHeadKnownMinusNovelSeenTwoSc}{+2.1}
\newcommand{\scopeItemWtPubTwoSeedsStrongGroupDeltaNewFourSc}{+6.0}
\newcommand{\scopeItemWtPubTwoSeedsStrongGroupNoSharedNewFourSc}{+3.0}
\newcommand{\scopeItemWtPubTwoSeedsStrongGroupSharedNewFourSc}{+9.0}
\newcommand{\scopeItemWtPubTwoSeedsStrongSplitCatKnownMinusNovelSeenTwoSc}{+2.9}
\newcommand{\scopeItemWtPubTwoSeedsStrongSplitHeadKnownMinusNovelSeenTwoSc}{+3.7}
\newcommand{\scopeKonkleGainHoStrong}{0.0}
\newcommand{\scopeKonkleGainPubTwoSeedsStrong}{+3.2}
\newcommand{\scopePermPHoStrongGroupDeltaNewFourSc}{0.462}
\newcommand{\scopePermPPubTwoSeedsStrongGroupDeltaNewFourSc}{0.018}
\newcommand{\scopeSignFlipPDiffPubHoStrongGroupNoSharedNewFourSc}{0.094}
\newcommand{\scopeSignFlipPDiffPubHoStrongGroupSharedNewFourSc}{0.391}
\newcommand{\scopeTIntDiffPubHoStrongGroupNoSharedNewFourSc}{$-$3.0}
\newcommand{\scopeTIntHoStdNewFourSc}{+6.5}
\newcommand{\scopeTIntHoStrongGroupNoSharedNewFourSc}{+4.9}
\newcommand{\scopeTIntHoStrongGroupSharedNewFourSc}{+6.9}
\newcommand{\scopeTIntHoStrongNewFourSc}{+5.9}
\newcommand{\scopeTIntPubTwoSeedsStdNewFourSc}{+7.0}
\newcommand{\scopeTIntPubTwoSeedsStrongGroupNoSharedNewFourSc}{+1.9}
\newcommand{\scopeTIntPubTwoSeedsStrongGroupSharedNewFourSc}{+8.7}
\newcommand{\scopeTIntPubTwoSeedsStrongNewFourSc}{+5.3}
\newcommand{\sizeHalfWidthLimit}{3.0}
\newcommand{\sizeHalfWidthNew}{3.19}
\newcommand{\sizeHalfWidthSeen}{1.31}
\newcommand{\stdBatch}{256}
\newcommand{\stdHeadLr}{$3\times10^{-4}$}
\newcommand{\stdTextDropout}{0}
\newcommand{\strongBatch}{128}
\newcommand{\strongHeadLr}{$10^{-4}$}
\newcommand{\strongTemperature}{0.07}
\newcommand{\strongTextDropout}{0.5}
\newcommand{\thrAddNew}{5.0}
\newcommand{\thrAddSeen}{4.0}
\newcommand{\thrLeverSeen}{3.0}
\newcommand{\thrMinNew}{3.0}
\newcommand{\thrMinSeen}{2.0}

%% file: sec/0_abstract.tex
\begin{abstract}
Comparisons that place child-trained vision encoders far behind web-trained ones at word learning keep the encoder frozen.
We measure what freezing costs.
On BabyView head-camera video, we adapt a child-trained encoder with LoRA on the utterance--frame pairs that two VLM judges mark as referential,
and compare it with a frozen control: the same pipeline with the encoder frozen, read out with the best of four frozen readouts.
Both arms are scored on \SameHome, whose foils all come from the target child's own videos: with foils from other children, a scorer that sees only the home of each image
reaches \accHomeOnlyChildBSeenFourPool\% at 25\% chance.
On these in-domain items, whose targets the same judges proposed, adaptation gains \gainTwoJudgeStrongSeen{} points on new videos from the recording days of training children
and \gainTwoJudgeStrongNew{} on \nChildrenNew{} new children (registered tests, five seeds).
The gain remains under a retrained readout and in an encoder pretrained without any test data.
On the \nConfirmedNew{} targets that two annotators confirmed, the gain is \gainConfirmedStrongChildBNewFourSc{} \ciGainConfirmedStrongChildBNewFourSc{}.
Under a trained word readout, adaptation does not close the gap: a web-trained encoder gains from the same adaptation and, even frozen, leads the adapted child-trained one.
With class-mean prototypes, which need no readout training, the frozen child-trained encoder is level with or ahead of the frozen web-trained one.
Accuracy on object photographs does not change detectably.
An adaptation gain in this setting should be measured against a frozen control of the same pipeline, with foils from the target's own home.
\end{abstract}

%% file: sec/1_intro.tex
\section{Introduction}\label{sec:intro}
\begin{figure}[t]
  \centering
  \includegraphics[width=\linewidth]{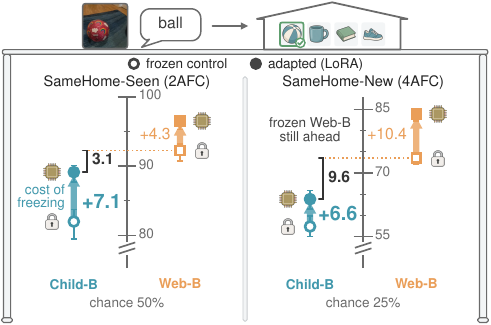}
  \caption{\textbf{What a frozen encoder costs, and the gap adaptation does not close.}
  Accuracy of a child-trained (\ChildB) and a web-trained (\WebB) encoder at word--referent matching on a home-controlled test, with the encoder frozen (open markers, padlock) or adapted with LoRA (filled, chip).
  Top: the task, finding the image that shows a word among images from one child's home (the video frame is real, the icons are drawings).
  Adapting \ChildB gains about 7 points over its \frozenctl (the \emph{cost of freezing}; registered tests, 5 seeds), yet \WebB is ahead even while frozen (bracket; paired).
  Plotted accuracies use the \strongreadout on seeds 0--2, and the printed gains are those of Table~\ref{tab:main}. Bars are 95\% child-bootstrap intervals.}
  \label{fig:teaser}
\end{figure}

Head-camera corpora such as SAYCam~\cite{sullivan2021saycam} and BabyView~\cite{long2025babyview} record what young children see and hear at home,
and have become a testbed for learning word--referent mappings from limited, natural input~\cite{orhan2024learning,vong2024grounded}.
For vision encoders the current answer is discouraging: when a word readout is trained on frozen image encoders,
encoders pretrained on BabyView video trail web-pretrained ones by a wide margin~\cite{frank2026scaling};
in our setting a frozen child-trained ViT-B trails a web-trained one by \gtItemWtGapStrongSeedsZeroToTwoSeenTwoSc{} and \gtItemWtGapStrongSeedsZeroToTwoNewFourSc{} points on our two tests, even with the strongest frozen readout we tried (Table~\ref{tab:gap}).
These comparisons keep the encoder frozen and train only a readout on top, which Frank \etal list as a limitation of their model.
What a child-trained encoder loses to this restriction has not been measured.

The answer is not obvious: encoders have been trained with language on child video~\cite{lin2026egobabyvlm,jiang2026continual,pal2026gavagai},
but to our knowledge no study compares a language-adapted child-trained encoder with a frozen control of the same pipeline on the word--referent task.
The closest attempt points away from a gain: EgoBabyVLM~\cite{lin2026egobabyvlm} trains a BabyView-pretrained encoder with an image--text loss on unselected pairs;
the encoder's aggregate score on unimodal vision benchmarks does not rise (45.1 before, 44.4 after; its Table~4).

Measuring the cost of freezing takes more than fine-tuning an encoder and reporting the difference, because four properties of this setting can each create or hide a gain.
First, training and test frames come from a few homes: when foils are drawn from all children,
a scorer that sees only the home of each image reaches \accHomeOnlyChildBSeenFourPool\% at 25\% chance, although trained models gain only a few points from this cue.
Second, few utterances name a visible object: two VLM judges accept \pctTwoJudge\% of the utterance--frame pairs.
Third, the frozen baseline moves: readout training alone changes the accuracy of a frozen encoder on new children by \decompSumOneToThreeChildBNewFourSc{} points
(Sec.~\ref{sec:frozen}), so an adapted encoder must be compared with a frozen control trained the same way.
Fourth, the public child-trained encoders saw every test video during self-supervised pretraining.

We build a paired, in-domain test that controls each of them (Fig.~\ref{fig:pipeline}).
We adapt the BabyView-trained DINOv3 ViT-B of~\cite{frank2026scaling} with LoRA~\cite{hu2022lora} on the pairs that both judges accept,
and compare it with a \emph{\frozenctl}: the same trainer, pairs, readout, schedule and seeds with the encoder learning rate set to zero.
The control gets the best of four frozen readouts, so that the gain is not measured against a weak readout. We call the paired difference the \emph{cost of freezing}.
Both arms are scored on \SameHome, a test whose foils come from the target child's own videos (the child is our unit of home), on two held-out axes:
new videos from the recording days of training children (\Seen) and \nChildrenNew{} children never used for word-learning training (\NewSplit).
Two further controls locate the gain: a readout retrained on the adapted encoder, and an encoder re-pretrained without any test data.
Our contributions are:
\begin{itemize}\setlength{\itemsep}{1pt}\setlength{\parskip}{0pt}\setlength{\topsep}{2pt}
\item \textbf{The cost of freezing, measured} (Sec.~\ref{sec:cost}). Adaptation gains \gainTwoJudgeStrongSeen{} \ciGainTwoJudgeStrongSeen{} points on \Seen
  and \gainTwoJudgeStrongNew{} \ciGainTwoJudgeStrongNew{} on \NewSplit over the \frozenctl (registered tests, five seeds, 97.5\% intervals; Fig.~\ref{fig:teaser}).
  The gain remains under a retrained readout and in the re-pretrained encoder and depends on the pair set; on the \nConfirmedNew{} human-confirmed targets it is \gainConfirmedStrongChildBNewFourSc{} \ciGainConfirmedStrongChildBNewFourSc{} (95\%; Sec.~\ref{sec:scope}).
\item \textbf{Adaptation does not close the web--child gap} (Sec.~\ref{sec:nobuy}). With a trained word readout, a web-trained ViT-B gains from the same adaptation
  and stays ahead on every test version, even while frozen itself.
  With class-mean prototypes, the frozen child-trained encoder is level with or ahead of the frozen web-trained one in-domain.
  Accuracy on object photographs does not change detectably.
\item \textbf{How to measure an adaptation gain.} We recommend three practices wherever training and test frames come from a few homes:
  compare with a \frozenctl of the same pipeline whose readout is the best of several frozen readouts;
  keep foils inside the home; and test a selection advantage on a test that the selector did not build.
\end{itemize}

%% file: sec/2_related.tex
\section{Related Work}\label{sec:related}

\paragraph{Word learning from child egocentric video.}
Self-supervised learning on child head-camera video yields useful visual features~\cite{orhan2020self,orhan2024learning}.
CVCL trains a contrastive word--image model on one child's input~\cite{vong2024grounded}, later extended to three children~\cite{vong2026robustness};
its vision encoder, pretrained on the child's video, stays frozen except for a linear projection, and a variant trained from scratch with the contrastive loss scores lower~\cite{vong2024grounded}.
Frank \etal~\cite{frank2026scaling} scale this setup to BabyView with frozen DINOv3 encoders and a bag-of-words readout:
web-trained encoders lead by a wide margin, and the few utterances that describe a visible referent, selected by a commercial VLM,
carry most of the learning signal (see also~\cite{tan2025alignment,medina2011how}).
We take from them the child-trained encoders, the readout family, VLM-judge selection with its acceptance threshold, and an external test of object photographs (Konkle);
our readout mean-pools patch features where theirs selects a frame region.

\paragraph{Training the encoder with language.}
Several models train the visual encoder with language on child
video~\cite{jiang2026continual,silva2026objects,pal2026gavagai,wang2025babyvlm,wang2026babyvlmv2,lin2026egobabyvlm}.
We build on standard tools: LoRA~\cite{hu2022lora}, text towers trained against a locked image encoder~\cite{zhai2022lit,jose2025dinov2},
robust fine-tuning~\cite{kumar2022fine,wortsman2022robust}, model-based filtering of image--text pairs~\cite{li2022blip,gadre2023datacomp,fang2024data}
and selection of alignable text before fine-tuning~\cite{han2022temporal}.
Frozen-probe results are known to depend on the probe's schedule~\cite{kolesnikov2019revisiting}, and ours do too on new children (Sec.~\ref{sec:frozen}).

\paragraph{Shortcuts and partial-input baselines.}
Models exploit dataset identity, location, background and scene context~\cite{torralba2011unbiased,beery2018recognition,xiao2021noise,choi2019why,geirhos2020shortcut},
and partial-input baselines expose such shortcuts~\cite{poliak2018hypothesis,gururangan2018annotation,goyal2017making}; home-only scoring is one for home identity.

%% file: sec/3_setting.tex
\section{Setting: a Paired Test of Adaptation}\label{sec:setting}
\begin{figure*}[t]
  \centering
  \begin{minipage}[c]{87mm}\centering
    \includegraphics[width=\linewidth]{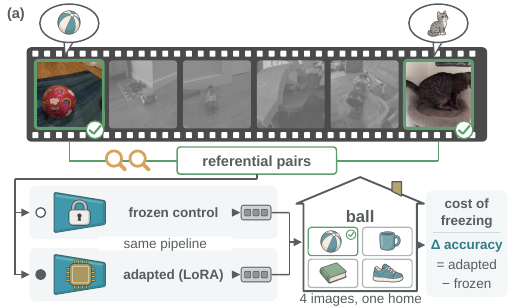}
  \end{minipage}\hfill
  \begin{minipage}[c]{83mm}\centering
    \includegraphics[width=\linewidth]{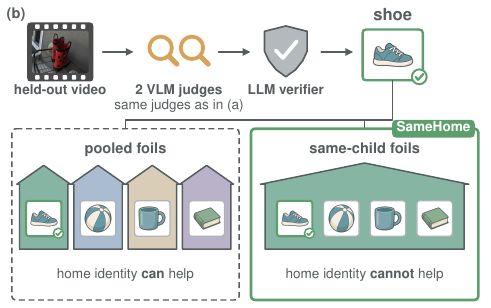}
  \end{minipage}
  \caption{\textbf{From head-camera video to a paired, home-controlled test.}
  \textbf{(a)}~The paired test. Utterance--frame pairs that two VLM judges (magnifiers) both accept (\pctTwoJudge\%) are the \emph{referential pairs}.
  One pipeline runs twice on them: the child-trained encoder is frozen (control) or adapted with LoRA, with the same readout, schedule and seeds.
  Both arms answer the same \SameHome trials, whose four images come from one child's home; the cost of freezing is the paired difference between the arms.
  \textbf{(b)}~A \SameHome item. On held-out videos the same judges propose a target frame and its word, and an LLM \verifier keeps it only if the image shows the word.
  Foils come from other videos of the same child, so home identity cannot tell the target from the foils; pooled foils come mostly from other homes (Sec.~\ref{sec:shortcut}).
  Film frames are real; the icons are drawings.}
  \label{fig:pipeline}
\end{figure*}

\paragraph{Formulation.}
A \emph{system} $g$ is an image encoder with a word readout: it gives a score $g(x,w)$ to an image $x$ and a query word $w$.
One trainer $\mathcal{T}$ builds both arms of the test from the pretrained encoder $\theta_0$, a pair set $\mathcal{P}$, a readout recipe $\rho$ and a seed $\sigma$;
the arms differ only in the encoder learning rate $\eta$:
\begin{equation}
\begin{aligned}
g^{\mathrm{frz}}_{\sigma} &= \mathcal{T}(\theta_0,\mathcal{P},\rho,\sigma;\,\eta=0),\\
g^{\mathrm{adp}}_{\sigma} &= \mathcal{T}(\theta_0,\mathcal{P},\rho,\sigma;\,\eta>0).
\end{aligned}
\label{eq:arms}
\end{equation}
A test item $i$ has a target image $x_i$, a query word $w_i$ and \nFoilDraws{} draws of $m$ foil images, the same for every system.
Let $\mathcal{M}_{i,r}(g)$ be the images of draw $r$, target included, with the highest score $g(x,w_i)$.
A trial scores $1/|\mathcal{M}_{i,r}(g)|$ if the target is among them and 0 otherwise, and the item score is the mean over the draws:
\begin{equation}
y_i(g) = \frac{1}{\nFoilDraws}\sum_{r=1}^{\nFoilDraws} \frac{\mathbf{1}[x_i\in\mathcal{M}_{i,r}(g)]}{|\mathcal{M}_{i,r}(g)|}.
\label{eq:item}
\end{equation}
The gain of adaptation on the scored test items $\mathcal{I}$ of an axis is the paired difference of the arms, formed per item over the $n$ seeds and then averaged over the items, in points:
\begin{equation}
\begin{aligned}
d_i &= \frac{1}{n}\sum_{\sigma}\bigl[\,y_i(g^{\mathrm{adp}}_{\sigma}) - y_i(g^{\mathrm{frz}}_{\sigma})\,\bigr],\\
\Delta &= \frac{100}{|\mathcal{I}|}\sum_{i\in\mathcal{I}} d_i .
\end{aligned}
\label{eq:cost}
\end{equation}
$\Delta$ is defined for a given encoder, readout, pair set, axis and number of foils; under a given readout it is the \emph{cost of freezing}.
A registered adaptation test with threshold $\gamma$ passes on an axis if
\begin{equation}
\Delta \ge \gamma, \qquad \ell_{\mathrm{child}} > 0, \qquad \ell_{\mathrm{seed}} > 0,
\label{eq:pass}
\end{equation}
where $\ell_{\mathrm{child}}$ is the lower bound of a bootstrap interval of $\Delta$ that resamples children and $\ell_{\mathrm{seed}}$ that of a $t$-interval over the per-seed gains;
with two seeds, the last condition is replaced by a positive gain in each seed (Supp.\ S1).

\paragraph{Data.}
We use the 2026.1 release of BabyView~\cite{long2025babyview,frank2026scaling}: \nHoursPublic{} hours of head-camera video from \nChildrenPublic{} children.
Word-learning training uses the \nChildrenTrain{} transcribed children whose input is mainly English,
pairing each utterance with the frame at its temporal midpoint~\cite{frank2026scaling}.
We held out \nVideosHeldout{} of these children's \nVideosPool{} videos, drawn per child before any result on them was seen (Supp.\ S2);
the remaining videos give \nPairsTrainKnown{} utterance--frame pairs with an in-vocabulary word (\emph{all pairs}).
The \nChildrenNew{} children who appear only in the 2026.1 release have no transcripts and are never used for word-learning training.
Lacking household information, we use the child as the unit of \emph{home}.

\paragraph{Encoders.}
\ChildB and \ChildL are the BabyView-trained DINOv3~\cite{simeoni2025dinov3} ViT-B/16 and ViT-L/16 of~\cite{frank2026scaling} (native checkpoints, Supp.\ S14);
\WebB and \WebL are the web-trained DINOv3 ViT-B/16 and ViT-L/16, distilled from a larger teacher pretrained on about 1.7 billion curated web images.
The two families differ in pretraining data by over two orders of magnitude.

\paragraph{Readouts.}
Our \emph{\stdreadout} follows the recipe of~\cite{frank2026scaling}:
on the frozen encoder, a linear projection of image features and a bag-of-words text tower
are trained with InfoNCE and a learned temperature for \nEpochs{} epochs.
Unlike theirs, it mean-pools the patch features instead of taking the max over 16 frame regions (region-MIL; their Fig.~S4)
and scores the final epoch (Supp.\ S6).
The \emph{\strongreadout} changes the recipe (batch size, learning rate and schedule, temperature and text dropout; Supp.\ S6)
and adds \emph{pair weighting}: all training pairs enter the batches, but only the selected pairs carry loss terms.
It is the best of four frozen readouts (two recipes $\times$ two uses of the pairs) on the dev part of \Seen.
Both readouts use one loss. For a batch $B$ of pairs, of which $B_{\mathcal{P}}$ are selected, with $S_{jj'}$ the cosine similarity of the image of pair $j$ and the utterance of pair $j'$ and with temperature $\tau$,
\begin{equation}
\begin{aligned}
\mathcal{L} = -\frac{1}{2\,|B_{\mathcal{P}}|}\sum_{j\in B_{\mathcal{P}}}\Bigl[&\log\frac{e^{S_{jj}/\tau}}{\sum_{j'\in B}e^{S_{jj'}/\tau}}\\
{}+{}&\log\frac{e^{S_{jj}/\tau}}{\sum_{j'\in B}e^{S_{j'j}/\tau}}\Bigr].
\end{aligned}
\label{eq:loss}
\end{equation}
With pair weighting, $B$ is drawn from all pairs and the pairs outside $B_{\mathcal{P}}$ act only as negatives (a batch with no selected pair has zero loss); without it, $B$ is drawn from the selected pairs and $B_{\mathcal{P}}=B$.

\paragraph{Referential pairs.}
Two open-weight VLMs (Qwen3.6-35B-A3B~\cite{qwenteam2026qwen36} and Gemma-4-31B~\cite{gemmateam2026gemma4}), the \emph{\judge{}s}, see each utterance with its frame,
name the visible object it refers to, if any, and rate how clearly it is named, with the acceptance threshold of~\cite{frank2026scaling}.
The \nPairsTwoJudge{} pairs (\pctTwoJudge\%) accepted by both judges are the \emph{referential pairs}; the \nPairsOneJudge{} pairs accepted by the first judge, which include the referential pairs, form the \emph{one-judge} set.
They are VLM-selected and not human-verified: a calibrated LLM rater strictly confirmed the named object in \judgePrecStrict{} of accepted pairs (Supp.\ S3).
As controls we use all pairs, \emph{step-matched} (as many training steps as the referential-pair runs), and two judge-free sets of the same size:
\emph{text-rank} (a text-only score that favours utterances naming a concrete noun) and \emph{CLIP top-$k$} (CLIP~\cite{radford2021learning} image--utterance similarity).

\paragraph{Adaptation and its frozen control.}
The adapted arm trains LoRA~\cite{hu2022lora} (rank \loraRank, on the attention qkv and output projections of every block) together with the readout for \nEpochs{} epochs;
LoRA was chosen over full fine-tuning and LP-FT~\cite{kumar2022fine} on the dev part of \Seen (Supp.\ S6).
Every adapted arm has a \emph{\frozenctl} (Eq.~\eqref{eq:arms}): the same trainer, pairs, readout, schedule, evaluation and seed, with the encoder learning rate set to 0.

\paragraph{Tests, statistics and protocol.}
Besides \SameHome (Sec.~\ref{sec:samehome}), we report \emph{Konkle}, an external four-choice test of single-object photographs in 60 categories~\cite{konkle2010conceptual,vong2026robustness,frank2026scaling}
whose items no judge selected; adaptation must not lower it by more than \konkleTolerance{} points.
All comparisons are paired: two systems are scored on the same trials, and differences are formed per item before averaging.
Intervals are 95\% percentile bootstrap intervals that resample children (categories for Konkle) unless stated otherwise.
Splits, item rules, thresholds, controls and the reading of every registered test were fixed in a version-controlled protocol
before the corresponding results were seen (Supp.\ S1).
For the registered adaptation tests (Eq.~\eqref{eq:pass}), the threshold $\gamma$ is \thrAddSeen{} points on \Seen and \thrAddNew{} on \NewSplit, and the child-bootstrap interval is at the 97.5\% level.

%% file: sec/4_samehome.tex
\section{A Home-Controlled Test}\label{sec:samehome}
\begin{figure}[t]
  \centering
  \includegraphics[width=\linewidth]{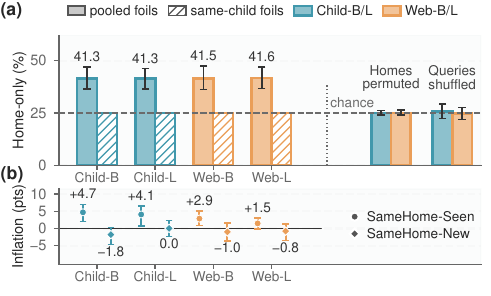}
  \caption{\textbf{Home identity solves part of a pooled-foil test} (frozen encoders, \stdreadout on all pairs, 2 seeds).
  (a) Home-only accuracy on the items of \Seen (4AFC, chance 25\%): far above chance with pooled foils for every encoder,
  back at chance when homes are permuted or query words are shuffled (\ChildB and \WebB; pooled foils; descriptive), and at chance by construction with same-child foils.
  (b) Inflation: pooled-foil minus same-child accuracy on the same items, on \Seen (circles) and \NewSplit (diamonds). Bars: 95\% child-bootstrap intervals.}
  \label{fig:shortcut}
\end{figure}

\subsection{Home identity solves part of a pooled-foil test}\label{sec:shortcut}
The in-domain test of~\cite{frank2026scaling} draws target and foils from category pools that mix children.
We rebuilt this \emph{pooled-foil} protocol on the items of \Seen rather than rescoring the published items: the three foils of a four-choice trial show other categories
and may come from any child except from the target's video, so most come from other homes.

\emph{Home-only scoring} replaces every image feature by the mean feature of the held-out utterance frames of that image's child and scores the trial with the unchanged trained readout,
so the score can depend only on the query word and the home of each image.
With $z(x)$ the mean patch feature of image $x$, $h(x)$ its child and $\mathcal{H}_h$ the held-out utterance frames of child $h$, the readout sees
\begin{equation}
\tilde{z}(x) = \frac{1}{|\mathcal{H}_{h(x)}|}\sum_{x'\in\mathcal{H}_{h(x)}} z(x')
\label{eq:homeonly}
\end{equation}
in place of $z(x)$; the images of a same-child trial then share one feature, so their scores tie and every trial scores $1/(m+1)$.
With pooled foils it reaches \accHomeOnlyChildBSeenFourPool\% \ciAccHomeOnlyChildBSeenFourPool{} for \ChildB (chance 25\%)
and \accHomeOnlyChildLSeenFourPool--\accHomeOnlyWebLSeenFourPool\% for the other encoders (Fig.~\ref{fig:shortcut}a);
with same-child foils it is at chance by construction.

On trained models the effect is small.
We call \emph{inflation} the accuracy with pooled foils minus that with same-child foils on the same items.
With $y_i^{\mathrm{pool}}$ and $y_i^{\mathrm{same}}$ the item scores of Eq.~\eqref{eq:item} with the two kinds of foils, averaged over seeds, the inflation is
\begin{equation}
\frac{100}{|\mathcal{I}|}\sum_{i\in\mathcal{I}}\bigl[\,y_i^{\mathrm{pool}}-y_i^{\mathrm{same}}\,\bigr].
\label{eq:inflation}
\end{equation}
For frozen encoders it is \poolDiffChildBSeenFour{} \ciPoolDiffChildBSeenFour{} points for \ChildB on \Seen,
but not detectably positive on \NewSplit, whose children no readout saw in training (\poolDiffChildBNewFour{} \ciPoolDiffChildBNewFour; Fig.~\ref{fig:shortcut}b).
Part of this inflation may come from foil difficulty or residual contamination (Supp.\ S5), and the web-over-child ranking is the same with pooled foils.
An adapted encoder trains on frames of the homes it is tested on, so the shortcut could enter a measured gain.
In our runs it does not grow with adaptation (\strongreadout, 5 seeds: inflation \inflArmStrongChildBSeenFour{} \ciInflArmStrongChildBSeenFour{} for the adapted \ChildB against \inflCtlStrongChildBSeenFour{} for its \frozenctl),
but we keep every foil inside the home so that no gain can contain it.

\subsection{\SameHome draws foils from the target's own child}\label{sec:construction}
\paragraph{Items and foils.}
An item is one target frame per (video, category); Table~\ref{tab:benchmark} gives the sizes.
On held-out videos of the training children, candidate targets are utterance frames for which the \judge{}s named a visible referent, whose noun is the category;
for the new children, who have no transcripts, they are regularly sampled frames in which the same two VLMs found and confirmed a named object.
No score of an evaluated model is used to choose items.
Foils come from other videos of the target's child and show other categories; each item scores the mean of \nFoilDraws{} trials with independently drawn foils (Supp.\ S4).
Claude Sonnet~5.5, seeing only image and word, keeps a target only if it shows the word,
and a foil check (Qwen3.8-27B~\cite{qwenteam2026qwen38}; Claude Sonnet~5.5 for most first-round foils of \NewSplit) replaces any foil that may contain the query object.
No child holds over \pctChildCap\% of a scored part's items; we score the \nItemsSeenTestCap{} \Seen and \nItemsNewTestCap{} \NewSplit test items kept under this cap.

\paragraph{Two axes, four versions.}
\Seen holds items from held-out videos of \nChildrenSeen{} training children (dev \nItemsSeenDev, test \nItemsSeenTest); hyperparameters are chosen on its dev part only.
Because held-out videos were drawn per child, \pctSameDaySeen\% of its scored items come from a recording day
that also has a training video of the same child: \Seen measures recognition in new videos from the recording days of training children.
\NewSplit holds \nItemsNewAll{} test items from the \nChildrenNew{} children never used for word-learning training; nothing is selected on it.
On \Seen, same-child foils often contain the query object, and the protocol's estimated item precision for four-image trials (\precSeenFour) fell below its fixed level of \precRequired,
so the primary version of \Seen is two-choice (2AFC, chance 50\%); \NewSplit is primarily four-choice (4AFC, chance 25\%). All four versions are reported for comparisons between encoders.

The precision used for this format choice is
\begin{equation}
P = f_{\mathrm{pos}}\,(1-c)^{m},
\label{eq:precision}
\end{equation}
where $f_{\mathrm{pos}}$ is the estimated target precision, $c$ the estimated rate of residual contamination of a foil, the same for each foil, and $m$ the number of foils. With one foil, estimated \Seen precision rises to \precSeenTwo.

\subsection{Items are LLM-verified and audited}\label{sec:validity}
\input{tables/table1}
In two blind passes, an LLM audit of \nAuditTargetsSeen{} items per axis judged \auditRawSeenTwoA{} and \auditRawSeenTwoB{} of the \Seen 2AFC trials valid (target confirmed, every foil absent),
and \auditRawNewFourA{} and \auditRawNewFourB{} of the \NewSplit 4AFC trials.
The audit is not independent of verification: it uses the \verifier's model at lower effort, and its agreement with author labels of anchor frames
is $\kappa=$ \auditKappaA{} / \auditKappaB.
We therefore report the central gain also on \emph{audit-valid} trials (valid in both passes) and on \nConfirmedNew{} \NewSplit items whose target two annotators confirmed (Sec.~\ref{sec:scope}).
\NewSplit misses the protocol's size criterion (interval half-width \sizeHalfWidthNew{} against a limit of \sizeHalfWidthLimit{} points; Supp.\ S4).
With frozen encoders and the \stdreadout, both web-trained encoders lead both child-trained ones on every version, and \ChildL is not better than \ChildB (Supp.\ S7).

%% file: tables/table1.tex
\begin{table}[t]
\caption{\textbf{\SameHome statistics.} Items: kept items before the per-child cap (dev / test); we score the capped test items
(\nItemsSeenTestCap{} for \Seen, \nItemsNewTestCap{} for \NewSplit). Categ.: distinct query categories. Foils: same-child foils of the primary version (chance 50\% for 2AFC, 25\% for 4AFC).
\textsuperscript{a}Share of valid trials in an LLM audit (two passes, raw; primary version). \NewSplit is test only (no dev part).} 
\label{tab:benchmark}
\centering\scriptsize\setlength{\tabcolsep}{3pt}
\begin{tabular}{@{}lrrrrr@{}}
\toprule
Split & Items (dev / test) & Children & Categ. & Foils & Valid.\textsuperscript{a} \\
\midrule
\Seen & \nItemsSeenDev{} / \nItemsSeenTest{} & \nChildrenSeen{} & \nCatSeen{} & 1 (2AFC) & \auditRawSeenTwoA{} / \auditRawSeenTwoB{} \\
\NewSplit & --- / \nItemsNewTest{} & \nChildrenNew{} & \nCatNew{} & 3 (4AFC) & \auditRawNewFourA{} / \auditRawNewFourB{} \\
\bottomrule
\end{tabular}
\end{table}

%% file: sec/5_cost.tex
\section{What Freezing Costs}\label{sec:cost}
\begin{figure}[t]
  \centering
  \includegraphics[width=\linewidth]{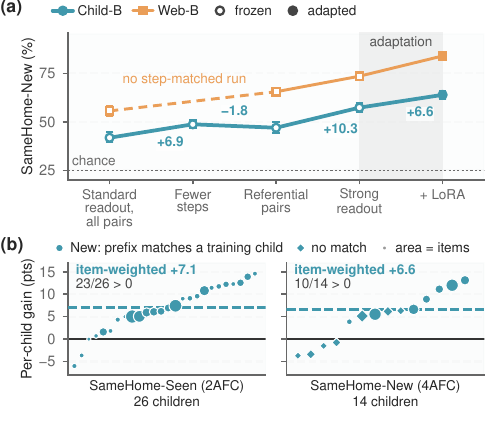}
  \caption{\textbf{The frozen control moves, and the gain per child.}
  (a) \NewSplit (4AFC) accuracy of \ChildB and \WebB over five stages: frozen \stdreadout on all pairs for \nEpochs{} epochs; fewer steps; referential pairs; \strongreadout; LoRA under it
  (seeds: Supp.\ S7). The printed numbers are the paired \ChildB steps, which depend on their order; \WebB has no step-matched all-pairs run (dashed). Bars are 95\% child-bootstrap intervals.
  (b) Gain of \ChildB from adaptation per child (\strongreadout, 5 seeds; descriptive); dashed line: item-weighted gain.
  All \Seen children are training children; on \NewSplit, circles are children whose identifier prefix matches a training child and diamonds the others (post hoc split).}
  \label{fig:cost}
\end{figure}

\input{tables/table2}

\subsection{The frozen control moves with readout training}\label{sec:frozen}
A gain over a weak control would overstate the cost of freezing, so we first ask how far readout training alone moves a frozen encoder.
Fig.~\ref{fig:cost}a decomposes the change on \NewSplit into paired steps on \ChildB, each against the previous stage on the same items
(descriptive and order-dependent; all axes in Supp.\ S7).
Stopping the \stdreadout on all pairs after as many steps as the referential-pair runs (trained in the adaptation pipeline with the encoder frozen) gains \decompOneLengthChildBNewFourSc{} \ciDecompOneLengthChildBNewFourSc{} points:
trained to the end of the standard schedule, the readout loses accuracy on new children.
At matched steps, the referential pairs instead of all pairs change \NewSplit by \decompTwoSelectChildBNewFourSc{} \ciDecompTwoSelectChildBNewFourSc,
and the \strongreadout gains \decompThreeStrongChildBNewFourSc{} \ciDecompThreeStrongChildBNewFourSc, mostly from its recipe.
Together the three steps move the frozen \ChildB by \decompSumOneToThreeChildBNewFourSc{} points on \NewSplit (sum of the unrounded steps), more than twice what adaptation then adds (Sec.~\ref{sec:adapt}).
The same steps lift \WebB as well: readout training moves absolute accuracy and, among trained readouts, leaves the ranking of the encoders unchanged (for class-mean prototypes, see Sec.~\ref{sec:proto}).
We therefore measure the cost of freezing against the \strongreadout, and report the \stdreadout beside it.

\subsection{Adaptation gains about 7 points over the strongest frozen control}\label{sec:adapt}
Under the \strongreadout with the referential pairs, LoRA gains \gainTwoJudgeStrongSeen{} \ciGainTwoJudgeStrongSeen{} points on \Seen (2AFC)
and \gainTwoJudgeStrongNew{} \ciGainTwoJudgeStrongNew{} on \NewSplit (4AFC) over its \frozenctl (Table~\ref{tab:main}; 5 seeds, 97.5\% intervals),
and passes the registered test on both axes.
LoRA was the best of three adapters on the dev part (Supp.\ S6); another adapter could gain more, and a stronger frozen readout less (Sec.~\ref{sec:discussion}).
The configuration registered first, with the \stdreadout, also passes on both axes (\gainTwoJudgeStdSeen{} and \gainTwoJudgeStdNew);
the strong-readout test was added in a later protocol amendment (Supp.\ S1).
Konkle accuracy with the co-trained readout is not harmed (\gainOneJudgeStdKonkle{} to \gainTwoJudgeStrongKonkle{} points over the three 5-seed rows),
and on \Seen the gain extends to categories absent from the same child's referential pairs (\gainSplitCatNovelTwoSc{} \ciGainSplitCatNovelTwoSc; Supp.\ S13).

\subsection{The gain sits in the encoder}\label{sec:encoder}
\paragraph{A retrained readout.}
The gain could come from the readout that is trained together with the encoder.
To check, we train fresh readouts on the adapted and on the original encoder (seeds 0--1).
With fresh \strongreadout{}s the difference is \gainProbeFreshStrongChildBSeen{} \ciGainProbeFreshStrongChildBSeen{} on \Seen and \gainProbeFreshStrongChildBNew{} \ciGainProbeFreshStrongChildBNew{} on \NewSplit,
so the gain is not an artefact of training the readout with the encoder, but its size changes with the readout family.
With class-mean prototypes built from the training labels (the mean normalised feature of each category's judge-labelled training frames) it is
\gainProbeProtoChildBSeen{} \ciGainProbeProtoChildBSeen{} and \gainProbeProtoChildBNew{} \ciGainProbeProtoChildBNew{} (Supp.\ S8).
Prototypes start lower on the frozen encoder (\protoAccPubChildSeenTwoSc\% and \protoAccPubChildNewFourSc\%, against \accFrozenTwoJudgeStrongSeen\% and \accFrozenTwoJudgeStrongNew\% for the \strongreadout),
which accounts for most of the difference.

\paragraph{An encoder pretrained without the test data.}
The public child-trained encoders saw both axes in pretraining, but the gain does not need this exposure. We retrained \ChildB with the same DINOv3 recipe on a frame pool
without the held-out videos and without the new children (\pctHoPoolOfPublic\% of the public frames).
With trained frozen readouts, the public encoder is not detectably better than this encoder, \ChildBho (Supp.\ S11).
LoRA on \ChildBho gains \gainHoStrongSeenTwoSc{} \ciGainHoStrongSeenTwoSc{} on \Seen and \gainHoStrongNewFourSc{} \ciGainHoStrongNewFourSc{} on \NewSplit under the \strongreadout,
and \gainHoStdSeenTwoSc{} and \gainHoStdNewFourSc{} under the \stdreadout (2 seeds, 97.5\%);
all of these pass the registered test.

\subsection{Scope: item validity and new children}\label{sec:scope}
\paragraph{Judge-proposed items.}
The judges that select the training pairs also proposed the test targets, so a gain could reflect agreement with the judges instead of word--referent matching.
On audit-valid trials (\nAuditAccBothTrialsSeenTwoSc{} and \nAuditAccBothTrialsNewFourSc{} of the \nAuditSampleTrialsSeenTwo{} audited trials per axis) the gain is
\gainAuditBothStrongChildBSeenTwoSc{} \ciGainAuditBothStrongChildBSeenTwoSc{} on \Seen and \gainAuditBothStrongChildBNewFourSc{} \ciGainAuditBothStrongChildBNewFourSc{} on \NewSplit;
on the \nAuditAccInvalidTrialsSeenTwoSc{} and \nAuditAccInvalidTrialsNewFourSc{} audit-invalid trials it is \gainAuditInvalidStrongChildBSeenTwoSc{} \ciGainAuditInvalidStrongChildBSeenTwoSc{} and \gainAuditInvalidStrongChildBNewFourSc{} \ciGainAuditInvalidStrongChildBNewFourSc{} (descriptive).
Flawed items do not produce the gain of \ChildB.
But the audit is itself an LLM's judgement. On the \nConfirmedNew{} \NewSplit items whose target two annotators confirmed, the gain is \gainConfirmedStrongChildBNewFourSc{} \ciGainConfirmedStrongChildBNewFourSc{}
(\strongreadout, 5 seeds; descriptive): the interval includes zero, and the point estimate is below that on all test items (\gainTwoJudgeStrongNew{}).
These human-confirmed targets therefore do not by themselves corroborate the audit-valid estimate (Supp.\ S13).

\paragraph{New children.}
On \NewSplit the gain is uneven across children: the mean over children is \infTIntLoraStrongChildBNewFourSc{} \ciInfTIntLoraStrongChildBNewFourSc{} (\scopeTIntHoStrongNewFourSc{} \ciScopeTIntHoStrongNewFourSc{} for \ChildBho; $t$-intervals), and \nChildPosStrongNewFourSc{} of \nChildAllStrongNewFourSc{} children improve (Fig.~\ref{fig:cost}b).
In a post hoc split, the \nNewShared{} children whose identifier shares a prefix with a training child, a possible sign of a shared household, gain \gainPfxStrongChildBSharedNewFourSc{} points
and the other \nNewNoShared{} gain \gainPfxStrongChildBNoSharedNewFourSc{} \ciGainPfxStrongChildBNoSharedNewFourSc{} (item-weighted, 5 seeds);
on \ChildBho, which never saw these children in pretraining, the groups gain \scopeItemWtHoStrongGroupSharedNewFourSc{} and \scopeItemWtHoStrongGroupNoSharedNewFourSc{} \ciScopeItemWtHoStrongGroupNoSharedNewFourSc{} (2 seeds; Supp.\ S11, S13).
New children are not necessarily new households.

\subsection{The gain depends on the pair set}\label{sec:pairs}
With the \stdreadout, LoRA on all pairs, step-matched, gains \gainAllPairsStdSeen{} on \Seen and \gainAllPairsStdNew{} on \NewSplit (3 seeds),
about a third of the gain with the referential pairs under the same readout (\gainTwoJudgeStdSeen{} and \gainTwoJudgeStdNew, 5 seeds; Table~\ref{tab:main});
on matched seeds 0--2 the referential pairs gain \infItemWtSelVsAllPairsSeenTwoSc{} and \infItemWtSelVsAllPairsNewFourSc{} points more (descriptive).
The two judge-free sets also gain less than the referential pairs, and the one-judge set about as much (Table~\ref{tab:main}).
On Konkle, which no judge chose, the order differs: text-rank improves most (\gainTrankStdKonkle) and the referential pairs (\gainTwoJudgeStdKonkle) do not lead (point estimates; no intervals).
The advantage of the referential pairs is therefore shown only on tests whose targets the same judges proposed.

%% file: tables/table2.tex
\begin{table*}[t]
\caption{\textbf{The cost of freezing: gain of the LoRA-adapted encoder over a frozen control of the same pipeline} (same pairs, readout, schedule and seeds; encoder learning rate 0).
Seen = \Seen (2AFC); New = \NewSplit (4AFC). Accuracy in \% ($\uparrow$), gains $\Delta$ in points with child-bootstrap intervals at the level of column CI.
\textbf{R}: registered test (all pass); the other rows are controls or descriptive analyses.
$\Delta$Konkle: change on Konkle with the row's readout (no interval). Shaded: the main configuration.
\textsuperscript{a}Fresh readouts or class-mean prototypes on the adapted and on the original encoder (seeds 0--1).
\textsuperscript{b}Trials valid in both passes of the LLM audit.
\textsuperscript{c}\nConfirmedNew{} \NewSplit test items whose target two annotators confirmed (descriptive; Supp.\ S13).}
\label{tab:main}
\centering\footnotesize\setlength{\tabcolsep}{2.7pt}
\begin{tabular}{@{}llcccccrr@{}}
\toprule
 & & \multicolumn{2}{c}{Seen (2AFC)} & \multicolumn{2}{c}{New (4AFC)} & & & \\
\cmidrule(lr){3-4}\cmidrule(lr){5-6}
 & Configuration & frozen $\to$ adapted & $\Delta$ [CI] & frozen $\to$ adapted & $\Delta$ [CI] & $\Delta$Konkle & CI (\%) & Seeds \\
\midrule
\multicolumn{9}{@{}l}{\emph{\ChildB, referential pairs}} \\
\textbf{R} & \stdreadout (registered first) & \accFrozenTwoJudgeStdSeen{} $\to$ \accLoraTwoJudgeStdSeen{} & \gainTwoJudgeStdSeen{}~\ciGainTwoJudgeStdSeen{} & \accFrozenTwoJudgeStdNew{} $\to$ \accLoraTwoJudgeStdNew{} & \gainTwoJudgeStdNew{}~\ciGainTwoJudgeStdNew{} & \gainTwoJudgeStdKonkle{} & \ciLevelTwoJudgeStd{} & \nSeedsTwoJudgeStd{} \\
\hl \textbf{R} & \strongreadout (best of four frozen readouts) & \accFrozenTwoJudgeStrongSeen{} $\to$ \accLoraTwoJudgeStrongSeen{} & \textbf{\gainTwoJudgeStrongSeen{}}~\ciGainTwoJudgeStrongSeen{} & \accFrozenTwoJudgeStrongNew{} $\to$ \accLoraTwoJudgeStrongNew{} & \textbf{\gainTwoJudgeStrongNew{}}~\ciGainTwoJudgeStrongNew{} & \gainTwoJudgeStrongKonkle{} & \ciLevelTwoJudgeStrong{} & \nSeedsTwoJudgeStrong{} \\
\midrule
\multicolumn{9}{@{}l}{\emph{Checks and scope of the strong-readout gain}} \\
 & \strongreadout retrained from scratch\textsuperscript{a} & --- & \gainProbeFreshStrongChildBSeen{}~\ciGainProbeFreshStrongChildBSeen{} & --- & \gainProbeFreshStrongChildBNew{}~\ciGainProbeFreshStrongChildBNew{} & \gainProbeFreshStrongChildBKonkle{} & 95 & 2 \\
 & class-mean prototypes (training labels)\textsuperscript{a} & --- & \gainProbeProtoChildBSeen{}~\ciGainProbeProtoChildBSeen{} & --- & \gainProbeProtoChildBNew{}~\ciGainProbeProtoChildBNew{} & --- & 95 & 2 \\
\textbf{R} & \ChildBho (pretrained without the test data) & \accHoFrozenStrongSeenTwoSc{} $\to$ \accHoLoraStrongSeenTwoSc{} & \gainHoStrongSeenTwoSc{}~\ciGainHoStrongSeenTwoSc{} & \accHoFrozenStrongNewFourSc{} $\to$ \accHoLoraStrongNewFourSc{} & \gainHoStrongNewFourSc{}~\ciGainHoStrongNewFourSc{} & \gainHoStrongKonkle{} & \ciLevelHoGain{} & 2 \\
 & audit-valid trials\textsuperscript{b} & --- & \gainAuditBothStrongChildBSeenTwoSc{}~\ciGainAuditBothStrongChildBSeenTwoSc{} & --- & \gainAuditBothStrongChildBNewFourSc{}~\ciGainAuditBothStrongChildBNewFourSc{} & --- & 95 & \nSeedsTwoJudgeStrong{} \\
 & human-confirmed targets\textsuperscript{c} & --- & --- & \accConfirmedStrongFrozenChildBNewFourSc{} $\to$ \accConfirmedLoraStrongChildBNewFourSc{} & \gainConfirmedStrongChildBNewFourSc{}~\ciGainConfirmedStrongChildBNewFourSc{} & --- & 95 & \nSeedsTwoJudgeStrong{} \\
\midrule
\multicolumn{9}{@{}l}{\emph{\ChildB, other pair sets (\stdreadout)}} \\
 & all pairs, step-matched & \accFrozenAllPairsStdSeen{} $\to$ \accLoraAllPairsStdSeen{} & \gainAllPairsStdSeen{}~\ciGainAllPairsStdSeen{} & \accFrozenAllPairsStdNew{} $\to$ \accLoraAllPairsStdNew{} & \gainAllPairsStdNew{}~\ciGainAllPairsStdNew{} & \gainAllPairsStdKonkle{} & \ciLevelAllPairsStd{} & \nSeedsAllPairsStd{} \\
 & text-rank (judge-free) & \accFrozenTrankStdSeen{} $\to$ \accLoraTrankStdSeen{} & \gainTrankStdSeen{}~\ciGainTrankStdSeen{} & \accFrozenTrankStdNew{} $\to$ \accLoraTrankStdNew{} & \gainTrankStdNew{}~\ciGainTrankStdNew{} & \gainTrankStdKonkle{} & \ciLevelTrankStd{} & \nSeedsTrankStd{} \\
 & CLIP top-$k$ (judge-free) & \accFrozenClipStdSeen{} $\to$ \accLoraClipStdSeen{} & \gainClipStdSeen{}~\ciGainClipStdSeen{} & \accFrozenClipStdNew{} $\to$ \accLoraClipStdNew{} & \gainClipStdNew{}~\ciGainClipStdNew{} & \gainClipStdKonkle{} & \ciLevelClipStd{} & \nSeedsClipStd{} \\
\textbf{R} & one judge & \accFrozenOneJudgeStdSeen{} $\to$ \accLoraOneJudgeStdSeen{} & \gainOneJudgeStdSeen{}~\ciGainOneJudgeStdSeen{} & \accFrozenOneJudgeStdNew{} $\to$ \accLoraOneJudgeStdNew{} & \gainOneJudgeStdNew{}~\ciGainOneJudgeStdNew{} & \gainOneJudgeStdKonkle{} & \ciLevelOneJudgeStd{} & \nSeedsOneJudgeStd{} \\
\midrule
\multicolumn{9}{@{}l}{\emph{\WebB (web-trained), referential pairs}} \\
 & \stdreadout & \accFrozenWebTwoJudgeStdSeen{} $\to$ \accLoraWebTwoJudgeStdSeen{} & \gainWebTwoJudgeStdSeen{}~\ciGainWebTwoJudgeStdSeen{} & \accFrozenWebTwoJudgeStdNew{} $\to$ \accLoraWebTwoJudgeStdNew{} & \gainWebTwoJudgeStdNew{}~\ciGainWebTwoJudgeStdNew{} & \gainWebTwoJudgeStdKonkle{} & \ciLevelWebTwoJudgeStd{} & \nSeedsWebTwoJudgeStd{} \\
 & \strongreadout & \accFrozenWebTwoJudgeStrongSeen{} $\to$ \accLoraWebTwoJudgeStrongSeen{} & \gainWebTwoJudgeStrongSeen{}~\ciGainWebTwoJudgeStrongSeen{} & \accFrozenWebTwoJudgeStrongNew{} $\to$ \accLoraWebTwoJudgeStrongNew{} & \gainWebTwoJudgeStrongNew{}~\ciGainWebTwoJudgeStrongNew{} & \gainWebTwoJudgeStrongKonkle{} & \ciLevelWebTwoJudgeStrong{} & \nSeedsWebTwoJudgeStrong{} \\
\bottomrule
\end{tabular}
\end{table*}

%% file: sec/6_limits.tex
\section{Adaptation Does Not Close the Web--Child Gap}\label{sec:nobuy}
\input{tables/table3}

Under a trained word readout, adaptation does not bring the child-trained encoder level with a web-trained one.
The analyses of this section are descriptive; Secs.~\ref{sec:both}--\ref{sec:onesided} use a trained word readout and Sec.~\ref{sec:proto} class-mean prototypes.

\subsection{The web-trained encoder gains too and stays ahead}\label{sec:both}
The like-for-like comparison adapts both encoders.
The same LoRA step lifts \WebB by \gainWebTwoJudgeStrongSeen{} \ciGainWebTwoJudgeStrongSeen{} points on \Seen and \gainWebTwoJudgeStrongNew{} \ciGainWebTwoJudgeStrongNew{} on \NewSplit (Table~\ref{tab:main}).
With both encoders frozen under the \strongreadout, \WebB leads \ChildB on all four test versions (Table~\ref{tab:gap}),
by \gtItemWtGapStrongSeedsZeroToTwoSeenTwoSc{} points on \Seen 2AFC and \gtItemWtGapStrongSeedsZeroToTwoNewFourSc{} on \NewSplit 4AFC;
with both adapted it leads by \gtItemWtGapLoraStrongSeedsZeroToTwoSeenTwoSc{} and \gtItemWtGapLoraStrongSeedsZeroToTwoNewFourSc.
In points the gap narrows on both \Seen versions, where the adapted \WebB nears ceiling (\accLoraWebTwoJudgeStrongSeen\% on 2AFC), widens on \NewSplit 4AFC and changes little on \NewSplit 2AFC;
on a chance-corrected logit scale (seeds 0--1) it narrows on no version (Supp.\ S7).

\subsection{Under a trained readout, even a frozen web-trained encoder leads the adapted child-trained one}\label{sec:onesided}
Adapting the child-trained encoder alone is the comparison most favourable to it.
Even then the frozen \WebB leads the adapted \ChildB on all four versions
(third row of Table~\ref{tab:gap};
paired, seeds 0--2 on both sides, \strongreadout).
Adapting \ChildB shortens its distance to the frozen \WebB, from \gtItemWtGapStrongSeedsZeroToTwoSeenTwoSc{} to \unsigned{\oneSidedItemWtChildBSeedsZeroToTwoSeenTwoSc} \ciOneSidedItemWtChildBSeedsZeroToTwoSeenTwoSc{} points on \Seen 2AFC
and from \gtItemWtGapStrongSeedsZeroToTwoNewFourSc{} to \unsigned{\oneSidedItemWtChildBSeedsZeroToTwoNewFourSc} \ciOneSidedItemWtChildBSeedsZeroToTwoNewFourSc{} on \NewSplit 4AFC.

\subsection{With class-mean prototypes, the frozen child-trained encoder is level or ahead in-domain}\label{sec:proto}
With class-mean prototypes built from the training labels, which need no readout training, the frozen child-trained encoder is level with or ahead of the frozen web-trained one in-domain
(\WebB minus \ChildB: \diffProtoWebMinusPubChildSeenTwoSc{} \ciDiffProtoWebMinusPubChildSeenTwoSc{} on \Seen 2AFC and \diffProtoWebMinusPubChildNewFourSc{} \ciDiffProtoWebMinusPubChildNewFourSc{} on \NewSplit 4AFC; Table~\ref{tab:gap}, bottom).
Prototypes are a much weaker readout for \WebB: frozen, it reaches \protoAccPubWebSeenTwoSc\% and \protoAccPubWebNewFourSc\% with prototypes, against \accFrozenWebTwoJudgeStrongSeen\% and \accFrozenWebTwoJudgeStrongNew\% with the \strongreadout.
Once both encoders are adapted, the web-trained one leads (\diffProtoTunedWebMinusPubChildSeenTwoSc{} \ciDiffProtoTunedWebMinusPubChildSeenTwoSc{} and \diffProtoTunedWebMinusPubChildNewFourSc{} \ciDiffProtoTunedWebMinusPubChildNewFourSc).
The child-trained lead does not need the test videos in pretraining: \ChildBho, pretrained without them, shows it on \Seen too (\diffProtoWebMinusHoSeenTwoSc{} \ciDiffProtoWebMinusHoSeenTwoSc; Supp.\ S8),
and on \NewSplit, whose children it never saw, it is level with \WebB (\diffProtoWebMinusHoNewFourSc{} \ciDiffProtoWebMinusHoNewFourSc).
Two factors may still favour the child-trained encoder: \ChildBho saw other videos of the \Seen children, and on \Seen prototypes may match same-day instances instead of categories.
The ranking of the two frozen encoders therefore depends on the readout; with both adapted, the web-trained encoder leads under either.

\subsection{No detectable change on object photographs}\label{sec:konkle}
With the co-trained readout, Konkle accuracy changes by \gainOneJudgeStdKonkle{} to \gainTwoJudgeStrongKonkle{} points over the three 5-seed \ChildB rows of Table~\ref{tab:main},
within the protocol's limit of no drop over \konkleTolerance{} points (Sec.~\ref{sec:setting}).
A nearest-neighbour probe, which uses no trained readout, changes it by \gainProbeOneNNChildBKonkle{} \ciGainProbeOneNNChildBKonkle{} against the original encoder.

%% file: tables/table3.tex
\begin{table}[t]
\caption{\textbf{\WebB minus \ChildB accuracy before and after adaptation} (points; positive: the web-trained encoder leads) on the four test versions.
Top: \strongreadout. Bottom: class-mean prototypes built from the training labels.
Item-weighted paired differences with 95\% child-bootstrap intervals; seeds 0--2 on both sides for the trained readout; prototypes of the original encoders are one evaluation, those after adaptation use seeds 0--1. All rows are descriptive.}
\label{tab:gap}
\centering\scriptsize\setlength{\tabcolsep}{2.6pt}\renewcommand{\arraystretch}{1.2}
\begin{tabular}{@{}lcccc@{}}
\toprule
 & Seen 2AFC & Seen 4AFC & New 4AFC & New 2AFC \\
\midrule
\multicolumn{5}{@{}l}{\emph{Trained word readout}} \\
\shortstack[l]{both frozen\\\phantom{x}} & \shortstack{\gtItemWtGapStrongSeedsZeroToTwoSeenTwoSc{}\\\ciGtItemWtGapStrongSeedsZeroToTwoSeenTwoSc{}} & \shortstack{\gtItemWtGapStrongSeedsZeroToTwoSeenFourSc{}\\\ciGtItemWtGapStrongSeedsZeroToTwoSeenFourSc{}} & \shortstack{\gtItemWtGapStrongSeedsZeroToTwoNewFourSc{}\\\ciGtItemWtGapStrongSeedsZeroToTwoNewFourSc{}} & \shortstack{\gtItemWtGapStrongSeedsZeroToTwoNewTwoSc{}\\\ciGtItemWtGapStrongSeedsZeroToTwoNewTwoSc{}} \\[2pt]
\shortstack[l]{both adapted\\\phantom{x}} & \shortstack{\gtItemWtGapLoraStrongSeedsZeroToTwoSeenTwoSc{}\\\ciGtItemWtGapLoraStrongSeedsZeroToTwoSeenTwoSc{}} & \shortstack{\gtItemWtGapLoraStrongSeedsZeroToTwoSeenFourSc{}\\\ciGtItemWtGapLoraStrongSeedsZeroToTwoSeenFourSc{}} & \shortstack{\gtItemWtGapLoraStrongSeedsZeroToTwoNewFourSc{}\\\ciGtItemWtGapLoraStrongSeedsZeroToTwoNewFourSc{}} & \shortstack{\gtItemWtGapLoraStrongSeedsZeroToTwoNewTwoSc{}\\\ciGtItemWtGapLoraStrongSeedsZeroToTwoNewTwoSc{}} \\[2pt]
\hl\shortstack[l]{frozen \WebB,\\adapted \ChildB} & \shortstack{\unsigned{\oneSidedItemWtChildBSeedsZeroToTwoSeenTwoSc}\\\ciOneSidedItemWtChildBSeedsZeroToTwoSeenTwoSc{}} & \shortstack{\unsigned{\oneSidedItemWtChildBSeedsZeroToTwoSeenFourSc}\\\ciOneSidedItemWtChildBSeedsZeroToTwoSeenFourSc{}} & \shortstack{\unsigned{\oneSidedItemWtChildBSeedsZeroToTwoNewFourSc}\\\ciOneSidedItemWtChildBSeedsZeroToTwoNewFourSc{}} & \shortstack{\unsigned{\oneSidedItemWtChildBSeedsZeroToTwoNewTwoSc}\\\ciOneSidedItemWtChildBSeedsZeroToTwoNewTwoSc{}} \\[2pt]
\midrule
\multicolumn{5}{@{}l}{\emph{Class-mean prototypes}} \\
\shortstack[l]{both original\\\phantom{x}} & \shortstack{\diffProtoWebMinusPubChildSeenTwoSc{}\\\ciDiffProtoWebMinusPubChildSeenTwoSc{}} & \shortstack{\diffProtoWebMinusPubChildSeenFourSc{}\\\ciDiffProtoWebMinusPubChildSeenFourSc{}} & \shortstack{\diffProtoWebMinusPubChildNewFourSc{}\\\ciDiffProtoWebMinusPubChildNewFourSc{}} & \shortstack{\diffProtoWebMinusPubChildNewTwoSc{}\\\ciDiffProtoWebMinusPubChildNewTwoSc{}} \\[2pt]
\shortstack[l]{both adapted\\\phantom{x}} & \shortstack{\diffProtoTunedWebMinusPubChildSeenTwoSc{}\\\ciDiffProtoTunedWebMinusPubChildSeenTwoSc{}} & \shortstack{\diffProtoTunedWebMinusPubChildSeenFourSc{}\\\ciDiffProtoTunedWebMinusPubChildSeenFourSc{}} & \shortstack{\diffProtoTunedWebMinusPubChildNewFourSc{}\\\ciDiffProtoTunedWebMinusPubChildNewFourSc{}} & \shortstack{\diffProtoTunedWebMinusPubChildNewTwoSc{}\\\ciDiffProtoTunedWebMinusPubChildNewTwoSc{}} \\
\bottomrule
\end{tabular}
\end{table}

%% file: sec/7_routes.tex
\section{Readout-Side Remedies and a Pretraining Variant}\label{sec:routes}
We tested two registered alternatives that keep the encoder fixed after pretraining; neither recovers the gain.
None of the four registered readout-side remedies for a frozen \ChildB (same-home negatives, per-home centring, whitening, object crops~\cite{minderer2023scaling})
reaches the protocol's bar of a \thrLeverSeen-point gain on \Seen,
and a ridge map from \ChildB to \WebB features, registered as a ceiling, gains \gainDiagLinearMapChildBSeen{} \ciGainDiagLinearMapChildBSeen{} (Supp.\ S9).

Inside pretraining, a registered variant that adds a symmetric contrastive loss on the referential pairs to DINOv3 training of a ViT-S
changes accuracy against the unmodified recipe by \diffSslDOneStrongSeenTwoSc{} and \diffSslDOneStrongNewFourSc{} points
(registered reading: \emph{harmful}, for this one design; Supp.\ S12).

%% file: sec/8_discussion.tex
\section{Limitations and Data Use}\label{sec:discussion}

\paragraph{Limitations.}
Our supervision comes from web-trained VLMs: it measures what VLM-selected referential episodes are worth, not how a child would find them.
The same judges select the training pairs and propose the test targets, so the items may favour scenes, and encoders, that web models read well.
Items are LLM-verified; two annotators confirmed the targets of \nConfirmedNew{} \NewSplit items, and no foils (Sec.~\ref{sec:scope}).
\Seen is mostly same-day (\pctSameDaySeen\% of items); \NewSplit is small and may share households with training children.
The effect sizes of Secs.~\ref{sec:frozen} and~\ref{sec:nobuy} depend on the accuracy scale.
All four frozen readouts are linear readouts of mean patch features; the region-level readout of~\cite{frank2026scaling} or a stronger readout family could lower the cost.
We study one corpus, one encoder family and one adapter, and the two encoder families differ in pretraining scale as well as source.

\paragraph{Data use.}
BabyView was collected under protocols approved at its authors' university and with the families' consent~\cite{long2025babyview};
we obtained it from Databrary~\cite{sparks2025babyview} as authorised users and recruited no participants (Supp.\ S15).
We will release the item and trial lists, pair labels, ratings, code and encoder weights to authorised users,
without videos, frames or transcripts.
The seven video frames in Figs.~\ref{fig:teaser} and~\ref{fig:pipeline} come from one child's recordings and show no person.

\section{Conclusion}\label{sec:conclusion}
Keeping the encoder frozen costs a child-trained encoder about 7 points of in-domain word--referent matching against the strongest of our frozen readouts.
Under a trained word readout, adaptation does not close the distance to a web-trained encoder, which gains from the same adaptation and leads even while frozen;
with class-mean prototypes, the frozen child-trained encoder is level with or ahead of the frozen web-trained one in-domain.
We recommend measuring an adaptation gain in this setting against a frozen control of the same pipeline read out with the best of several readouts,
with foils from the target's own home, and testing a selection advantage on items the selector did not build.

%% file: sec/9_llm_usage.tex
\section*{LLM Usage Statement}
LLM-based tools were used extensively in this work, under the direction of the authors, who take full responsibility for its content.
\textit{(i) As components of the pipeline:} two open-weight vision--language models (Qwen3.6-35B-A3B, Gemma-4-31B) act as the referential judges that select training pairs and propose evaluation items (Sec.~\ref{sec:setting}); Claude Sonnet 5.5 verifies the evaluation targets, a third open-weight model (Qwen3.8-27B) checks the foils (Claude Sonnet 5.5 for most first-round foils of the new children), and Claude Sonnet 5.5 at lower effort produced the item-validity audit (Sec.~\ref{sec:samehome}, Supp.\ S4).
\textit{(ii) As research assistants:} an LLM coding agent (Claude Code; Claude Fable, Opus, Sonnet and Haiku models) was used for literature search, for discussing and drafting the experimental protocol, for implementing code, for monitoring experiments, for statistical analysis and figure generation, and for polishing the text of this paper. 
\textit{(iii) Safeguards:} thresholds, controls and readings were fixed in a version-controlled protocol before the corresponding results were seen; all numbers in the paper are generated by scripts from logged result files; the authors verified the code, results, citations and text.

%% file: supp/supp.tex
\makeatletter
\providecommand{\onedot}{\futurelet\@let@token\@onedot}
\providecommand{\@onedot}{\ifx\@let@token.\else.\null\fi\xspace}
\makeatother
\providecommand{\ie}{\emph{i.e}\onedot}
\providecommand{\eg}{\emph{e.g}\onedot}
\providecommand{\etal}{\emph{et al}\onedot}
\renewcommand{\thesection}{S\arabic{section}}
\renewcommand{\thefigure}{S\arabic{figure}}
\renewcommand{\thetable}{S\arabic{table}}
\renewcommand{\theequation}{E\arabic{equation}}
\emergencystretch=2em
\setcounter{section}{0}
\setcounter{figure}{0}
\setcounter{table}{0}
\setcounter{equation}{0}
\renewcommand{\theHsection}{supp.\arabic{section}}
\renewcommand{\theHfigure}{supp.\arabic{figure}}
\renewcommand{\theHtable}{supp.\arabic{table}}
\renewcommand{\theHequation}{supp.\arabic{equation}}
\maketitlesupplementary
\noindent Section, figure and table numbers with the prefix S and equation numbers with the prefix E refer to this supplement; all others refer to the main paper.
S1 defines the terms \emph{registered}, \emph{amendment} and \emph{descriptive} used throughout.
Differences between the child-trained and the web-trained encoder are stated for a trained word readout unless a section says otherwise (class-mean prototypes: S8).
In tables, Seen and New abbreviate \Seen and \NewSplit.
The evidence closest to the main claims is in S1 (protocol and amendments), S7 (Table~\ref{tab:supp-decomp}: how far readout training moves the frozen control),
S8 and S11 (the gain sits in the encoder and does not need the test videos), S4 and S13 (item validity, human-confirmed items, new children) and S5 (home shortcut).

\section{Protocol record}\label{supp:protocol}
The protocol is a version-controlled document. It fixes the splits, item rules, thresholds and controls, and the \emph{reading} of every registered test,
\ie the conclusion that the protocol assigns to each possible outcome. It was fixed before any result on the evaluation axes existed.
A test, rule or reading is \emph{registered} if the protocol fixed it before the runs it concerns.
An \emph{amendment} is a later, committed change to the protocol.
An analysis is \emph{descriptive} if it was added after the registered results it concerns had been seen.

Ten amendments followed. Each was committed before the runs it affects were scored, and none changed a threshold, an item rule
or a reading of a comparison whose result had been seen. Amendment 6, which also set 5 seeds for the main rows, was written after the first \stdreadout results (2 seeds) had been seen (see below).
\begin{itemize}\setlength{\itemsep}{0pt}
\item Amendment 1: at most two seeds per decision-stage run (compute rule).
\item Amendment 2: the household screen of the new children re-specified (a flag defined in the original protocol could not be reproduced).
\item Amendment 3: the registered enlargement of the held-out split (S2), a target stoplist, the item-precision estimate that the protocol uses (S4), and the foil scope
  (same-child and pooled foils on both axes); before any item rating, any model score on the axes and any adaptation dev result.
\item Amendment 4: a local open-weight model as the foil-check rater.
\item Amendment 5: \Seen takes the registered fallback to 2AFC (main Sec.~4.2); rules of the list freeze; before any model score on the rated lists.
\item Amendment 6: LoRA~\cite{hu2022lora} against the \strongreadout (the best frozen readout on the \Seen dev part), 5-seed main rows, encoder probes, zero-shot toplines (S10),
  the LLM audit and the encoder pretrained without the test data (main Sec.~5.3). Written after the first adaptation results with the \stdreadout
  (2 seeds) had been seen and before any run of the tests it adds.
\item Amendments 7--9: design, budget and scheduling of the referential loss inside pretraining (main Sec.~7).
\item Amendment 10: a post hoc follow-up of that test, designed after its dev result; it is not part of this paper.
\end{itemize}
The adaptation test registered first used the \stdreadout with two pair sets for one claim, the referential pairs and the one-judge set
(main Table~2, the rows marked R under the \stdreadout, 5 seeds); because two pair sets test one claim, its intervals are at the 97.5\% level.
Amendment 6 added the test against the \strongreadout (main Table~2, shaded row) with the same thresholds; the rule stated below applies to it unchanged.
Its \frozenctl is stronger than that of the first test, and the amendment defines it by accuracy on the dev part of \Seen, before any run of the test it adds, so that the gain is not measured against a weak readout (main Sec.~1).
The configuration registered first, with the \stdreadout, also passes on both axes (main Sec.~5.2), so the pass does not depend on which of the two readouts is the control.
The choice of LoRA over full fine-tuning and LP-FT~\cite{kumar2022fine} used the dev part of \Seen; the registered test of that first stage used its test part (S6).

All descriptive analyses were computed after the registered results above.
In the main paper they are those of Secs.~4.1 (the null controls and the inflation after adaptation; the zero-shot inflation is in S5 only), 5.1, 5.4 and 6,
and the seed-matched comparison of pair sets in Sec.~5.5.
In this supplement they are those of S2, S4, S5, S7, S8 and S13, including the post hoc identifier-prefix split, all child-level inference,
the gap tables and the prototype probe of \ChildBho.
The gap analysis of main Sec.~6 (S7) is also descriptive: the paired comparison of the frozen \WebB with the adapted \ChildB,
the like-for-like gaps on seeds 0--2 and the prototype gaps before and after adaptation.
These analyses change no threshold, verdict or reading. The probes of main Sec.~5.3 (retrained readouts and class-mean prototypes; S8) are reported in main Table~2 as checks, not as registered tests; the prototype probe is among the descriptive analyses listed above.

Registered rule of an adaptation test: with 5 seeds, the item-weighted gain reaches the threshold and the lower bounds of the 97.5\% child-bootstrap interval
and of the $t$-interval over seeds are above zero; with 2 seeds (amendment 1), the $t$-interval is not used and the gain must instead be positive in each seed.
Main Sec.~3 also requires that adaptation not lower Konkle~\cite{konkle2010conceptual,vong2026robustness,frank2026scaling} accuracy by more than \konkleTolerance{} points.
Every row marked R in main Table~2 passed its rule.
The two-seed rows of \ChildBho are given per seed in S11.

\section{Data}\label{supp:data}
\paragraph{Held-out split.}
The held-out set joins the \nHoldoutInherited{} validation videos of an earlier study on the same children with a random draw of each child's remaining videos
(one permutation per child, fixed seed; \nHoldoutNewFinal{} videos); hence \nVideosHeldout{} of \nVideosPool{} videos are held out.
The draw was enlarged from \pctHoldoutFirstDraw\% (\nHoldoutTotalFirst{} held-out videos in total) to \pctHoldoutFinalDraw\% of each child's remaining videos by a fallback registered in the protocol, after a
model-free simulation of item yield and before any item was rated (amendment 3); runs started on the smaller split were stopped, marked invalid and never used.

\paragraph{Training children without \Seen items.}
\nChildrenSeen{} of the \nChildrenTrain{} training children contribute \Seen items. The others have very few videos (at most \nHoldoutPerChildFewestMax{} held-out
videos each), none of which yielded an item that passed the target, foil and frequency rules.

\paragraph{Temporal closeness of \Seen.}
Held-out videos were drawn per child, not per day, so most \Seen test items come from a day that also has a training video of the same child
(Table~\ref{tab:supp-days}; dates from the video identifiers; descriptive).
The few items from other days do not show a smaller gain, but they are too few to estimate how the gain changes with time.

\begin{table}[t]
\centering\footnotesize\setlength{\tabcolsep}{4pt}
\begin{tabular}{@{}>{\raggedright\arraybackslash}p{0.56\columnwidth}>{\raggedleft\arraybackslash}p{0.38\columnwidth}@{}}
\toprule
Scored \Seen test items on a day with a training video of the same child & \pctSameDaySeen\% (\nItemsSeenSameDay{} items, \nChildrenSeenSameDay{} children) \\
Distinct held-out videos of these items on such days & \pctSameDayVideosSeen\% of \nVideosSeenItems \\
Days to the child's nearest training video: median / 90th / 95th pct.\ / max & \gapDaysMedianSeen{} / \gapDaysPNinetySeen{} / \gapDaysPNinetyFiveSeen{} / \gapDaysMaxSeen \\
\bottomrule
\end{tabular}

\vspace{4pt}
\begin{tabular}{@{}llcc@{}}
\toprule
Readout & Version & same day & other days \\
\midrule
strong & 2AFC & \gainSameDayStrongChildBSeenTwoSc{} \ciGainSameDayStrongChildBSeenTwoSc & \gainGapDaysStrongChildBSeenTwoSc{} \ciGainGapDaysStrongChildBSeenTwoSc \\
strong & 4AFC & \gainSameDayStrongChildBSeenFourSc{} \ciGainSameDayStrongChildBSeenFourSc & \gainGapDaysStrongChildBSeenFourSc{} \ciGainGapDaysStrongChildBSeenFourSc \\
standard & 2AFC & \gainSameDayStdChildBSeenTwoSc{} \ciGainSameDayStdChildBSeenTwoSc & \gainGapDaysStdChildBSeenTwoSc{} \ciGainGapDaysStdChildBSeenTwoSc \\
standard & 4AFC & \gainSameDayStdChildBSeenFourSc{} \ciGainSameDayStdChildBSeenFourSc & \gainGapDaysStdChildBSeenFourSc{} \ciGainGapDaysStdChildBSeenFourSc \\
\bottomrule
\end{tabular}
\caption{\textbf{Temporal closeness of \Seen} (descriptive). Top: item and video shares. Bottom: LoRA gain of \ChildB over its frozen control on
\Seen test items by recording day (referential pairs, 5 seeds, 95\% child-bootstrap intervals): same day, \nItemsSeenSameDay{} items; other days, \nItemsSeenGapDays{} items of \nChildrenSeenGapDays{} children.}
\label{tab:supp-days}
\end{table}

\paragraph{New children and identifier prefixes.}
No household information is available to us for the \nChildrenNew{} new children; demographic records cover the training children only.
\nNewShared{} new children share the prefix of their participant identifier with a training child.
A nearest-neighbour screen (web-trained ViT-B features; each new child's item frames against a gallery of training-child frames) rarely found a
same-prefix training child as the most similar child. Children with a shared prefix have more recorded hours on average
(\hoursPerChildPfxShared{} vs \hoursPerChildPfxNoShared{} hours per child).
\section{Referential judge}\label{supp:judge}
On \nJudgeCardPairs{} accepted pairs, an LLM rater calibrated on \nJudgeCardHumanLabels{} human labels strictly confirmed the named object in
\judgePrecStrict{} \ciJudgePrecStrict{} of the pairs (\judgePrecAdjusted{} after a leniency correction against the human labels)
and judged \judgePrecLenient{} of them not clearly wrong.
Because about half of the accepted pairs are strictly correct, the referential pairs are VLM-selected, not ground truth (main Sec.~3):
they mark the utterances that web-scale models judge to refer to a visible object.
\paragraph{Pair sets.} Referential pairs: accepted by both judges. One-judge set: every pair accepted by the first judge (Qwen3.6-35B-A3B~\cite{qwenteam2026qwen36}); it includes the referential pairs. All pairs: every training pair with an in-vocabulary word.
Text-rank: the training pairs with the highest fixed text-only score $S = 4C + d + a + l + \hat f$, where $C$ marks an utterance containing a concrete noun
(concreteness rating at least 4 on the 1--5 scale of a published norm), $d$ a deictic word (look, see, this, that, here), $a$ an adult speaker, $l$ an utterance of 1 to 10 words,
and $\hat f$ the normalised log frequency of the most concrete noun in the training text; every utterance with a concrete noun thus ranks at or above every other one.
CLIP top-$k$: the training pairs with the highest CLIP~\cite{radford2021learning} ViT-L/14 image--utterance similarity. Both judge-free sets have the size of the referential pairs.
\section{Item and foil construction, and item quality}\label{supp:benchmark}
\paragraph{Item counts.}
\Seen has \nItemsSeenAll{} items (dev \nItemsSeenDev{} / test \nItemsSeenTest{}, split by video; \nChildrenSeenDev{} children in the dev part and
\nChildrenSeen{} in the test part); \NewSplit has \nItemsNewAll{} test items from \nChildrenNew{} children.
After the per-child cap, \nItemsSeenTestCap{} and \nItemsNewTestCap{} test items are scored.
\paragraph{Foil rules.}
Same-child foils come from the target's child, from videos other than the target's video, and show three other categories;
the four images of a trial carry four different head nouns, and no foil frame carries a judge label with the target's head noun.
Each item has \nFoilDraws{} foil draws with fixed hashed seeds, and its score is the mean over the draws (main Eq.~2).
A category is used only if its head noun occurs in at least \nMinPairsHeadNoun{} referential training pairs, and a fixed stoplist removes generic,
depiction, shape, person and body-part nouns.
\paragraph{Which model did what.}
The two referential judges (Qwen3.6-35B-A3B, Gemma-4-31B~\cite{gemmateam2026gemma4}; main Sec.~3) select the training pairs and propose the candidate targets of both axes.
Claude Sonnet~5.5 (effort high), seeing only the frame and the word, verifies every target on both axes and keeps it only if it answers that the frame shows the word.
The foil check rejects any foil frame in which the query object may be present; the next candidate replaces it, and items whose trials cannot be filled are dropped.
It was run by Qwen3.8-27B~\cite{qwenteam2026qwen38} on all foils of \Seen, on every replacement round and on 5 of the 50 parts of the first round on \NewSplit;
the other 45 first-round parts of \NewSplit had been rated by Claude Sonnet~5.5 (effort high) before amendment 4 moved the foil check to the local model, and those ratings were kept.
The foil check rated the foils of both versions, same-child and pooled, on both axes, so the inflation estimates of main Sec.~4.1 compare equally checked foils.
The audit below is Claude Sonnet~5.5 again, at lower effort (pass A low, pass B medium), so it is not independent of target verification;
two annotators confirmed the targets of \nConfirmedNew{} \NewSplit items (S13).

\paragraph{Production foil check} (descriptive; Table~\ref{tab:supp-foilcheck}).
Control words, whose objects are absent from the frame by construction, measure how often the foil check wrongly rejects; own words, the frame's own referent,
measure its sensitivity. In the first round, \Seen candidate foils were rejected far more often than control words, while on \NewSplit the two rates are close;
later rounds re-check the replacement foils of items that failed, so their rejection rates are selected. The released same-child trials were re-rated by the audit,
which judged the query object present in at least one pass in \pctFoilRejectionSeenAuditBoth\% of their foils on \Seen and \pctFoilRejectionNewAuditBoth\% on \NewSplit. The aggregates do not split rejections by foil type (same-child or pooled).

\begin{table*}[t]
\centering\footnotesize\setlength{\tabcolsep}{4pt}
\begin{tabular}{@{}lllccc@{}}
\toprule
Axis & Rater & Round & foils rejected (\%) & control words rejected (\%) & own words found (\%) \\
\midrule
\Seen & Qwen3.8-27B & 1 & \pctFoilRejectionSeenRoundOne & \pctControlFalseRejectionSeenRoundOne & \pctOwnSensitivitySeenRoundOne \\
 & & 2 & \pctFoilRejectionSeenRoundTwo & \pctControlFalseRejectionSeenRoundTwo & \pctOwnSensitivitySeenRoundTwo \\
 & & 3 & \pctFoilRejectionSeenRoundThree & \pctControlFalseRejectionSeenRoundThree & \pctOwnSensitivitySeenRoundThree \\
 & & all & \pctFoilRejectionSeenCumQwen & \pctControlFalseRejectionSeenCumQwen & \pctOwnSensitivitySeenCumQwen \\
\midrule
\NewSplit & Qwen3.8-27B & 1 (5 of 50 parts) & \pctFoilRejectionNewRoundOne & \pctControlFalseRejectionNewRoundOne & \pctOwnSensitivityNewRoundOne \\
 & & 2 & \pctFoilRejectionNewRoundTwo & \pctControlFalseRejectionNewRoundTwo & \pctOwnSensitivityNewRoundTwo \\
 & & 3 & \pctFoilRejectionNewRoundThree & \pctControlFalseRejectionNewRoundThree & \pctOwnSensitivityNewRoundThree \\
 & & all & \pctFoilRejectionNewCumQwen & \pctControlFalseRejectionNewCumQwen & \pctOwnSensitivityNewCumQwen \\
 & Claude Sonnet~5.5 & 1 (45 of 50 parts) & \pctFoilRejectionNewCumSonnet & \pctControlFalseRejectionNewCumSonnet & \pctOwnSensitivityNewCumSonnet \\
\midrule
\multicolumn{3}{@{}l}{Audit of released same-child trials, \Seen: pass A / B / either} & \pctFoilRejectionSeenAuditA{} / \pctFoilRejectionSeenAuditB{} / \pctFoilRejectionSeenAuditBoth & & \\
\multicolumn{3}{@{}l}{Audit of released same-child trials, \NewSplit: pass A / B / either} & \pctFoilRejectionNewAuditA{} / \pctFoilRejectionNewAuditB{} / \pctFoilRejectionNewAuditBoth & & \\
\bottomrule
\end{tabular}
\caption{\textbf{Foil check during construction, and audit of the released foils} (descriptive). Rejection rates over foil words (same-child and pooled foils together).
Rounds 2 and 3 re-check the replacement foils of items that failed earlier. Audit: share of foils of the released same-child trials judged to show the query object
in pass A, in pass B, or in at least one pass.}
\label{tab:supp-foilcheck}
\end{table*}
\paragraph{Item-quality quantities.}
(i) \emph{Estimated item precision}, fixed in the protocol (main Eq.~8): $P = f_{\mathrm{pos}}\,(1-c)^m$, where $f_{\mathrm{pos}}$ is the target precision on author-labelled
positive frames, $m$ the number of foils, and $c$ the residual foil contamination estimated from the foil check's rejection rate and its measured
sensitivity and specificity. $P$ is \precSeenTwo{} / \precSeenFour{} for \Seen 2AFC / 4AFC and \precNewFour{} / \precNewTwo{} for \NewSplit 4AFC / 2AFC;
falling below the protocol's fixed level of \precRequired{} on \Seen 4AFC made \Seen 2AFC primary (main Sec.~4.2).
\emph{Size criterion.} The protocol also fixed a size criterion: the half-width of a 95\% child-bootstrap interval must not exceed \sizeHalfWidthLimit{} points.
It is \sizeHalfWidthSeen{} on \Seen and \sizeHalfWidthNew{} on \NewSplit, which therefore misses the criterion (main Sec.~4.3).
(ii) \emph{Raw audit validity}: an LLM audit (Claude Sonnet~5.5 at two effort levels, two blind passes A and B: each pass saw neither the other pass's ratings, nor the verifier's decisions, nor any model score) re-checked the target and all foils of
\nAuditTargetsSeen{} test items per axis against author-labelled anchor frames; a trial is valid if the target is confirmed and every foil is judged absent
(``unsure'' counts as invalid). Raw validity is \auditRawSeenTwoA{} / \auditRawSeenTwoB{} on \Seen 2AFC, \auditRawNewFourA{} / \auditRawNewFourB{} on
\NewSplit 4AFC and \auditRawSeenFourA{} / \auditRawSeenFourB{} on \Seen 4AFC (passes A / B); trials valid in both passes are
\pctAuditValidBothSeenTwo\% (\Seen 2AFC), \pctAuditValidBothSeenFour\% (\Seen 4AFC), \pctAuditValidBothNewFour\% (\NewSplit 4AFC) and \pctAuditValidBothNewTwo\% (\NewSplit 2AFC).
Agreement of the audit with the author labels: $\kappa=$ \auditKappaA{} / \auditKappaB{} (fair to moderate).
The author labels were collected with the role of each frame (expected target, expected non-target) visible to the rater, and they cover targets and anchor frames, not the foils of the test trials;
the audit's target sheets contain only proposed targets, so its target pass, although blind in the sense of (ii), was not blind to the role of a frame either.
\paragraph{Accuracy on audit-valid trials.}
Table~\ref{tab:supp-audit} scores reference and adapted models on the audited trials.
Restricting to trials valid in both passes keeps the order of the models on both axes, except that the two most
accurate models on \Seen 2AFC, less than a point apart, swap; trials judged invalid are
still mostly answered correctly by strong models, so imperfect validity and high accuracy are compatible.

\begin{table*}[t]
\centering\footnotesize\setlength{\tabcolsep}{3.5pt}
\begin{tabular}{@{}lccccccc@{}}
\toprule
 & \multicolumn{3}{c}{\Seen 2AFC} & & \multicolumn{3}{c}{\NewSplit 4AFC} \\
\cmidrule(lr){2-4}\cmidrule(lr){6-8}
Model & all & valid (both) & invalid & & all & valid (both) & invalid \\
\midrule
\ChildB, std., frozen & \accAuditAllStdChildBSeenTwoSc & \accAuditBothStdChildBSeenTwoSc & \accAuditInvalidStdChildBSeenTwoSc & & \accAuditAllStdChildBNewFourSc & \accAuditBothStdChildBNewFourSc & \accAuditInvalidStdChildBNewFourSc \\
\ChildB, strong, frozen & \accAuditAllStrongFrozenChildBSeenTwoSc & \accAuditBothStrongFrozenChildBSeenTwoSc & \accAuditInvalidStrongFrozenChildBSeenTwoSc & & \accAuditAllStrongFrozenChildBNewFourSc & \accAuditBothStrongFrozenChildBNewFourSc & \accAuditInvalidStrongFrozenChildBNewFourSc \\
\ChildB, strong, LoRA & \accAuditAllLoraStrongChildBSeenTwoSc & \accAuditBothLoraStrongChildBSeenTwoSc & \accAuditInvalidLoraStrongChildBSeenTwoSc & & \accAuditAllLoraStrongChildBNewFourSc & \accAuditBothLoraStrongChildBNewFourSc & \accAuditInvalidLoraStrongChildBNewFourSc \\
\WebB, std., frozen & \accAuditAllStdWebBSeenTwoSc & \accAuditBothStdWebBSeenTwoSc & \accAuditInvalidStdWebBSeenTwoSc & & \accAuditAllStdWebBNewFourSc & \accAuditBothStdWebBNewFourSc & \accAuditInvalidStdWebBNewFourSc \\
\WebB, strong, frozen & \accAuditAllStrongFrozenWebBSeenTwoSc & \accAuditBothStrongFrozenWebBSeenTwoSc & \accAuditInvalidStrongFrozenWebBSeenTwoSc & & \accAuditAllStrongFrozenWebBNewFourSc & \accAuditBothStrongFrozenWebBNewFourSc & \accAuditInvalidStrongFrozenWebBNewFourSc \\
\WebB, strong, LoRA & \accAuditAllLoraStrongWebBSeenTwoSc & \accAuditBothLoraStrongWebBSeenTwoSc & \accAuditInvalidLoraStrongWebBSeenTwoSc & & \accAuditAllLoraStrongWebBNewFourSc & \accAuditBothLoraStrongWebBNewFourSc & \accAuditInvalidLoraStrongWebBNewFourSc \\
\WebL, std., frozen & \accAuditAllStdWebLSeenTwoSc & \accAuditBothStdWebLSeenTwoSc & \accAuditInvalidStdWebLSeenTwoSc & & \accAuditAllStdWebLNewFourSc & \accAuditBothStdWebLNewFourSc & \accAuditInvalidStdWebLNewFourSc \\
CLIP ViT-L/14, zero-shot & \accAuditAllZsClipSeenTwoSc & \accAuditBothZsClipSeenTwoSc & \accAuditInvalidZsClipSeenTwoSc & & \accAuditAllZsClipNewFourSc & \accAuditBothZsClipNewFourSc & \accAuditInvalidZsClipNewFourSc \\
PE-Core-L, zero-shot & \accAuditAllZsPeSeenTwoSc & \accAuditBothZsPeSeenTwoSc & \accAuditInvalidZsPeSeenTwoSc & & \accAuditAllZsPeNewFourSc & \accAuditBothZsPeNewFourSc & \accAuditInvalidZsPeNewFourSc \\
SigLIP~2, zero-shot & \accAuditAllZsSiglipSeenTwoSc & \accAuditBothZsSiglipSeenTwoSc & \accAuditInvalidZsSiglipSeenTwoSc & & \accAuditAllZsSiglipNewFourSc & \accAuditBothZsSiglipNewFourSc & \accAuditInvalidZsSiglipNewFourSc \\
\midrule
trials / children & \nAuditAccAllTrialsSeenTwoSc{} / \nAuditAccAllChildrenSeenTwoSc & \nAuditAccBothTrialsSeenTwoSc{} / \nAuditAccBothChildrenSeenTwoSc & \nAuditAccInvalidTrialsSeenTwoSc{} / \nAuditAccInvalidChildrenSeenTwoSc & & \nAuditAccAllTrialsNewFourSc{} / \nAuditAccAllChildrenNewFourSc & \nAuditAccBothTrialsNewFourSc{} / \nAuditAccBothChildrenNewFourSc & \nAuditAccInvalidTrialsNewFourSc{} / \nAuditAccInvalidChildrenNewFourSc \\
\bottomrule
\end{tabular}
\caption{\textbf{Accuracy (\%) on the audited trials} (descriptive): all audited trials, trials valid in both audit passes, and trials invalid in at least one pass
(same-child foils). Frozen standard rows: 2 seeds; \ChildB strong rows: 5 seeds; \WebB strong rows: 3 seeds. Intervals of the LoRA gains on these subsets are in Table~\ref{tab:supp-auditgain}.}
\label{tab:supp-audit}
\end{table*}
\paragraph{LoRA gains on audit-valid and invalid trials} (descriptive; Table~\ref{tab:supp-auditgain}).
For \ChildB under the \strongreadout, the gain is present on the trials that both audit passes judged valid: \gainAuditBothStrongChildBSeenTwoSc{} \ciGainAuditBothStrongChildBSeenTwoSc{} on \Seen and \gainAuditBothStrongChildBNewFourSc{} \ciGainAuditBothStrongChildBNewFourSc{} on \NewSplit.
On the audit-invalid trials it is not larger (\gainAuditInvalidStrongChildBSeenTwoSc{} and \gainAuditInvalidStrongChildBNewFourSc); these subsets are small (\nAuditAccInvalidTrialsSeenTwoSc{} trials of \nAuditAccInvalidChildrenSeenTwoSc{} children on \Seen 2AFC, \nAuditAccInvalidTrialsNewFourSc{} of \nAuditAccInvalidChildrenNewFourSc{} on \NewSplit 4AFC) and their intervals wide (Table~\ref{tab:supp-auditgain}).
The gain is therefore not concentrated on flawed items and does not need them; this is the sense of the statement in main Sec.~5.4.
For \WebB on \Seen, where it is near ceiling, the gain is small on valid trials and large
on invalid ones: much of its \Seen gain comes from trials whose target or foils the audit could not confirm.
This bears on the size of the \WebB gain on \Seen in main Table~2, not on its sign or on the direction of the gap.
On the audit-valid trials \WebB still gains (\gainAuditBothStrongWebBSeenTwoSc{} \ciGainAuditBothStrongWebBSeenTwoSc{} on \Seen, \gainAuditBothStrongWebBNewFourSc{} \ciGainAuditBothStrongWebBNewFourSc{} on \NewSplit),
and on these trials the frozen \WebB still leads the adapted \ChildB (\oneSidedAuditBothSeedsZeroToTwoSeenTwoSc{} \ciOneSidedAuditBothSeedsZeroToTwoSeenTwoSc{} on \Seen 2AFC, \oneSidedAuditBothSeedsZeroToTwoNewFourSc{} \ciOneSidedAuditBothSeedsZeroToTwoNewFourSc{} on \NewSplit 4AFC;
item-weighted, seeds 0--2; Table~\ref{tab:supp-onesided}, where several other audit intervals include zero).
The difference in differences on the audited trials is in S7.

\begin{table*}[t]
\centering\footnotesize\setlength{\tabcolsep}{3.5pt}
\begin{tabular}{@{}llcccc@{}}
\toprule
 & & \multicolumn{2}{c}{\Seen 2AFC} & \multicolumn{2}{c}{\NewSplit 4AFC} \\
\cmidrule(lr){3-4}\cmidrule(lr){5-6}
Encoder & Readout & valid (both passes) & invalid & valid (both passes) & invalid \\
\midrule
\ChildB & strong & \gainAuditBothStrongChildBSeenTwoSc{} \ciGainAuditBothStrongChildBSeenTwoSc & \gainAuditInvalidStrongChildBSeenTwoSc{} \ciGainAuditInvalidStrongChildBSeenTwoSc & \gainAuditBothStrongChildBNewFourSc{} \ciGainAuditBothStrongChildBNewFourSc & \gainAuditInvalidStrongChildBNewFourSc{} \ciGainAuditInvalidStrongChildBNewFourSc \\
\ChildB & standard & \gainAuditBothStdChildBSeenTwoSc{} \ciGainAuditBothStdChildBSeenTwoSc & \gainAuditInvalidStdChildBSeenTwoSc{} \ciGainAuditInvalidStdChildBSeenTwoSc & \gainAuditBothStdChildBNewFourSc{} \ciGainAuditBothStdChildBNewFourSc & \gainAuditInvalidStdChildBNewFourSc{} \ciGainAuditInvalidStdChildBNewFourSc \\
\WebB & strong & \gainAuditBothStrongWebBSeenTwoSc{} \ciGainAuditBothStrongWebBSeenTwoSc & \gainAuditInvalidStrongWebBSeenTwoSc{} \ciGainAuditInvalidStrongWebBSeenTwoSc & \gainAuditBothStrongWebBNewFourSc{} \ciGainAuditBothStrongWebBNewFourSc & \gainAuditInvalidStrongWebBNewFourSc{} \ciGainAuditInvalidStrongWebBNewFourSc \\
\WebB & standard & \gainAuditBothStdWebBSeenTwoSc{} \ciGainAuditBothStdWebBSeenTwoSc & \gainAuditInvalidStdWebBSeenTwoSc{} \ciGainAuditInvalidStdWebBSeenTwoSc & \gainAuditBothStdWebBNewFourSc{} \ciGainAuditBothStdWebBNewFourSc & \gainAuditInvalidStdWebBNewFourSc{} \ciGainAuditInvalidStdWebBNewFourSc \\
\bottomrule
\end{tabular}
\caption{\textbf{LoRA gain over the frozen control on the audited trials} (descriptive; points; referential pairs; \ChildB 5 seeds, \WebB 3 seeds;
95\% child-bootstrap intervals). Valid: target confirmed and every foil judged absent in both audit passes; invalid: not valid in at least one pass.}
\label{tab:supp-auditgain}
\end{table*}

\paragraph{Which version each result uses.}
Primary versions: \Seen 2AFC and \NewSplit 4AFC (all registered tests and the main text unless stated; main Sec.~4.2). \Seen 4AFC: the home-only scores and the inflation of main Sec.~4.1 and main Fig.~3 (with their \NewSplit 4AFC counterparts; S5, Tables~\ref{tab:supp-infl} and~\ref{tab:supp-rank}),
the gap tables (main Table~3, Tables~\ref{tab:supp-onesided}--\ref{tab:supp-levels}), Tables~\ref{tab:supp-ref}, \ref{tab:supp-protoho} and~\ref{tab:supp-zs}, the matched-version paragraph of S7, and the 4AFC rows of S2 and S13.
\NewSplit 2AFC: main Table~3, Tables~\ref{tab:supp-inf}--\ref{tab:supp-levels}, \ref{tab:supp-protoho} and~\ref{tab:supp-pvar}, and the matched-version paragraph of S7.
Konkle: 4AFC, 60 categories, plus the nearest-neighbour probe of S8.
\section{Home shortcut: full results}\label{supp:shortcut}
\paragraph{Null controls} (descriptive, \ChildB and \WebB, \Seen 4AFC, pooled foils; excess over chance in points).
Replacing each child's mean feature by another child's (random permutations of the children) gives \excessNullPermChildB{} \ciExcessNullPermChildB{} (\ChildB)
and \excessNullPermWebB{} \ciExcessNullPermWebB{} (\WebB); shuffling query words across categories gives
\excessNullShufChildB{} \ciExcessNullShufChildB{} (\ChildB) and \excessNullShufWebB{} \ciExcessNullShufWebB{} (\WebB).
\paragraph{\NewSplit.}
With pooled foils, home-only accuracy on \NewSplit is near chance for \ChildB (\accHomeOnlyChildBNewFourPool\% \ciAccHomeOnlyChildBNewFourPool)
and above it for \WebL (\accHomeOnlyWebLNewFourPool\% \ciAccHomeOnlyWebLNewFourPool; chance 25\%).
For children the readout never saw, such residual accuracy can reflect differences in object base rates between homes rather than a learned association;
the pooled-minus-same-child difference of accuracy (inflation, main Eq.~7) is detectable only for children seen in readout training (main Fig.~3b), and part of it may be foil difficulty or contamination (below).
\paragraph{Without the image's own video} (descriptive; \Seen, pooled foils, frozen \stdreadout on all pairs, 2 seeds).
The home mean of the main text (main Sec.~4.1, Eq.~6) includes the frames of the image's own video.
Leaving each image's own video out of its home mean gives home-only accuracies of \accHomeLovoChildBFour\% (\ChildB), \accHomeLovoChildLFour\% (\ChildL),
\accHomeLovoWebBFour\% (\WebB) and \accHomeLovoWebLFour\% (\WebL) on 4AFC (excess over chance for \ChildB: \excessHomeLovoChildBFour{} \ciExcessHomeLovoChildBFour);
leaving out every video shown in the trial gives \accHomeXvChildBFour\%, \accHomeXvChildLFour\%, \accHomeXvWebBFour\% and \accHomeXvWebLFour\%.
On 2AFC (chance 50\%) the leave-own-video-out values are \accHomeLovoChildBTwo\%, \accHomeLovoChildLTwo\%, \accHomeLovoWebBTwo\% and \accHomeLovoWebLTwo\%.
Home-only accuracy therefore stays far above chance without the image's own video, although it is lower than with it (\ChildB: \accHomeLovoChildBFour\% and \accHomeXvChildBFour\% against \accHomeOnlyChildBSeenFourPool\%).
\paragraph{Inflation on audited items and for zero-shot models} (descriptive; Table~\ref{tab:supp-infl}).
Zero-shot models were never trained on these homes, so any pooled-minus-same-child difference they show comes from the foils (residual contamination or
difficulty), not from the home shortcut; on all test items their intervals include zero. The audit rated only same-child foils (\nAuditFoilRatedSeenPool{} of the
\nAuditFoilSlotsSeenPool{} pooled foil slots of the audited \Seen items have a rating), so restricting to audited items can select trials by target validity only,
not by the validity of both foil types. On the \nAuditTargetsSeen{} audited items the intervals are wide and the zero-shot point estimates on \Seen are also positive,
so this small subset cannot separate foil contamination from the shortcut; the all-item zero-shot values bound the contamination share by the upper limits of their intervals (Table~\ref{tab:supp-infl}).
Part of the pooled-minus-same-child difference of the trained encoders may therefore be foil difficulty or contamination instead of the shortcut (main Sec.~4.1).
The zero-shot models are listed in S10.
\paragraph{Inflation after adaptation} (main Sec.~4.1): S13, with both readouts.

\begin{table*}[t]
\centering\scriptsize\setlength{\tabcolsep}{2.5pt}
\begin{tabular}{@{}lccccccc@{}}
\toprule
 & \multicolumn{3}{c}{\Seen 4AFC} & & \multicolumn{3}{c}{\NewSplit 4AFC} \\
\cmidrule(lr){2-4}\cmidrule(lr){6-8}
Model (readout) & all test items & audited items & target valid & & all test items & audited items & target valid \\
\midrule
\ChildB, standard & \poolDiffChildBSeenFour{} \ciPoolDiffChildBSeenFour & \inflAuditStdChildBSeenFour{} \ciInflAuditStdChildBSeenFour & \inflAuditValidStdChildBSeenFour{} \ciInflAuditValidStdChildBSeenFour & & \poolDiffChildBNewFour{} \ciPoolDiffChildBNewFour & \inflAuditStdChildBNewFour{} \ciInflAuditStdChildBNewFour & \inflAuditValidStdChildBNewFour{} \ciInflAuditValidStdChildBNewFour \\
\ChildL, standard & \poolDiffChildLSeenFour{} \ciPoolDiffChildLSeenFour & \inflAuditStdChildLSeenFour{} \ciInflAuditStdChildLSeenFour & \inflAuditValidStdChildLSeenFour{} \ciInflAuditValidStdChildLSeenFour & & \poolDiffChildLNewFour{} \ciPoolDiffChildLNewFour & \inflAuditStdChildLNewFour{} \ciInflAuditStdChildLNewFour & \inflAuditValidStdChildLNewFour{} \ciInflAuditValidStdChildLNewFour \\
\WebB, standard & \poolDiffWebBSeenFour{} \ciPoolDiffWebBSeenFour & \inflAuditStdWebBSeenFour{} \ciInflAuditStdWebBSeenFour & \inflAuditValidStdWebBSeenFour{} \ciInflAuditValidStdWebBSeenFour & & \poolDiffWebBNewFour{} \ciPoolDiffWebBNewFour & \inflAuditStdWebBNewFour{} \ciInflAuditStdWebBNewFour & \inflAuditValidStdWebBNewFour{} \ciInflAuditValidStdWebBNewFour \\
\WebL, standard & \poolDiffWebLSeenFour{} \ciPoolDiffWebLSeenFour & \inflAuditStdWebLSeenFour{} \ciInflAuditStdWebLSeenFour & \inflAuditValidStdWebLSeenFour{} \ciInflAuditValidStdWebLSeenFour & & \poolDiffWebLNewFour{} \ciPoolDiffWebLNewFour & \inflAuditStdWebLNewFour{} \ciInflAuditStdWebLNewFour & \inflAuditValidStdWebLNewFour{} \ciInflAuditValidStdWebLNewFour \\
\ChildB, strong (frozen control) & \inflCtlStrongChildBSeenFour{} \ciInflCtlStrongChildBSeenFour & \inflAuditStrongChildBSeenFour{} \ciInflAuditStrongChildBSeenFour & \inflAuditValidStrongChildBSeenFour{} \ciInflAuditValidStrongChildBSeenFour & & --- & \inflAuditStrongChildBNewFour{} \ciInflAuditStrongChildBNewFour & \inflAuditValidStrongChildBNewFour{} \ciInflAuditValidStrongChildBNewFour \\
\WebB, strong (frozen control) & --- & \inflAuditStrongWebBSeenFour{} \ciInflAuditStrongWebBSeenFour & \inflAuditValidStrongWebBSeenFour{} \ciInflAuditValidStrongWebBSeenFour & & --- & \inflAuditStrongWebBNewFour{} \ciInflAuditStrongWebBNewFour & \inflAuditValidStrongWebBNewFour{} \ciInflAuditValidStrongWebBNewFour \\
CLIP ViT-L/14, zero-shot & \inflAllZsClipSeenFour{} \ciInflAllZsClipSeenFour & \inflAuditZsClipSeenFour{} \ciInflAuditZsClipSeenFour & \inflAuditValidZsClipSeenFour{} \ciInflAuditValidZsClipSeenFour & & \inflAllZsClipNewFour{} \ciInflAllZsClipNewFour & \inflAuditZsClipNewFour{} \ciInflAuditZsClipNewFour & \inflAuditValidZsClipNewFour{} \ciInflAuditValidZsClipNewFour \\
PE-Core-L, zero-shot & \inflAllZsPeSeenFour{} \ciInflAllZsPeSeenFour & \inflAuditZsPeSeenFour{} \ciInflAuditZsPeSeenFour & \inflAuditValidZsPeSeenFour{} \ciInflAuditValidZsPeSeenFour & & \inflAllZsPeNewFour{} \ciInflAllZsPeNewFour & \inflAuditZsPeNewFour{} \ciInflAuditZsPeNewFour & \inflAuditValidZsPeNewFour{} \ciInflAuditValidZsPeNewFour \\
SigLIP~2, zero-shot & \inflAllZsSiglipSeenFour{} \ciInflAllZsSiglipSeenFour & \inflAuditZsSiglipSeenFour{} \ciInflAuditZsSiglipSeenFour & \inflAuditValidZsSiglipSeenFour{} \ciInflAuditValidZsSiglipSeenFour & & \inflAllZsSiglipNewFour{} \ciInflAllZsSiglipNewFour & \inflAuditZsSiglipNewFour{} \ciInflAuditZsSiglipNewFour & \inflAuditValidZsSiglipNewFour{} \ciInflAuditValidZsSiglipNewFour \\
\bottomrule
\end{tabular}
\caption{\textbf{Inflation} (pooled-foil minus same-child accuracy on the same items, points; 95\% child-bootstrap intervals; descriptive).
All test items: the capped test items; audited items: the \nAuditTargetsSeen{} audited items per axis; target valid: audited items whose target both audit passes confirmed.
Standard rows: frozen \stdreadout on all pairs, 2 seeds (main Fig.~3b); strong rows: the frozen control of the \strongreadout (all test items: 5 seeds, S13); --- not computed.}
\label{tab:supp-infl}
\end{table*}
\paragraph{Ranking under pooled and same-child foils} (descriptive; Table~\ref{tab:supp-rank}).
Our reimplementation of the pooled-foil protocol does not change which encoders lead: with a trained word readout both web-trained encoders score above both child-trained ones on both axes, with pooled and with same-child foils.
The \WebL--\ChildB gap on \Seen 4AFC is smaller with pooled foils than with same-child foils (\gapRecSeenFourPool{} against \gapRecSeenFourSc{} points); on \NewSplit it is about the same (\gapRecNewFourPool{} against \gapRecNewFourSc).
We scored only our reimplementation, so these results do not check the numbers that other work published with the original pooled-foil benchmark.
\input{supp/tables/ranking}
\section{Training details}\label{supp:training}
\paragraph{Readouts} (main Sec.~3). Standard readout: batch \stdBatch, constant learning rate \stdHeadLr, learned temperature, text dropout \stdTextDropout,
\nEpochs{} epochs over its training pairs (only the selected pairs, or all pairs), final epoch scored.
The \stdreadout takes its recipe from Frank \etal~\cite{frank2026scaling}: the bag-of-words text tower, a linear projection of frozen image features to 512 dimensions,
a symmetric InfoNCE loss with a learned temperature, batch size, learning rate and number of epochs. It is not their readout, in two respects.
(i) \emph{Image features.} We use one vector per frame, the mean $\bar f(x)$ of the patch features. Their readout keeps 16 region features $f_r(x)$ per frame
(a 4$\times$4 average-pooled grid of patch features) and scores a frame by its best-matching region (multiple-instance learning).
With $W$ the linear projection and $t(w)$ the text embedding of word $w$, the two scores are
\begin{equation}
\begin{aligned}
s_{\mathrm{ours}}(x,w) &= \cos\bigl(W\bar f(x),\,t(w)\bigr),\\
s_{\mathrm{MIL}}(x,w) &= \max_{r=1,\dots,16}\cos\bigl(Wf_r(x),\,t(w)\bigr);
\end{aligned}
\label{eq:supp-pool}
\end{equation}
they compare this with mean pooling in Fig.~S4 of their paper and report that regions gave modest increases, for some models and dataset sizes only.
(ii) \emph{Epoch.} We score the final epoch; they select the epoch on held-out categories of their external test.
No readout reported in this paper uses region features, so the cost of freezing is measured against mean-pooled frozen readouts only.
Strong readout: batch \strongBatch, learning rate \strongHeadLr{} with one warm-up epoch and cosine decay, fixed temperature \strongTemperature, text dropout
\strongTextDropout; pair weighting (main Eq.~5): every training pair enters the batches (\nEpochs{} epochs over all pairs), with loss terms only for the selected pairs and the others as negatives.
It was the best of the four recipe $\times$ pair-use cells on the \Seen dev part; the last block of Table~\ref{tab:supp-decomp} gives the contrasts between these cells on the test items.
\paragraph{LoRA} (main Sec.~3). Rank \loraRank, $\alpha=\loraAlpha$, attention qkv and output projections of every block; encoder learning rate \loraEncoderLr, one warm-up epoch, cosine decay;
\nEpochs{} epochs, trained with the readout.
\paragraph{Choice of adapter: the clean-label stage (\Seen).}
The adapter of main Secs.~3 and~5.2 was chosen in the first test stage (2 seeds), which uses the judges' referent noun as text instead of the utterance
(the protocol names this stage ``upper bound with clean nouns'', for utterance-text runs with the same readout; it does not bound the \strongreadout runs of main Table~2).
With the \stdreadout recipe, the gains on the \Seen test part are: full fine-tuning \gainThreeAFullChildBSeen{} \ciGainThreeAFullChildBSeen,
LP-FT \gainThreeALpFtChildBSeen{} \ciGainThreeALpFtChildBSeen, LoRA \gainThreeALoraChildBSeen{} \ciGainThreeALoraChildBSeen{} points; all three passed the registered test.
LoRA was chosen for the later stages by its gain on the \Seen dev part; on the test part it also has the largest point estimate.
\paragraph{Seeds, intervals and hardware.} Frozen reference rows use 2 seeds. Main rows use 5 seeds and 97.5\% intervals, since two pair sets
(one and two judges) were tested for one claim; contrast rows use 3 seeds and 95\% intervals.
A \frozenctl is the run of its adapted arm with one setting changed, the encoder learning rate, which is set to 0 (main Eq.~1): trainer, pairs, readout recipe, schedule, evaluation and seed are the same.
Seeds 0--1 and 2--4 ran on two GPU types; arm and control of a seed always shared one, so the two arms of a paired difference never differ in hardware.
Recipe and settings were chosen for \ChildB and applied unchanged to \WebB.
\section{Complete results}\label{supp:results}
\paragraph{Frozen encoders and the protocol's named gap.}
Table~\ref{tab:supp-ref} gives the accuracy of the four frozen encoders with the \stdreadout on all pairs (2 seeds) on \Seen 2AFC and 4AFC, \NewSplit 4AFC and Konkle;
on these versions both web-trained encoders lead both child-trained ones, and \ChildL is not better than \ChildB (main Sec.~4.3).
On \NewSplit 2AFC, \WebB leads \ChildB with the frozen \stdreadout by \gtItemWtGapStdSeedsZeroOneNewTwoSc{} \ciGtItemWtGapStdSeedsZeroOneNewTwoSc{} points (seeds 0--1; Table~\ref{tab:supp-gap}); values of \ChildL and \WebL on this version are not printed.
The protocol names one web--child gap for reporting: \WebL minus \ChildB with the \stdreadout on the 4AFC same-child versions; the last row of the table gives it.
The gap analysis of the main text (main Sec.~6, main Table~3) uses \WebB minus \ChildB under the \strongreadout, so that the two encoders have the same size (ViT-B) and the same readout; the comparison of the adapted \ChildB with the frozen \WebL is given below.
\input{supp/tables/reference}
\paragraph{Decomposition of the cumulative change.}
Table~\ref{tab:supp-decomp} splits the change from the frozen \stdreadout on all pairs (\nEpochs{} epochs) to LoRA under the
\strongreadout into paired steps (main Sec.~5.1; main Fig.~4a shows the \NewSplit column for \ChildB and \WebB). Each step uses all seeds of its two arms, so seed sets differ between steps; the steps add up to the cumulative change.
Steps 1--3 change only the readout of the frozen encoder; their sum is the row ``readout training alone''.
\WebB has no step-matched all-pairs run, so its first two steps are one.
Step 2 is a frozen-readout step: training the frozen readout of \ChildB on the referential pairs instead of all pairs raises its Konkle accuracy (\decompTwoSelectChildBKonkle{} \ciDecompTwoSelectChildBKonkle); the statement of main Sec.~5.5 concerns the LoRA gains of main Table~2.
Likewise, the statement of main Sec.~6.4 that Konkle accuracy does not change detectably concerns the LoRA step of \ChildB (step 4: \decompFourLoraChildBKonkle{} \ciDecompFourLoraChildBKonkle); for \WebB the LoRA step raises Konkle accuracy (\decompFourLoraWebBKonkle{} \ciDecompFourLoraWebBKonkle).

\begin{table*}[t]
\centering\footnotesize\setlength{\tabcolsep}{3.5pt}
\begin{tabular}{@{}llccc@{}}
\toprule
Encoder & Step & \Seen 2AFC & \NewSplit 4AFC & Konkle \\
\midrule
\ChildB & 1 fewer steps (all pairs, step-matched) & \decompOneLengthChildBSeenTwoSc{} \ciDecompOneLengthChildBSeenTwoSc & \decompOneLengthChildBNewFourSc{} \ciDecompOneLengthChildBNewFourSc & \decompOneLengthChildBKonkle{} \ciDecompOneLengthChildBKonkle \\
 & 2 referential pairs (matched steps) & \decompTwoSelectChildBSeenTwoSc{} \ciDecompTwoSelectChildBSeenTwoSc & \decompTwoSelectChildBNewFourSc{} \ciDecompTwoSelectChildBNewFourSc & \decompTwoSelectChildBKonkle{} \ciDecompTwoSelectChildBKonkle \\
 & 3 strong readout & \decompThreeStrongChildBSeenTwoSc{} \ciDecompThreeStrongChildBSeenTwoSc & \decompThreeStrongChildBNewFourSc{} \ciDecompThreeStrongChildBNewFourSc & \decompThreeStrongChildBKonkle{} \ciDecompThreeStrongChildBKonkle \\
 & 1--3 summed (readout training alone) & \decompSumOneToThreeChildBSeenTwoSc{} & \decompSumOneToThreeChildBNewFourSc{} & --- \\
 & 4 LoRA & \decompFourLoraChildBSeenTwoSc{} \ciDecompFourLoraChildBSeenTwoSc & \decompFourLoraChildBNewFourSc{} \ciDecompFourLoraChildBNewFourSc & \decompFourLoraChildBKonkle{} \ciDecompFourLoraChildBKonkle \\
 & cumulative & \decompCumulativeChildBSeenTwoSc{} \ciDecompCumulativeChildBSeenTwoSc & \decompCumulativeChildBNewFourSc{} \ciDecompCumulativeChildBNewFourSc & \decompCumulativeChildBKonkle{} \ciDecompCumulativeChildBKonkle \\
\midrule
\WebB & 1+2 referential pairs, matched steps & \decompOneTwoCombinedWebBSeenTwoSc{} \ciDecompOneTwoCombinedWebBSeenTwoSc & \decompOneTwoCombinedWebBNewFourSc{} \ciDecompOneTwoCombinedWebBNewFourSc & \decompOneTwoCombinedWebBKonkle{} \ciDecompOneTwoCombinedWebBKonkle \\
 & 3 strong readout & \decompThreeStrongWebBSeenTwoSc{} \ciDecompThreeStrongWebBSeenTwoSc & \decompThreeStrongWebBNewFourSc{} \ciDecompThreeStrongWebBNewFourSc & \decompThreeStrongWebBKonkle{} \ciDecompThreeStrongWebBKonkle \\
 & 4 LoRA & \decompFourLoraWebBSeenTwoSc{} \ciDecompFourLoraWebBSeenTwoSc & \decompFourLoraWebBNewFourSc{} \ciDecompFourLoraWebBNewFourSc & \decompFourLoraWebBKonkle{} \ciDecompFourLoraWebBKonkle \\
 & cumulative & \decompCumulativeWebBSeenTwoSc{} \ciDecompCumulativeWebBSeenTwoSc & \decompCumulativeWebBNewFourSc{} \ciDecompCumulativeWebBNewFourSc & \decompCumulativeWebBKonkle{} \ciDecompCumulativeWebBKonkle \\
\midrule
\multicolumn{2}{@{}l}{\ChildB, step 3 in the $2\times2$ cells (seeds 0--1): recipe only} & \decompThreeRecipeChildBSeenTwoSc{} \ciDecompThreeRecipeChildBSeenTwoSc & \decompThreeRecipeChildBNewFourSc{} \ciDecompThreeRecipeChildBNewFourSc & \\
\multicolumn{2}{@{}l}{\quad pair weighting only} & \decompThreeFormChildBSeenTwoSc{} \ciDecompThreeFormChildBSeenTwoSc & \decompThreeFormChildBNewFourSc{} \ciDecompThreeFormChildBNewFourSc & \\
\multicolumn{2}{@{}l}{\quad interaction} & \decompThreeInterChildBSeenTwoSc{} \ciDecompThreeInterChildBSeenTwoSc & \decompThreeInterChildBNewFourSc{} \ciDecompThreeInterChildBNewFourSc & \\
\multicolumn{2}{@{}l}{\quad both (strong readout cell minus standard cell)} & \decompThreeCellsChildBSeenTwoSc{} \ciDecompThreeCellsChildBSeenTwoSc & \decompThreeCellsChildBNewFourSc{} \ciDecompThreeCellsChildBNewFourSc & \\
\bottomrule
\end{tabular}
\caption{\textbf{Paired steps from the frozen standard readout to adaptation} (descriptive; points; 95\% intervals: child bootstrap for \SameHome,
category bootstrap over the 60 Konkle test categories, which does not reflect seed variability). Seeds: standard all-pairs readout 2; step-matched all-pairs
control 3; \ChildB referential-pair, strong-readout and LoRA stages 5; \WebB stages after the first 3. The row ``1--3 summed'' is the sum of the unrounded steps 1 to 3 (no interval); on \NewSplit it is the quantity quoted in main Sec.~5.1.}
\label{tab:supp-decomp}
\end{table*}

\paragraph{Item- and child-weighted gains.}
The registered statistic $\Delta$ (main Eq.~3) weights items. With $d_i$ the seed-averaged gain of item $i$ (main Eq.~3), $\mathcal{I}_k$ the items of child $k$
and $\mathcal{K}$ the children with at least ten items (\nChildWtStrongChildBSeenTwoSc{} on \Seen, \nChildWtStrongChildBNewFourSc{} on \NewSplit),
the gain of child $k$ and the child-weighted gain are
\begin{equation}
\begin{aligned}
D_k &= \frac{100}{|\mathcal{I}_k|}\sum_{i\in\mathcal{I}_k} d_i,\\
\Delta_{\mathrm{child}} &= \frac{1}{|\mathcal{K}|}\sum_{k\in\mathcal{K}} D_k
\end{aligned}
\label{eq:supp-childwt}
\end{equation}
(Table~\ref{tab:supp-childwt}). The ``child mean'' of Tables~\ref{tab:supp-inf}, \ref{tab:supp-onesided}, \ref{tab:supp-gapchild}, \ref{tab:supp-levels} and~\ref{tab:supp-hoscope} is $\Delta_{\mathrm{child}}$, with a $t$-interval over the children;
for a difference of two systems, the item-level difference takes the place of $d_i$.

\begin{table*}[t]
\centering\footnotesize\setlength{\tabcolsep}{3.5pt}
\begin{tabular}{@{}llcccc@{}}
\toprule
 & & \multicolumn{2}{c}{\Seen 2AFC} & \multicolumn{2}{c}{\NewSplit 4AFC} \\
\cmidrule(lr){3-4}\cmidrule(lr){5-6}
Encoder & Readout & item-weighted & child-weighted & item-weighted & child-weighted \\
\midrule
\ChildB & strong & \gainItemWtStrongChildBSeenTwoSc{} \ciGainItemWtStrongChildBSeenTwoSc & \gainChildWtStrongChildBSeenTwoSc{} \ciGainChildWtStrongChildBSeenTwoSc & \gainItemWtStrongChildBNewFourSc{} \ciGainItemWtStrongChildBNewFourSc & \gainChildWtStrongChildBNewFourSc{} \ciGainChildWtStrongChildBNewFourSc \\
\ChildB & standard & \gainItemWtStdChildBSeenTwoSc{} \ciGainItemWtStdChildBSeenTwoSc & \gainChildWtStdChildBSeenTwoSc{} \ciGainChildWtStdChildBSeenTwoSc & \gainItemWtStdChildBNewFourSc{} \ciGainItemWtStdChildBNewFourSc & \gainChildWtStdChildBNewFourSc{} \ciGainChildWtStdChildBNewFourSc \\
\WebB & strong & \gainItemWtStrongWebBSeenTwoSc{} \ciGainItemWtStrongWebBSeenTwoSc & \gainChildWtStrongWebBSeenTwoSc{} \ciGainChildWtStrongWebBSeenTwoSc & \gainItemWtStrongWebBNewFourSc{} \ciGainItemWtStrongWebBNewFourSc & \gainChildWtStrongWebBNewFourSc{} \ciGainChildWtStrongWebBNewFourSc \\
\WebB & standard & \gainItemWtStdWebBSeenTwoSc{} \ciGainItemWtStdWebBSeenTwoSc & \gainChildWtStdWebBSeenTwoSc{} \ciGainChildWtStdWebBSeenTwoSc & \gainItemWtStdWebBNewFourSc{} \ciGainItemWtStdWebBNewFourSc & \gainChildWtStdWebBNewFourSc{} \ciGainChildWtStdWebBNewFourSc \\
\midrule
\multicolumn{2}{@{}l}{\ChildB, strong, shared prefix} & & & \gainItemWtStrongChildBNewSharedFourSc{} \ciGainItemWtStrongChildBNewSharedFourSc & \gainChildWtStrongChildBNewSharedFourSc{} \ciGainChildWtStrongChildBNewSharedFourSc \\
\multicolumn{2}{@{}l}{\ChildB, strong, no shared prefix} & & & \gainItemWtStrongChildBNewNoSharedFourSc{} \ciGainItemWtStrongChildBNewNoSharedFourSc & \gainChildWtStrongChildBNewNoSharedFourSc{} \ciGainChildWtStrongChildBNewNoSharedFourSc \\
\bottomrule
\end{tabular}
\caption{\textbf{LoRA gain over the frozen control, weighted by item or by child} (descriptive; referential pairs; \ChildB 5 seeds, \WebB 3 seeds;
95\% child-bootstrap intervals, so the item-weighted intervals of the \ChildB rows differ from the 97.5\% intervals of main Table~2).}
\label{tab:supp-childwt}
\end{table*}

\paragraph{Small-cluster inference} (descriptive; Table~\ref{tab:supp-inf}).
With \nChildrenNew{} new children, and \nNewShared{} per prefix group, percentile intervals may under-cover. We therefore also report the mean over children
(children with at least ten items) with a $t$-interval, a BCa interval~\cite{efron1987better} and an exact sign-flip test over children (for the group difference, an exact
permutation of the group labels; Eq.~\eqref{eq:supp-perm}). With the child gains $D_k$ of Eq.~\eqref{eq:supp-childwt} for $K$ children
(for a difference of two gains, $D_k$ is the difference of the two child gains), the sign-flip $p$-value is
\begin{equation}
p=\frac{1}{2^{K}}\sum_{\epsilon\in\{-1,1\}^{K}}\mathbf{1}\Bigl[\,\Bigl|\sum_{k}\epsilon_k D_k\Bigr|\ge\Bigl|\sum_{k}D_k\Bigr|\,\Bigr].
\label{eq:supp-signflip}
\end{equation} The registered statistic is the item-weighted gain, to which the threshold of \thrAddNew{} points applies; the child-level estimators are descriptive (S1) and were added as checks of the inference with few children.
The LoRA gain under the \strongreadout on \NewSplit is positive under every method, with every interval above zero; so is the gain under the \stdreadout.
The post hoc prefix-group difference has intervals above zero under every method on 4AFC (uncorrected $p$-values; S13). On 2AFC the methods disagree under the \strongreadout (permutation $p=\permPChildMeanSeedsAllFiveTwoSidedStrongNewTwoSc$), while under the \stdreadout the permutation test gives $p=\permPChildMeanSeedsAllFiveTwoSidedStdNewTwoSc$ (Table~\ref{tab:supp-pvar}). The \WebB gain exceeds the \ChildB gain on \NewSplit under every method.
On \Seen, where the adapted \WebB is near ceiling, the difference in differences is positive item-weighted but not reliable at child level, so we draw no conclusion there about which encoder gains more.
The referential pairs beat all pairs and both judge-free selections under every method on \NewSplit, on tests whose targets the same judges proposed (main Sec.~5.5).

\begin{table*}[t]
\centering\scriptsize\setlength{\tabcolsep}{3pt}
\begin{tabular}{@{}lcccc@{}}
\toprule
Quantity (\ChildB unless stated; points) & item-weighted [95\%] & child mean, $t$-interval & BCa & $p$ \\
\midrule
LoRA gain, strong readout, \NewSplit 4AFC & \infItemWtLoraStrongChildBNewFourSc{} \ciInfItemWtLoraStrongChildBNewFourSc & \infTIntLoraStrongChildBNewFourSc{} \ciInfTIntLoraStrongChildBNewFourSc & \ciInfBcaLoraStrongChildBNewFourSc & \infSignFlipPLoraStrongChildBNewFourSc \\
LoRA gain, strong readout, \NewSplit 2AFC & \infItemWtLoraStrongChildBNewTwoSc{} \ciInfItemWtLoraStrongChildBNewTwoSc & \infTIntLoraStrongChildBNewTwoSc{} \ciInfTIntLoraStrongChildBNewTwoSc & \ciInfBcaLoraStrongChildBNewTwoSc & \infSignFlipPLoraStrongChildBNewTwoSc \\
LoRA gain, standard readout, \NewSplit 4AFC & \infItemWtLoraStdChildBNewFourSc{} \ciInfItemWtLoraStdChildBNewFourSc & \infTIntLoraStdChildBNewFourSc{} \ciInfTIntLoraStdChildBNewFourSc & \ciInfBcaLoraStdChildBNewFourSc & \infSignFlipPLoraStdChildBNewFourSc \\
LoRA gain, standard readout, \NewSplit 2AFC & \infItemWtLoraStdChildBNewTwoSc{} \ciInfItemWtLoraStdChildBNewTwoSc & \infTIntLoraStdChildBNewTwoSc{} \ciInfTIntLoraStdChildBNewTwoSc & \ciInfBcaLoraStdChildBNewTwoSc & \infSignFlipPLoraStdChildBNewTwoSc \\
LoRA gain of \WebB, strong readout, \NewSplit 4AFC & \infItemWtLoraStrongWebBNewFourSc{} \ciInfItemWtLoraStrongWebBNewFourSc & \infTIntLoraStrongWebBNewFourSc{} \ciInfTIntLoraStrongWebBNewFourSc & \ciInfBcaLoraStrongWebBNewFourSc & \infSignFlipPLoraStrongWebBNewFourSc \\
Prefix groups, shared minus not shared, strong, 4AFC$^\ast$ & \infItemWtGroupStrongChildBDeltaNewFourSc{} \ciInfItemWtGroupStrongChildBDeltaNewFourSc & \infTIntGroupStrongChildBDeltaNewFourSc{} \ciInfTIntGroupStrongChildBDeltaNewFourSc & \ciInfBcaGroupStrongChildBDeltaNewFourSc & \infSignFlipPGroupStrongChildBDeltaNewFourSc \\
Prefix groups, shared minus not shared, strong, 2AFC$^\ast$ & \infItemWtGroupStrongChildBDeltaNewTwoSc{} \ciInfItemWtGroupStrongChildBDeltaNewTwoSc & \infTIntGroupStrongChildBDeltaNewTwoSc{} \ciInfTIntGroupStrongChildBDeltaNewTwoSc & \ciInfBcaGroupStrongChildBDeltaNewTwoSc & \infSignFlipPGroupStrongChildBDeltaNewTwoSc \\
Prefix groups, shared minus not shared, standard, 4AFC$^\ast$ & \infItemWtGroupStdChildBDeltaNewFourSc{} \ciInfItemWtGroupStdChildBDeltaNewFourSc & \infTIntGroupStdChildBDeltaNewFourSc{} \ciInfTIntGroupStdChildBDeltaNewFourSc & \ciInfBcaGroupStdChildBDeltaNewFourSc & \infSignFlipPGroupStdChildBDeltaNewFourSc \\
No-shared-prefix group alone, strong, 4AFC & \infItemWtGroupStrongChildBNoSharedNewFourSc{} \ciInfItemWtGroupStrongChildBNoSharedNewFourSc & \infTIntGroupStrongChildBNoSharedNewFourSc{} \ciInfTIntGroupStrongChildBNoSharedNewFourSc & \ciInfBcaGroupStrongChildBNoSharedNewFourSc & \infSignFlipPGroupStrongChildBNoSharedNewFourSc \\
Difference in differences (\ChildB$-$\WebB), strong, \Seen 2AFC & \infItemWtDidStrongSeenTwoSc{} \ciInfItemWtDidStrongSeenTwoSc & \infTIntDidStrongSeenTwoSc{} \ciInfTIntDidStrongSeenTwoSc & \ciInfBcaDidStrongSeenTwoSc & \infSignFlipPDidStrongSeenTwoSc \\
Difference in differences (\ChildB$-$\WebB), strong, \NewSplit 4AFC & \infItemWtDidStrongNewFourSc{} \ciInfItemWtDidStrongNewFourSc & \infTIntDidStrongNewFourSc{} \ciInfTIntDidStrongNewFourSc & \ciInfBcaDidStrongNewFourSc & \infSignFlipPDidStrongNewFourSc \\
Referential minus all pairs (LoRA gains), standard, \Seen 2AFC & \infItemWtSelVsAllPairsSeenTwoSc{} \ciInfItemWtSelVsAllPairsSeenTwoSc & \infTIntSelVsAllPairsSeenTwoSc{} \ciInfTIntSelVsAllPairsSeenTwoSc & \ciInfBcaSelVsAllPairsSeenTwoSc & \infSignFlipPSelVsAllPairsSeenTwoSc \\
Referential minus all pairs (LoRA gains), standard, \NewSplit 4AFC & \infItemWtSelVsAllPairsNewFourSc{} \ciInfItemWtSelVsAllPairsNewFourSc & \infTIntSelVsAllPairsNewFourSc{} \ciInfTIntSelVsAllPairsNewFourSc & \ciInfBcaSelVsAllPairsNewFourSc & \infSignFlipPSelVsAllPairsNewFourSc \\
Referential minus text-rank (LoRA gains), standard, \NewSplit 4AFC & \infItemWtSelVsTrankNewFourSc{} \ciInfItemWtSelVsTrankNewFourSc & \infTIntSelVsTrankNewFourSc{} \ciInfTIntSelVsTrankNewFourSc & \ciInfBcaSelVsTrankNewFourSc & \infSignFlipPSelVsTrankNewFourSc \\
Referential minus CLIP top-$k$ (LoRA gains), standard, \NewSplit 4AFC & \infItemWtSelVsClipNewFourSc{} \ciInfItemWtSelVsClipNewFourSc & \infTIntSelVsClipNewFourSc{} \ciInfTIntSelVsClipNewFourSc & \ciInfBcaSelVsClipNewFourSc & \infSignFlipPSelVsClipNewFourSc \\
Strong-readout step minus LoRA step, \NewSplit 4AFC & \infItemWtStepThreeMinusFourNewFourSc{} \ciInfItemWtStepThreeMinusFourNewFourSc & \infTIntStepThreeMinusFourNewFourSc{} \ciInfTIntStepThreeMinusFourNewFourSc & \ciInfBcaStepThreeMinusFourNewFourSc & \infSignFlipPStepThreeMinusFourNewFourSc \\
Strong-readout step minus LoRA step, \Seen 2AFC & \infItemWtStepThreeMinusFourSeenTwoSc{} \ciInfItemWtStepThreeMinusFourSeenTwoSc & \infTIntStepThreeMinusFourSeenTwoSc{} \ciInfTIntStepThreeMinusFourSeenTwoSc & \ciInfBcaStepThreeMinusFourSeenTwoSc & \infSignFlipPStepThreeMinusFourSeenTwoSc \\
Fewer-steps + strong-readout steps minus LoRA step, \NewSplit 4AFC & \infItemWtStepOneThreeMinusFourNewFourSc{} \ciInfItemWtStepOneThreeMinusFourNewFourSc & \infTIntStepOneThreeMinusFourNewFourSc{} \ciInfTIntStepOneThreeMinusFourNewFourSc & \ciInfBcaStepOneThreeMinusFourNewFourSc & \infSignFlipPStepOneThreeMinusFourNewFourSc \\
Fewer-steps + strong-readout steps minus LoRA step, \Seen 2AFC & \infItemWtStepOneThreeMinusFourSeenTwoSc{} \ciInfItemWtStepOneThreeMinusFourSeenTwoSc & \infTIntStepOneThreeMinusFourSeenTwoSc{} \ciInfTIntStepOneThreeMinusFourSeenTwoSc & \ciInfBcaStepOneThreeMinusFourSeenTwoSc & \infSignFlipPStepOneThreeMinusFourSeenTwoSc \\
\bottomrule
\end{tabular}
\caption{\textbf{Inference with few clusters} (descriptive). Item-weighted: the registered statistic with a child-bootstrap 95\% interval (the 5-seed main rows
of main Table~2 use 97.5\%). Child mean: mean over children with at least ten items (\nChildrenNew{} on \NewSplit, \nChildWtStrongChildBSeenTwoSc{} on \Seen), with a $t$-interval
(Welch for the group differences) and a BCa interval. $p$: exact two-sided sign-flip test over children (Eq.~\eqref{eq:supp-signflip}); $^\ast$exact two-sided permutation of the group labels (Eq.~\eqref{eq:supp-perm}) over the
\nPermSplits{} splits, on the difference of child means with all five seeds (the reference statistic of S13; the main text prints item-weighted group gains and no $p$-value; variants in Table~\ref{tab:supp-pvar}).
Differences in differences use seeds 0--2 of both encoders; steps are those of Table~\ref{tab:supp-decomp}.}
\label{tab:supp-inf}
\end{table*}

\paragraph{Matched versions and \NewSplit 2AFC.}
LoRA under the \strongreadout gains \gainItemWtStrongChildBSeenFourSc{} \ciGainItemWtStrongChildBSeenFourSc{} on \Seen 4AFC and
\gainItemWtStrongChildBNewTwoSc{} \ciGainItemWtStrongChildBNewTwoSc{} on \NewSplit 2AFC (95\%), against \gainItemWtStrongChildBSeenTwoSc{} on \Seen 2AFC and
\gainItemWtStrongChildBNewFourSc{} on \NewSplit 4AFC.
On matched seeds 0--2, the referential pairs gain \infItemWtSelVsAllPairsSeenTwoSc{} \ciInfItemWtSelVsAllPairsSeenTwoSc{} (\Seen 2AFC) and \infItemWtSelVsAllPairsNewFourSc{} \ciInfItemWtSelVsAllPairsNewFourSc{} (\NewSplit 4AFC) points more than all pairs, step-matched, under the \stdreadout (main Sec.~5.5; descriptive). On \NewSplit 2AFC, the cumulative change from the standard all-pairs readout is
\decompCumulativeChildBNewTwoSc{} \ciDecompCumulativeChildBNewTwoSc{} for \ChildB and \decompCumulativeWebBNewTwoSc{} \ciDecompCumulativeWebBNewTwoSc{} for \WebB,
and the \WebB--\ChildB gap after adaptation is in Table~\ref{tab:supp-gap}.

\paragraph{The \WebB--\ChildB gap on Konkle.}
Konkle items were chosen by no judge. With seeds 0--1 for every term, the \WebB--\ChildB gap on Konkle with a trained word readout is
\gapKonkleStageStdSeedsZeroOne{} \ciGapKonkleStageStdSeedsZeroOne{} with the frozen \stdreadout on all pairs,
\gapKonkleStageStrongSeedsZeroOne{} \ciGapKonkleStageStrongSeedsZeroOne{} with the frozen \strongreadout and
\gapKonkleStageLoraSeedsZeroOne{} \ciGapKonkleStageLoraSeedsZeroOne{} after LoRA; the changes are
\gapKonkleChangeStdToStrongSeedsZeroOne{} \ciGapKonkleChangeStdToStrongSeedsZeroOne{} and \gapKonkleChangeStrongToLoraSeedsZeroOne{} \ciGapKonkleChangeStrongToLoraSeedsZeroOne{}
(total \gapKonkleChangeStdToLoraSeedsZeroOne{} \ciGapKonkleChangeStdToLoraSeedsZeroOne; category bootstrap; descriptive).
The gap does not shrink at any stage; whether it grows is not resolved.

\paragraph{Frozen \WebB minus adapted \ChildB, with a trained word readout} (gap analysis of main Sec.~6; descriptive; Table~\ref{tab:supp-onesided}).
This analysis supports the comparison of main Sec.~6.2.
It pairs, item by item and on the same trials, the frozen \WebB (the frozen control of the \strongreadout arm) with the adapted \ChildB (the LoRA arm; \strongreadout, referential pairs).
Seeds 0--2 on both sides are all three seeds of \WebB; seeds 0--1 are a sensitivity set.
With seeds 0--2 the frozen \WebB leads the adapted \ChildB by \unsigned{\oneSidedItemWtChildBSeedsZeroToTwoSeenTwoSc} \ciOneSidedItemWtChildBSeedsZeroToTwoSeenTwoSc{} points on \Seen 2AFC and by
\unsigned{\oneSidedItemWtChildBSeedsZeroToTwoNewFourSc} \ciOneSidedItemWtChildBSeedsZeroToTwoNewFourSc{} on \NewSplit 4AFC; the other two versions and the seeds 0--1 values are in the table, and the two seed sets give nearly the same values.
The mean over children with a $t$-interval is lower on \Seen 2AFC (\oneSidedTIntChildBSeedsZeroToTwoSeenTwoSc{} \ciOneSidedTIntChildBSeedsZeroToTwoSeenTwoSc) and similar on \NewSplit 4AFC (\oneSidedTIntChildBSeedsZeroToTwoNewFourSc{} \ciOneSidedTIntChildBSeedsZeroToTwoNewFourSc);
for all test items the difference is above zero on all four versions with both estimators and both seed sets.
On the audit sample the point estimates are positive on all four versions with every subset and seed set shown, but several intervals include zero, in particular on \Seen 4AFC and the child-mean intervals on \Seen;
compare an audit-valid row with the all-audited row of the same sample, not with the rows of the full test set.
For the adapted encoder pretrained without the test data (seeds 0--1) the difference is of similar size and larger on every version than for the public \ChildB with the same seeds
(\Seen 2AFC: \unsigned{\oneSidedItemWtHoChildSeedsZeroOneSeenTwoSc} against \unsigned{\oneSidedItemWtChildBSeedsZeroOneSeenTwoSc} points; \NewSplit 4AFC: \unsigned{\oneSidedItemWtHoChildSeedsZeroOneNewFourSc} against \unsigned{\oneSidedItemWtChildBSeedsZeroOneNewFourSc}).
Only \ChildB is adapted in this comparison and \WebB stays frozen, so it does not measure how much of the gap freezing causes.
\input{supp/tables/a22_onesided}
\paragraph{Adapted \ChildB against the frozen \WebL of the protocol's named gap} (descriptive; not like-for-like, and not the comparison of main Sec.~6.2).
The protocol's named gap uses \WebL with the \stdreadout on all pairs (Table~\ref{tab:supp-ref}); no \WebL run with the \strongreadout is reported in this paper.
A comparison of the adapted \ChildB (LoRA, \strongreadout, 5 seeds) with this frozen \WebL (2 seeds) therefore also differs in readout, and the difference favours \ChildB:
for both ViT-B encoders, the \strongreadout alone raises frozen accuracy (Table~\ref{tab:supp-decomp}, step 3).
With this caveat, adapted \ChildB minus frozen \WebL (positive: the adapted child-trained encoder is ahead) is \gainEndToEndChildBOverWebLStdSeenTwoSc{} \ciGainEndToEndChildBOverWebLStdSeenTwoSc{} on \Seen
and \gainEndToEndChildBOverWebLStdNewFourSc{} \ciGainEndToEndChildBOverWebLStdNewFourSc{} on \NewSplit; both intervals include zero.
The comparison of main Sec.~6.2 uses \WebB and \ChildB with the \strongreadout on both sides (Table~\ref{tab:supp-onesided}).
\paragraph{Gap at three stages and difference in differences} (descriptive; Tables~\ref{tab:supp-gap} and~\ref{tab:supp-gapchild}).
The gap tables use seeds 0--1 on both sides in every row, because the frozen \stdreadout has two seeds; their last row is the difference in differences of the LoRA step on these seeds.
Gaps are \WebB minus \ChildB, but this last row is \ChildB minus \WebB. Let $a^{s}_{E}$ be the item-weighted accuracy (\%) of encoder $E$ (C: \ChildB, W: \WebB) in arm $s$ under the \strongreadout (frz: \frozenctl, adp: LoRA), and $\Delta_{E}$ its gain (main Eq.~3). If the four arms share seeds and trials,
\begin{equation}
\begin{aligned}
G^{s} &= a^{s}_{\mathrm{W}}-a^{s}_{\mathrm{C}},\\
\Delta_{\mathrm{C}}-\Delta_{\mathrm{W}} &= G^{\mathrm{frz}}-G^{\mathrm{adp}},\\
a^{\mathrm{frz}}_{\mathrm{W}}-a^{\mathrm{adp}}_{\mathrm{C}} &= G^{\mathrm{frz}}-\Delta_{\mathrm{C}} .
\end{aligned}
\label{eq:supp-gapid}
\end{equation}
By the second line, a negative difference in differences means that the gap grows with adaptation; the third line is the difference of Table~\ref{tab:supp-onesided}.
Both lines also hold for the child means of Eq.~\eqref{eq:supp-childwt}, and the second, with every accuracy replaced by its $L$, on the logit scale below; neither holds across rows with different seed sets.
Main Table~3 uses seeds 0--2 on both sides, which both encoders have for the \strongreadout (its rows ``both frozen'' and ``both adapted'' are the rows of the gap tables on seeds 0--2).
The difference in differences on seeds 0--2 is in Table~\ref{tab:supp-inf}; its item-weighted values differ slightly from the difference of the two rows of main Table~2, which use 5 and 3 seeds.
On \Seen 2AFC the difference in the LoRA gains depends on the method.
Item-weighted and on audit-valid trials, \ChildB gains more in points; over children the difference is not reliable; on all audited trials and on the logit scale its sign is reversed.
Because the methods disagree and adapted \WebB is near ceiling there, these data do not show which encoder gains more on \Seen 2AFC.

\input{supp/tables/gap_stages}
\input{supp/tables/gap_child}

\paragraph{The \WebB--\ChildB gap on a chance-corrected scale, with a trained word readout} (descriptive; Table~\ref{tab:supp-gaplogit}). Accuracy points near ceiling are not comparable across baselines,
so we also express every level on $L=\ln\frac{q}{1-q}$, with $q=(a-c)/(100-c)$ the chance-corrected proportion of accuracy $a$ at chance $c$ (clipped to $[0.005, 0.995]$;
no child reaches the clip). The primary estimator takes $L$ of the item-weighted accuracy with a child-cluster bootstrap that recomputes every derived difference;
all values in this paragraph use seeds 0--1 on both sides unless a seed set is named. A secondary estimator forms $L$ per child (children with at least 20 items: \nLogitChildMeanChildrenSeen{} on \Seen, \nLogitChildMeanChildrenNew{} on \NewSplit) with a $t$-interval.
On $L$ the \WebB--\ChildB gap has a lower bound above zero in all \nLogitGapCellsPub{} version-by-stage cells, and from the frozen \stdreadout to LoRA it changes by
\logitItemWtGapChangeStdToLoraPubSeedsZeroOneSeenTwoSc{} \ciLogitItemWtGapChangeStdToLoraPubSeedsZeroOneSeenTwoSc{} (\Seen 2AFC), \logitItemWtGapChangeStdToLoraPubSeedsZeroOneSeenFourSc{} \ciLogitItemWtGapChangeStdToLoraPubSeedsZeroOneSeenFourSc{} (\Seen 4AFC),
\logitItemWtGapChangeStdToLoraPubSeedsZeroOneNewFourSc{} \ciLogitItemWtGapChangeStdToLoraPubSeedsZeroOneNewFourSc{} (\NewSplit 4AFC) and \logitItemWtGapChangeStdToLoraPubSeedsZeroOneNewTwoSc{} \ciLogitItemWtGapChangeStdToLoraPubSeedsZeroOneNewTwoSc{} (\NewSplit 2AFC):
it narrows on no version. From the frozen \strongreadout to LoRA, the step that main Sec.~6.1 compares, it does not narrow either: the LoRA step of \ChildB minus that of \WebB is negative on every version (last row of Table~\ref{tab:supp-gaplogit}; the interval includes zero on \Seen 2AFC only).
The difference in differences of the LoRA step (\ChildB minus \WebB) is positive in none of the \nLogitDidRows{} rows on $L$, under either estimator
(four versions; both readouts; public \ChildB with seeds 0--1 and 0--2, \ChildBho with seeds 0--1).
Over children, the strong-readout values on $L$ are \logitChildMeanLoraDidStrongPubSeedsZeroToTwoSeenTwoSc{} \ciLogitChildMeanLoraDidStrongPubSeedsZeroToTwoSeenTwoSc{} (\Seen 2AFC),
\logitChildMeanLoraDidStrongPubSeedsZeroToTwoSeenFourSc{} \ciLogitChildMeanLoraDidStrongPubSeedsZeroToTwoSeenFourSc{} (\Seen 4AFC), \logitChildMeanLoraDidStrongPubSeedsZeroToTwoNewFourSc{} \ciLogitChildMeanLoraDidStrongPubSeedsZeroToTwoNewFourSc{} (\NewSplit 4AFC)
and \logitChildMeanLoraDidStrongPubSeedsZeroToTwoNewTwoSc{} \ciLogitChildMeanLoraDidStrongPubSeedsZeroToTwoNewTwoSc{} (\NewSplit 2AFC; seeds 0--2): the LoRA step is larger for \WebB than for \ChildB on this scale on new children,
and on \Seen the sign is the same but within noise.
The scale is a modelling choice; both scales are reported (points: Tables~\ref{tab:supp-gap} and~\ref{tab:supp-gapchild}).

\input{supp/tables/gap_logit}

\paragraph{Levels and child-mean intervals of the like-for-like comparison, and the prototype gaps} (gap analysis of main Sec.~6; descriptive; Table~\ref{tab:supp-levels}).
The table gives the accuracy of the four arms (\ChildB and \WebB, frozen and adapted; \strongreadout, seeds 0--2), the child-mean $t$-intervals of the like-for-like gaps of main Table~3,
and the class-mean prototype accuracies and \WebB minus \ChildB differences before adaptation (original encoders) and after it (LoRA encoders of the \strongreadout arm, seeds 0--1).
With class-mean prototypes the order of the encoders differs from that with a trained word readout, which is why the main text states the gap separately for trained word readouts (main Secs.~6.1--6.2) and for class-mean prototypes (main Sec.~6.3; S8).
\input{supp/tables/a22_levels}

\paragraph{Difference in differences on audited trials} (descriptive; \ChildB minus \WebB LoRA gain, seeds 0--2, 95\% child-bootstrap intervals).
On the audited \Seen 2AFC trials, the \strongreadout gives \didAuditAllStrongSeenTwoSc{} \ciDidAuditAllStrongSeenTwoSc{} on all audited trials,
\didAuditBothStrongSeenTwoSc{} \ciDidAuditBothStrongSeenTwoSc{} on trials valid in both passes (\nAuditAccBothTrialsSeenTwoSc{} trials, \nAuditAccBothChildrenSeenTwoSc{} children)
and \didAuditInvalidStrongSeenTwoSc{} \ciDidAuditInvalidStrongSeenTwoSc{} on invalid ones; on \NewSplit 4AFC, \didAuditAllStrongNewFourSc{} \ciDidAuditAllStrongNewFourSc,
\didAuditBothStrongNewFourSc{} \ciDidAuditBothStrongNewFourSc{} and \didAuditInvalidStrongNewFourSc{} \ciDidAuditInvalidStrongNewFourSc.
With the \stdreadout: \Seen 2AFC \didAuditAllStdSeenTwoSc{} \ciDidAuditAllStdSeenTwoSc, \didAuditBothStdSeenTwoSc{} \ciDidAuditBothStdSeenTwoSc{} and
\didAuditInvalidStdSeenTwoSc{} \ciDidAuditInvalidStdSeenTwoSc; \NewSplit 4AFC \didAuditAllStdNewFourSc{} \ciDidAuditAllStdNewFourSc,
\didAuditBothStdNewFourSc{} \ciDidAuditBothStdNewFourSc{} and \didAuditInvalidStdNewFourSc{} \ciDidAuditInvalidStdNewFourSc.
On \Seen, where adapted \WebB is near ceiling, the extra gain of \WebB lies on audit-invalid trials, which is compatible with agreement with the judges on flawed items.
\section{Representation probes}\label{supp:probes}
\begin{figure}[t]
  \centering
  \includegraphics[width=\columnwidth]{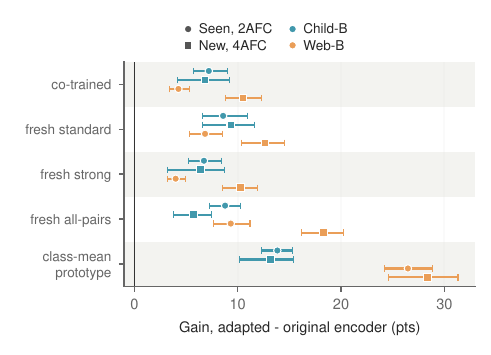}
  \caption{\textbf{Is the adaptation gain in the encoder?} Gain of the adapted encoder over the original encoder
  (LoRA under the \strongreadout, referential pairs, seeds 0--1), each read out by the co-trained readout, by freshly trained
  standard, strong or all-pairs readouts, or by class-mean prototypes (each category is the mean normalised feature of its
  selected training frames). Circles: \Seen (2AFC); squares: \NewSplit (4AFC); \ChildB and \WebB.
  2 seeds; bars are 95\% child-bootstrap intervals. Main paper, Sec.~5.3.}
  \label{fig:supp-fresh}
\end{figure}

For \ChildB (seeds 0--1, 2 seeds of each readout, 95\% intervals), fresh standard and all-pairs readouts trained on the frozen adapted encoder gain
\gainProbeFreshAllChildBNew{} to \gainProbeFreshStdChildBNew{} on \NewSplit, and fresh \strongreadout{}s gain \gainProbeFreshStrongChildBSeen{} \ciGainProbeFreshStrongChildBSeen{} on \Seen and \gainProbeFreshStrongChildBNew{} \ciGainProbeFreshStrongChildBNew{} on \NewSplit (the values of main Sec.~5.3; Fig.~\ref{fig:supp-fresh}).
The co-trained readout of the same seeds gains \gainProbeCoTrainedChildBSeen{} on \Seen and \gainProbeCoTrainedChildBNew{} on \NewSplit.
Table~\ref{tab:supp-proto} gives the absolute accuracies of the class-mean prototype probe (built from the judge-labelled training frames instead of a trained word readout) and of the Konkle nearest-neighbour probe.
With class-mean prototypes built from the training labels, \ChildB is not below \WebB in-domain before adaptation, while on Konkle \ChildB is far below \WebB;
adaptation raises the prototype accuracy of \WebB more than that of \ChildB (descriptive; paired differences in main Table~3, levels and child-mean intervals for all four versions in Table~\ref{tab:supp-levels}).
The order of the encoders with prototypes thus differs from that with a trained word readout (main Sec.~6.3); our experiments do not separate the possible reasons.

\begin{table}[t]
\centering\footnotesize\setlength{\tabcolsep}{3pt}
\begin{tabular}{@{}lccccc@{}}
\toprule
 & \multicolumn{2}{c}{\ChildB} & & \multicolumn{2}{c}{\WebB} \\
\cmidrule(lr){2-3}\cmidrule(lr){5-6}
Probe & orig. & adapted & & orig. & adapted \\
\midrule
\multicolumn{6}{@{}l}{\emph{Accuracy (\%)}} \\
Prototype, Seen 2AFC & \accProbeProtoOrigChildBSeen & \accProbeProtoTunedChildBSeen & & \accProbeProtoOrigWebBSeen & \accProbeProtoTunedWebBSeen \\
Prototype, New 4AFC & \accProbeProtoOrigChildBNew & \accProbeProtoTunedChildBNew & & \accProbeProtoOrigWebBNew & \accProbeProtoTunedWebBNew \\
1-NN, Konkle & \accProbeOneNNOrigChildBKonkle & \accProbeOneNNTunedChildBKonkle & & \accProbeOneNNOrigWebBKonkle & \accProbeOneNNTunedWebBKonkle \\
\midrule
\multicolumn{6}{@{}l}{\emph{Gain, adapted $-$ original (points)}} \\
Prototype, Seen & \multicolumn{2}{c}{\gainProbeProtoChildBSeen{} \ciGainProbeProtoChildBSeen} & & \multicolumn{2}{c}{\gainProbeProtoWebBSeen{} \ciGainProbeProtoWebBSeen} \\
Prototype, New & \multicolumn{2}{c}{\gainProbeProtoChildBNew{} \ciGainProbeProtoChildBNew} & & \multicolumn{2}{c}{\gainProbeProtoWebBNew{} \ciGainProbeProtoWebBNew} \\
1-NN, Konkle & \multicolumn{2}{c}{\gainProbeOneNNChildBKonkle{} \ciGainProbeOneNNChildBKonkle} & & \multicolumn{2}{c}{\gainProbeOneNNWebBKonkle{} \ciGainProbeOneNNWebBKonkle} \\
\bottomrule
\end{tabular}
\caption{\textbf{Class-mean prototype and nearest-neighbour probes} (accuracy \%, gains in points; original encoders: one evaluation, no seed; adapted = LoRA under the \strongreadout, referential pairs, seeds 0--1). Seen = \Seen, New = \NewSplit.
Prototype: each category is the mean normalised feature of its selected training frames. Nearest neighbour (1-NN): leave-one-out on the Konkle test images;
its interval is a bootstrap over the 60 categories. The comparison of original encoders in this table has no test; paired differences are in main Table~3, and paired tests against \ChildBho follow.}
\label{tab:supp-proto}
\end{table}

\paragraph{Prototypes of the encoder pretrained without the test data} (descriptive; original features, no LoRA; Table~\ref{tab:supp-protoho}).
Class-mean prototypes of \ChildBho are below those of the public \ChildB on \Seen (paired differences \diffProtoHoMinusPubChildSeenTwoSc{} \ciDiffProtoHoMinusPubChildSeenTwoSc{} on 2AFC and \diffProtoHoMinusPubChildSeenFourSc{} \ciDiffProtoHoMinusPubChildSeenFourSc{} on 4AFC) and level on \NewSplit, above \WebB on \Seen and level with it on \NewSplit;
on Konkle all child-trained encoders are far below \WebB. The lead on \Seen therefore remains when the evaluation videos are left out of pretraining (main Sec.~6.3).
Two caveats apply: \ChildBho still saw other videos of the \Seen children, and on \NewSplit, whose children it never saw, it is level with \WebB and not ahead. Exposure to a child's home therefore remains a possible reading of the lead.
LoRA-adapted versions of \ChildBho were not probed.

\begin{table*}[t]
\centering\footnotesize\setlength{\tabcolsep}{3.5pt}
\begin{tabular}{@{}lcccc@{}}
\toprule
 & \Seen 2AFC & \Seen 4AFC & \NewSplit 4AFC & \NewSplit 2AFC \\
\midrule
\ChildBho & \protoAccHoSeenTwoSc{} \ciProtoAccHoSeenTwoSc & \protoAccHoSeenFourSc{} \ciProtoAccHoSeenFourSc & \protoAccHoNewFourSc{} \ciProtoAccHoNewFourSc & \protoAccHoNewTwoSc{} \ciProtoAccHoNewTwoSc \\
public \ChildB & \protoAccPubChildSeenTwoSc{} \ciProtoAccPubChildSeenTwoSc & \protoAccPubChildSeenFourSc{} \ciProtoAccPubChildSeenFourSc & \protoAccPubChildNewFourSc{} \ciProtoAccPubChildNewFourSc & \protoAccPubChildNewTwoSc{} \ciProtoAccPubChildNewTwoSc \\
\WebB & \protoAccPubWebSeenTwoSc{} \ciProtoAccPubWebSeenTwoSc & \protoAccPubWebSeenFourSc{} \ciProtoAccPubWebSeenFourSc & \protoAccPubWebNewFourSc{} \ciProtoAccPubWebNewFourSc & \protoAccPubWebNewTwoSc{} \ciProtoAccPubWebNewTwoSc \\
\midrule
\WebB $-$ \ChildBho (paired) & \diffProtoWebMinusHoSeenTwoSc{} \ciDiffProtoWebMinusHoSeenTwoSc & \diffProtoWebMinusHoSeenFourSc{} \ciDiffProtoWebMinusHoSeenFourSc & \diffProtoWebMinusHoNewFourSc{} \ciDiffProtoWebMinusHoNewFourSc & \diffProtoWebMinusHoNewTwoSc{} \ciDiffProtoWebMinusHoNewTwoSc \\
\ChildBho $-$ public \ChildB (paired) & \diffProtoHoMinusPubChildSeenTwoSc{} \ciDiffProtoHoMinusPubChildSeenTwoSc & \diffProtoHoMinusPubChildSeenFourSc{} \ciDiffProtoHoMinusPubChildSeenFourSc & \diffProtoHoMinusPubChildNewFourSc{} \ciDiffProtoHoMinusPubChildNewFourSc & \diffProtoHoMinusPubChildNewTwoSc{} \ciDiffProtoHoMinusPubChildNewTwoSc \\
\midrule
Konkle nearest neighbour & \multicolumn{4}{c}{\ChildBho{} \accKonkleOneNNHo, public \ChildB{} \accKonkleOneNNPubChild, \WebB{} \accKonkleOneNNPubWeb} \\
\bottomrule
\end{tabular}
\caption{\textbf{Class-mean prototypes of original encoders} (accuracy \% and paired differences in points; prototypes from the referential training frames;
95\% child-bootstrap intervals; descriptive).}
\label{tab:supp-protoho}
\end{table*}

\paragraph{Konkle probes and zero-shot models.}
The nearest-neighbour probe classifies each Konkle test image by the category of its most similar other test image (cosine similarity of mean patch
features; 60-way, chance $1/60$). Zero-shot CLIP ViT-L/14 (prompt ``a photo of a \{word\}.'') scores \accKonkleZsClip\% \ciAccKonkleZsClip{} on the Konkle 4AFC test (chance 25\%),
so Konkle separates readouts trained on child utterances, not strong zero-shot models. SigLIP~2 and PE-Core were not scored on Konkle;
their \SameHome scores are in S10.
\section{Readout-side remedies}\label{supp:readout}
\paragraph{The protocol's pass criterion.}
The protocol fixed, before any result, when a remedy on the readout side of a frozen encoder would count as a frozen-encoder route to the referential signal,
\ie as a way to recover the gain of adaptation without changing the encoder:
its gain on \Seen over the frozen \stdreadout must reach \thrLeverSeen{} points (main Sec.~7),
with the lower bound of a \ciLevelLever\% child-bootstrap interval above zero and a positive gain in each seed.
The protocol registers four such remedies (same-home negatives, per-home centring, whitening, object crops) and the ridge map to \WebB features as a ceiling; the ridge map cannot count as a route, because it uses a web-trained encoder.
Table~\ref{tab:supp-readout} tests all five on frozen \ChildB against the \stdreadout on the referential pairs (main Sec.~7); \WebB is shown for comparison.
No remedy meets the criterion: all four point estimates on \Seen for \ChildB are negative, and each lies below that of the ridge-map ceiling (\gainDiagLinearMapChildBSeen{} \ciGainDiagLinearMapChildBSeen).
Because every point estimate is negative, this verdict does not depend on the interval level; the table prints 95\% intervals, and the criterion uses \ciLevelLever\%.
The remedies are compared with the frozen \stdreadout. A change of the readout itself can exceed the threshold: on \Seen the frozen \strongreadout is \decompThreeStrongChildBSeenTwoSc{} \ciDecompThreeStrongChildBSeenTwoSc{} points above the frozen \stdreadout on the referential pairs (5 seeds, 95\%; \decompThreeCellsChildBSeenTwoSc{} \ciDecompThreeCellsChildBSeenTwoSc{} on seeds 0--1; Table~\ref{tab:supp-decomp}).
The \strongreadout is not one of the four registered remedies; amendment 6 made it the \frozenctl of the main test (S1), and LoRA gains a further \gainTwoJudgeStrongSeen{} points over it on \Seen (main Table~2). This is why the main text measures the cost of freezing against the \strongreadout (main Sec.~5.1).
\paragraph{The registered reading.}
The protocol read this step in two ways: a remedy that meets the criterion is a frozen-encoder route to the referential signal; if all four remedies stay within a narrow band around zero on \Seen, the difference between the encoders lies in the encoder content.
No remedy meets the criterion, and the second reading does not hold either: object crops change \Seen accuracy by \gainDiagObjectCropsChildBSeen{} \ciGainDiagObjectCropsChildBSeen{} points, outside that band, and the interval excludes zero (the interval of whitening, \gainDiagWhiteningChildBSeen{} \ciGainDiagWhiteningChildBSeen, also excludes zero).
We report every row of the table and draw no conclusion beyond ``no remedy passes''.
\paragraph{The remedies.}
Same-home negatives (each batch holds one child's pairs) and per-home centring (subtracting each child's mean feature) target the home shortcut;
their intervals reach or include zero, as expected on a test whose same-child foils already remove it.
Whitening lowers accuracy on both axes.
Object crops (OWLv2~\cite{minderer2023scaling} boxes of the referent) trade in-domain accuracy for the external test of isolated objects.
The ridge map from \ChildB to \WebB features, registered as a ceiling, recovers almost none of the difference between the encoders with a trained word readout.
Two further probes are not interpretable: a supervised head-noun probe is under-trained, and a probe pooling features inside detector boxes
is confounded, because the detector finds a box mostly when the object is present.

\input{supp/tables/remedies}
\section{Zero-shot reference models}\label{supp:toplines}
Table~\ref{tab:supp-zs} lists three zero-shot reference models, which the main text does not print, beside the frozen encoders of Table~\ref{tab:supp-ref}:
CLIP ViT-L/14, PE-Core-L~\cite{bolya2025perception} and SigLIP~2~\cite{tschannen2025siglip}, each scored on the same \SameHome trials by image--text similarity, without any training on our data.
They are reference points for the item and foil construction (S4, S5).
Because no readout is trained on them and they have no adapted counterpart, they are not arms of the paired test and do not measure the cost of freezing.
CLIP is furthest from ceiling; PE-Core-L and SigLIP~2 are nearer ceiling, where an inflation has little room to show (S5).
On Konkle, zero-shot CLIP is at ceiling and SigLIP~2 and PE-Core were not scored (S8).
\input{supp/tables/zeroshot}
\section{Encoder pretrained without the test data}\label{supp:heldoutenc}
This section documents \ChildBho, the re-pretrained encoder of main Sec.~5.3: its frame pool, the acceptance criterion, the frozen comparisons with the public \ChildB, the LoRA gains per seed and both identifier-prefix groups.
\paragraph{Frame pool and recipe.}
\ChildBho is a DINOv3~\cite{simeoni2025dinov3} ViT-B/16 trained with the recipe of the public \ChildB on \nVideosHoPool{} videos of \nChildrenHoPool{} children
(\nHoursHoPool{} hours, \nFramesHoPool{} frames at one frame per second, \pctHoPoolOfPublic\% of the public frames).
The pool is the release without the held-out videos, copies of them, the videos of the new children, duplicates and videos too short for one frame;
the exclusion was verified on the final list. Recorded deviations: when the run moved between machines, the global batch layout changed for part of
the run (by one image, with the learning rate rescaled); every resume re-seeded the data sampler, so the data order differs after each resume.
\paragraph{Acceptance.} Fixed in advance: the frozen \stdreadout's Konkle accuracy of \ChildBho must not fall more than a set margin below the public encoder's.
It is \accKonkleHoStd\% (seeds 0 / 1: \accKonkleHoStdSeedZero{} / \accKonkleHoStdSeedOne) against \accKonkleHoPublicMeasured\% measured for the public encoder
(registered reference \accKonkleRegisteredRef\%; acceptance line \accLineHoAccept\%, stop line \accLineHoStop\%): accepted.
On the two \SameHome versions of Table~\ref{tab:supp-ho}, every interval of the differences public \ChildB minus \ChildBho with frozen trained readouts (its last three rows) includes zero: with trained frozen readouts the public encoder is not detectably better.
The two encoders differ in pool size as well as in exposure to the test data.

\begin{table*}[t]
\centering\footnotesize\setlength{\tabcolsep}{3.5pt}
\begin{tabular}{@{}lccc@{}}
\toprule
\ChildBho (2 seeds) & \Seen 2AFC & \NewSplit 4AFC & Konkle \\
\midrule
frozen, \stdreadout, all pairs & \accHoFrozenStdSeenTwoSc & \accHoFrozenStdNewFourSc & \accHoFrozenStdKonkle \\
frozen, \stdreadout, referential pairs (LoRA control) & \accHoFrozenStdSelectedSeenTwoSc & \accHoFrozenStdSelectedNewFourSc & \accHoFrozenStdSelectedKonkle \\
frozen, \strongreadout & \accHoFrozenStrongSeenTwoSc & \accHoFrozenStrongNewFourSc & \accHoFrozenStrongKonkle \\
LoRA, \stdreadout & \accHoLoraStdSeenTwoSc & \accHoLoraStdNewFourSc & \accHoLoraStdKonkle \\
LoRA, \strongreadout & \accHoLoraStrongSeenTwoSc & \accHoLoraStrongNewFourSc & \accHoLoraStrongKonkle \\
\midrule
LoRA gain, \stdreadout [97.5\%] & \gainHoStdSeenTwoSc{} \ciGainHoStdSeenTwoSc & \gainHoStdNewFourSc{} \ciGainHoStdNewFourSc & \gainHoStdKonkle \\
LoRA gain, \strongreadout [97.5\%] & \gainHoStrongSeenTwoSc{} \ciGainHoStrongSeenTwoSc & \gainHoStrongNewFourSc{} \ciGainHoStrongNewFourSc & \gainHoStrongKonkle \\
\quad per seed (0 / 1), \stdreadout & \gainHoStdSeenTwoScSeedZero{} / \gainHoStdSeenTwoScSeedOne & \gainHoStdNewFourScSeedZero{} / \gainHoStdNewFourScSeedOne & \\
\quad per seed (0 / 1), \strongreadout & \gainHoStrongSeenTwoScSeedZero{} / \gainHoStrongSeenTwoScSeedOne & \gainHoStrongNewFourScSeedZero{} / \gainHoStrongNewFourScSeedOne & \\
public $-$ \ChildBho, frozen \stdreadout, all pairs [95\%] & \diffPubHoFrozenStdSeenTwoSc{} \ciDiffPubHoFrozenStdSeenTwoSc & \diffPubHoFrozenStdNewFourSc{} \ciDiffPubHoFrozenStdNewFourSc & \diffPubHoFrozenStdKonkle \\
public $-$ \ChildBho, frozen \stdreadout, referential pairs & \diffPubHoFrozenStdSelectedSeenTwoSc{} \ciDiffPubHoFrozenStdSelectedSeenTwoSc & \diffPubHoFrozenStdSelectedNewFourSc{} \ciDiffPubHoFrozenStdSelectedNewFourSc & \diffPubHoFrozenStdSelectedKonkle \\
public $-$ \ChildBho, frozen \strongreadout & \diffPubHoFrozenStrongSeenTwoSc{} \ciDiffPubHoFrozenStrongSeenTwoSc & \diffPubHoFrozenStrongNewFourSc{} \ciDiffPubHoFrozenStrongNewFourSc & \diffPubHoFrozenStrongKonkle \\
\bottomrule
\end{tabular}
\caption{\textbf{Encoder pretrained without the test data} (registered rows; accuracy \% and differences in points; LoRA gains over the frozen control;
child-bootstrap intervals; Konkle without interval). Two-seed rule: every LoRA gain is positive in each seed.}
\label{tab:supp-ho}
\end{table*}

\paragraph{Scope checks} (descriptive, Table~\ref{tab:supp-hoscope}). Seeds 0--1 for both encoders, so the public values differ from the 5-seed values of the main text.
With five seeds, \nChildPosStrongNewFourSc{} of \nChildrenNew{} new children improve under the public encoder (main Sec.~5.4); the five-seed group gains of main Sec.~5.4 are in S13.
As a mean over children, the public encoder gains \infTIntGroupStrongChildBSharedNewFourSc{} \ciInfTIntGroupStrongChildBSharedNewFourSc{} and \infTIntGroupStrongChildBNoSharedNewFourSc{} \ciInfTIntGroupStrongChildBNoSharedNewFourSc{} (5 seeds), and \ChildBho gains \scopeTIntHoStrongGroupSharedNewFourSc{} \ciScopeTIntHoStrongGroupSharedNewFourSc{} and \scopeTIntHoStrongGroupNoSharedNewFourSc{} \ciScopeTIntHoStrongGroupNoSharedNewFourSc{} (2 seeds).
In the other-prefix group the point estimate of the public encoder's gain is below that of \ChildBho on the same seeds (\scopeItemWtDiffPubHoStrongGroupNoSharedNewFourSc{} \ciScopeItemWtDiffPubHoStrongGroupNoSharedNewFourSc{} item-weighted, \scopeTIntDiffPubHoStrongGroupNoSharedNewFourSc{} \ciScopeTIntDiffPubHoStrongGroupNoSharedNewFourSc{} as a mean over children):
the item-weighted bootstrap interval excludes zero, but the $t$-interval over children and the exact sign-flip test over the \nNewNoShared{} children do not ($p=\scopeSignFlipPDiffPubHoStrongGroupNoSharedNewFourSc$).
With \nNewNoShared{} children we leave this difference unresolved, and we do not use \ChildBho to estimate the gain of the public encoder in that group.

\begin{table*}[t]
\centering\scriptsize\setlength{\tabcolsep}{3pt}
\begin{tabular}{@{}lcc@{}}
\toprule
Quantity (\strongreadout unless stated; points) & \ChildBho & public \ChildB, seeds 0--1 \\
\midrule
LoRA gain, \NewSplit, mean over children [$t$-interval] & \scopeTIntHoStrongNewFourSc{} \ciScopeTIntHoStrongNewFourSc & \scopeTIntPubTwoSeedsStrongNewFourSc{} \ciScopeTIntPubTwoSeedsStrongNewFourSc \\
\quad children with a positive gain (of \nChildrenNew) & \nScopeChildPosHoStrongNewFourSc & \nScopeChildPosPubTwoSeedsStrongNewFourSc \\
LoRA gain, \NewSplit, mean over children, \stdreadout & \scopeTIntHoStdNewFourSc{} \ciScopeTIntHoStdNewFourSc & \scopeTIntPubTwoSeedsStdNewFourSc{} \ciScopeTIntPubTwoSeedsStdNewFourSc \\
Shared-prefix group (child mean, $t$-interval) & \scopeTIntHoStrongGroupSharedNewFourSc{} \ciScopeTIntHoStrongGroupSharedNewFourSc & \scopeTIntPubTwoSeedsStrongGroupSharedNewFourSc{} \ciScopeTIntPubTwoSeedsStrongGroupSharedNewFourSc \\
Other group (child mean, $t$-interval) & \scopeTIntHoStrongGroupNoSharedNewFourSc{} \ciScopeTIntHoStrongGroupNoSharedNewFourSc & \scopeTIntPubTwoSeedsStrongGroupNoSharedNewFourSc{} \ciScopeTIntPubTwoSeedsStrongGroupNoSharedNewFourSc \\
Shared-prefix group (item-weighted) & \scopeItemWtHoStrongGroupSharedNewFourSc{} \ciScopeItemWtHoStrongGroupSharedNewFourSc & \scopeItemWtPubTwoSeedsStrongGroupSharedNewFourSc{} \ciScopeItemWtPubTwoSeedsStrongGroupSharedNewFourSc \\
Other group (item-weighted) & \scopeItemWtHoStrongGroupNoSharedNewFourSc{} \ciScopeItemWtHoStrongGroupNoSharedNewFourSc & \scopeItemWtPubTwoSeedsStrongGroupNoSharedNewFourSc{} \ciScopeItemWtPubTwoSeedsStrongGroupNoSharedNewFourSc \\
Difference [permutation $p$] & \scopeItemWtHoStrongGroupDeltaNewFourSc{} \ciScopeItemWtHoStrongGroupDeltaNewFourSc{} [$p=\scopePermPHoStrongGroupDeltaNewFourSc$] & \scopeItemWtPubTwoSeedsStrongGroupDeltaNewFourSc{} \ciScopeItemWtPubTwoSeedsStrongGroupDeltaNewFourSc{} [$p=\scopePermPPubTwoSeedsStrongGroupDeltaNewFourSc$] \\
Public minus \ChildBho, shared-prefix group (item-weighted [95\%]; sign-flip $p$) & \multicolumn{2}{c}{\scopeItemWtDiffPubHoStrongGroupSharedNewFourSc{} \ciScopeItemWtDiffPubHoStrongGroupSharedNewFourSc; $p=\scopeSignFlipPDiffPubHoStrongGroupSharedNewFourSc$} \\
Public minus \ChildBho, other group (item-weighted [95\%]; sign-flip $p$) & \multicolumn{2}{c}{\scopeItemWtDiffPubHoStrongGroupNoSharedNewFourSc{} \ciScopeItemWtDiffPubHoStrongGroupNoSharedNewFourSc; $p=\scopeSignFlipPDiffPubHoStrongGroupNoSharedNewFourSc$} \\
\Seen 2AFC: seen minus unseen category & \scopeItemWtHoStrongSplitCatKnownMinusNovelSeenTwoSc{} \ciScopeItemWtHoStrongSplitCatKnownMinusNovelSeenTwoSc & \scopeItemWtPubTwoSeedsStrongSplitCatKnownMinusNovelSeenTwoSc{} \ciScopeItemWtPubTwoSeedsStrongSplitCatKnownMinusNovelSeenTwoSc \\
\Seen 2AFC: seen minus unseen head noun & \scopeItemWtHoStrongSplitHeadKnownMinusNovelSeenTwoSc{} \ciScopeItemWtHoStrongSplitHeadKnownMinusNovelSeenTwoSc & \scopeItemWtPubTwoSeedsStrongSplitHeadKnownMinusNovelSeenTwoSc{} \ciScopeItemWtPubTwoSeedsStrongSplitHeadKnownMinusNovelSeenTwoSc \\
Cumulative change, frozen \stdreadout (all pairs) to LoRA, \NewSplit & \scopeCumulativeHoNewFourSc{} \ciScopeCumulativeHoNewFourSc & \scopeCumulativePubTwoSeedsNewFourSc{} \ciScopeCumulativePubTwoSeedsNewFourSc \\
\WebB minus child gap, \NewSplit: frozen \stdreadout / frozen strong / LoRA & \scopeGapStdHoNewFourSc{} / \scopeGapStrongHoNewFourSc{} / \scopeGapLoraStrongHoNewFourSc & \scopeGapStdPubTwoSeedsNewFourSc{} / \scopeGapStrongPubTwoSeedsNewFourSc{} / \scopeGapLoraStrongPubTwoSeedsNewFourSc \\
Konkle LoRA gain (category bootstrap) & \scopeKonkleGainHoStrong{} \ciScopeKonkleGainHoStrong & \scopeKonkleGainPubTwoSeedsStrong{} \ciScopeKonkleGainPubTwoSeedsStrong \\
\bottomrule
\end{tabular}
\caption{\textbf{Scope checks on the encoder pretrained without the test data} (descriptive; 4AFC on \NewSplit; 95\% child-bootstrap intervals unless stated;
class-mean prototypes of its original features: S8). Public minus \ChildBho: difference of the LoRA gains of the two encoders (positive: the public encoder gains more); $p$: exact sign-flip test over the children of the group.}
\label{tab:supp-hoscope}
\end{table*}

\section{Referential loss inside self-supervised pretraining}\label{supp:refssl}
This section documents the pretraining experiment of main Sec.~7 in full: design, gates, accuracies (Table~\ref{tab:supp-sslacc}), registered and descriptive differences (Table~\ref{tab:supp-ssl}) and the pre-specified LoRA comparison after pretraining.
\paragraph{Design (amendment 7, fixed before any encoder was scored).}
All encoders are DINOv3 ViT-S/16 trained on the frame pool of S11, so both axes are held out at every stage. One trunk was trained with the unmodified DINOv3 recipe (\emph{stock}) to the
midpoint of the schedule. From its checkpoint, training forks into continuations with two seeds (\emph{fork seeds} 0 and 1), and each fork seed continues twice with identical data order, batch layout and schedules: stock, and stock
plus a referential loss. The referential loss is a symmetric InfoNCE loss between the mean of the student's patch tokens (linear projection,
LayerNorm) and a bag-of-words text tower trained from scratch (no pretrained language model), computed on an extra batch of referential pairs in
each iteration and added to the stock loss with a fixed weight; a gradient gate lets the new tower learn alone before the image features receive
its gradient. Two weights were run with fork seed 0; the one with the higher dev gain on \Seen was kept for both fork seeds (both were below stock on dev);
the other is a sensitivity row (Table~\ref{tab:supp-sslacc}). The evaluated encoder is the teacher at the end of training; no checkpoint selection.
Every encoder gets its own frozen readouts, trained with the registered recipes (2 head seeds); the pre-specified LoRA route adapts an encoder with LoRA in the registered
\stdreadout configuration and then trains fresh \strongreadout{}s.
\paragraph{Gates.} Stock validity: frozen Konkle (\stdreadout) of the stock arm \accKonkleSslStockGate\% against \accKonkleSslPublicGate\% for the public ViT-S
(\labelSslStockGate). The pipeline-parity gate on re-extracted features also passed.
\input{supp/tables/ssl_acc}

\begin{table*}[t]
\centering\footnotesize\setlength{\tabcolsep}{3.5pt}
\begin{tabular}{@{}lccc@{}}
\toprule
Difference (points; fork seeds 0--1 unless stated) & \Seen 2AFC & \NewSplit 4AFC & Konkle \\
\midrule
referential $-$ stock, frozen \strongreadout [97.5\%] & \diffSslDOneStrongSeenTwoSc{} \ciDiffSslDOneStrongSeenTwoSc & \diffSslDOneStrongNewFourSc{} \ciDiffSslDOneStrongNewFourSc & \diffSslDOneStrongKonkle \\
\quad per fork seed (0 / 1) & \diffSslDOneStrongSeenTwoScSeedZero{} / \diffSslDOneStrongSeenTwoScSeedOne & \diffSslDOneStrongNewFourScSeedZero{} / \diffSslDOneStrongNewFourScSeedOne & \diffSslDOneStrongKonkleSeedZero{} / \diffSslDOneStrongKonkleSeedOne \\
referential $-$ stock, frozen \stdreadout, referential pairs & \diffSslDOneStdSelectedSeenTwoSc{} \ciDiffSslDOneStdSelectedSeenTwoSc & \diffSslDOneStdSelectedNewFourSc{} \ciDiffSslDOneStdSelectedNewFourSc & \diffSslDOneStdSelectedKonkle \\
referential $-$ stock, frozen \stdreadout, all pairs & \diffSslDOneStdSeenTwoSc{} \ciDiffSslDOneStdSeenTwoSc & \diffSslDOneStdNewFourSc{} \ciDiffSslDOneStdNewFourSc & \diffSslDOneStdKonkle \\
referential $-$ stock, class-mean prototype / nearest neighbour & \diffSslProtoSeenTwoSc{} \ciDiffSslProtoSeenTwoSc & \diffSslProtoNewFourSc{} \ciDiffSslProtoNewFourSc & \diffSslOneNNKonkle \\
referential (frozen) $-$ stock adapted with LoRA [99\%] & \diffSslDTwoStrongSeenTwoSc{} \ciDiffSslDTwoStrongSeenTwoSc & \diffSslDTwoStrongNewFourSc{} \ciDiffSslDTwoStrongNewFourSc & \\
referential adapted $-$ stock adapted [99\%] & \diffSslDThreeStrongSeenTwoSc{} \ciDiffSslDThreeStrongSeenTwoSc & \diffSslDThreeStrongNewFourSc{} \ciDiffSslDThreeStrongNewFourSc & \\
referential (frozen) $-$ stock with LoRA under the \strongreadout [95\%] & \diffSslDTwoVsLoraArmStrongSeenTwoSc{} \ciDiffSslDTwoVsLoraArmStrongSeenTwoSc & \diffSslDTwoVsLoraArmStrongNewFourSc{} \ciDiffSslDTwoVsLoraArmStrongNewFourSc & \\
larger weight $-$ stock, fork seed 0 (sensitivity) & \diffSslSensLargeStrongSeenTwoSc{} \ciDiffSslSensLargeStrongSeenTwoSc & \diffSslSensLargeStrongNewFourSc{} \ciDiffSslSensLargeStrongNewFourSc & \diffSslSensLargeStrongKonkle \\
\midrule
stock $-$ public ViT-S, frozen \strongreadout (exposure and pool size) & \diffSslStockPublicStrongSeenTwoSc{} \ciDiffSslStockPublicStrongSeenTwoSc & \diffSslStockPublicStrongNewFourSc{} \ciDiffSslStockPublicStrongNewFourSc & \\
web ViT-S $-$ stock, frozen \strongreadout & \gapSslWebStockStrongSeenTwoSc{} \ciGapSslWebStockStrongSeenTwoSc & \gapSslWebStockStrongNewFourSc{} \ciGapSslWebStockStrongNewFourSc & \\
\bottomrule
\end{tabular}
\caption{\textbf{Referential loss inside pretraining: registered differences} (ViT-S; child-bootstrap intervals at the level given; Konkle point estimates).
Accuracies are in Table~\ref{tab:supp-sslacc}; the sensitivity row is paired with stock fork seed 0, whereas Table~\ref{tab:supp-sslacc} lists the stock mean of both fork seeds.}
\label{tab:supp-ssl}
\end{table*}

\paragraph{Readings} (fixed before any encoder was scored; checked in this order, exactly one holds).
\emph{Invalid}: a validity gate stops the test. \emph{Harmful}: the referential fork is below stock by at least the minimum effect (\thrMinSeen{} points on \Seen, \thrMinNew{} on \NewSplit) with an interval
entirely below zero on either axis, or loses more than 5 points on Konkle. \emph{Null}: the minimum effect is passed on neither axis.
\emph{Partial}: a smaller or in-domain-only effect. \emph{Gain}: the adaptation thresholds are passed on both axes with Konkle not lower by more than the tolerance,
and fork seed 1 alone reaches the minimum effect, then split by comparison with LoRA adaptation after pretraining. The registered reading is \emph{harmful}.
\paragraph{Post hoc observations} (training logs, added after the registered reading).
The patch-level self-distillation loss of the referential forks stayed above that of stock in the second half of training, and the referential pairs were fitted
almost perfectly within batches; the LoRA route then started from a much higher training accuracy on the referential forks than on stock.
\paragraph{Other readouts and the larger weight} (descriptive).
With the \stdreadout on all pairs the referential forks differ from stock by \diffSslDOneStdSeenTwoSc{} on \Seen and \diffSslDOneStdNewFourSc{} on \NewSplit, smaller losses than with the \strongreadout.
With class-mean prototypes the difference is \diffSslProtoSeenTwoSc{} \ciDiffSslProtoSeenTwoSc{} on \Seen (no loss) and \diffSslProtoNewFourSc{} \ciDiffSslProtoNewFourSc{} on \NewSplit.
The larger loss weight, run for fork seed 0 only, lowers accuracy further (\diffSslSensLargeStrongSeenTwoSc{} on \Seen, paired with stock fork seed 0).
The referential forks also differ from stock adapted afterwards (LoRA after pretraining, then a fresh \strongreadout) by \diffSslDTwoStrongSeenTwoSc{} on \Seen and \diffSslDTwoStrongNewFourSc{} on \NewSplit (99\%, pre-specified; Table~\ref{tab:supp-ssl}).
\paragraph{Scope.}
One pre-specified ViT-S design and two fork seeds. With trained readouts the registered reading is \emph{harmful}; the cause is not identified.
Our choice to adapt after pretraining does not rest on this result, and because only one design was tested, the result does not bear on other designs of a referential loss inside pretraining.

\section{Breakdowns}\label{supp:breakdowns}
\begin{figure*}[t]
  \centering
  \includegraphics[width=\linewidth]{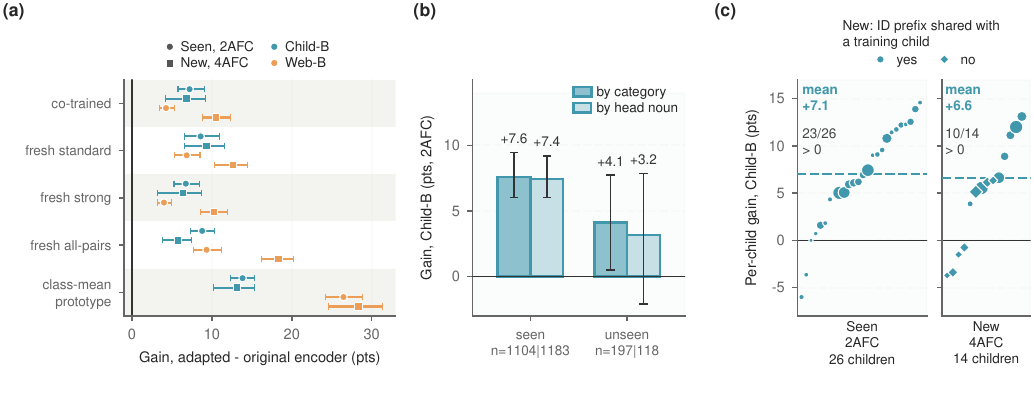}
  \caption{\textbf{Where the adaptation gain lands} (LoRA under the \strongreadout, referential pairs; descriptive).
  (a) Gain of the adapted encoder over the original encoder, each read out by the co-trained readout, by freshly
  trained readouts, or by class-mean prototypes (2 seeds; main Sec.~5.3 and Fig.~\ref{fig:supp-fresh}).
  (b) Gain of \ChildB on \Seen (2AFC) for items whose category does or does not occur in the same child's referential training pairs,
  by category (\nSplitCatKnown{} / \nSplitCatNovel{} items) or by head noun (\nSplitHeadKnown{} / \nSplitHeadNovel{}) (5 seeds).
  (c) Gain per child (5 seeds; descriptive) on each axis's primary version, the data of main Fig.~4b; dot area grows with the number of items, the dashed line is the item-weighted mean.
  On \NewSplit, circles are children whose identifier prefix is shared with a training child and diamonds are the others.
  Intervals are 95\% child-bootstrap intervals.}
  \label{fig:supp-gain}
\end{figure*}

\paragraph{Pooled-foil inflation after adaptation} (\ChildB, \Seen 4AFC, 5 seeds, descriptive).
Adaptation changes the inflation by \inflChgStdChildBSeenFour{} \ciInflChgStdChildBSeenFour{} points with the \stdreadout
and \inflChgStrongChildBSeenFour{} \ciInflChgStrongChildBSeenFour{} with the \strongreadout (from \inflCtlStrongChildBSeenFour{} \ciInflCtlStrongChildBSeenFour{} for its frozen control to \inflArmStrongChildBSeenFour{} \ciInflArmStrongChildBSeenFour{} after LoRA, the values of main Sec.~4.1;
the frozen \stdreadout of main Fig.~3b, 2 seeds, gives \poolDiffChildBSeenFour);
it does not grow, and with the \stdreadout pooled foils would have understated the gain.
\paragraph{Categories that the child's referential pairs do and do not contain} (descriptive; \ChildB, \strongreadout, 5 seeds).
On \Seen 2AFC the LoRA gain is \gainSplitCatKnownTwoSc{} \ciGainSplitCatKnownTwoSc{} on the \nSplitCatKnown{} items whose category occurs in the same child's referential training pairs
and \gainSplitCatNovelTwoSc{} \ciGainSplitCatNovelTwoSc{} on the other \nSplitCatNovel{}; the difference is \gainSplitCatDiffTwoSc{} \ciGainSplitCatDiffTwoSc{}.
Fig.~\ref{fig:supp-gain}b shows the category and head-noun splits on \Seen 2AFC.
On the secondary \Seen 4AFC version, the head-noun difference (seen minus unseen) is \gainSplitHeadDiffFourSc{} \ciGainSplitHeadDiffFourSc.
\paragraph{New children with and without a shared identifier prefix} (descriptive).
The groups are defined by the identifier prefix of the new children, not by household, which is unknown to us (post hoc split; main Sec.~5.4).
The shared prefix is only a possible sign of a shared household: the nearest-neighbour screen of S2 rarely matched a new child to a same-prefix training child, and children with a shared prefix have more recorded hours (\hoursPerChildPfxShared{} vs \hoursPerChildPfxNoShared{} hours per child), so the split also separates children by amount of data.
Under the \strongreadout the groups gain \gainPfxStrongChildBSharedNewFourSc{} \ciGainPfxStrongChildBSharedNewFourSc{} and \gainPfxStrongChildBNoSharedNewFourSc{} \ciGainPfxStrongChildBNoSharedNewFourSc{}
(item-weighted; child means in Table~\ref{tab:supp-inf}); leaving out any one child keeps their item-weighted difference between \looMinStrongChildBNewFour{} and \looMaxStrongChildBNewFour{} points.
For \ChildBho, which never saw the new children in pretraining, the same groups gain \scopeItemWtHoStrongGroupSharedNewFourSc{} \ciScopeItemWtHoStrongGroupSharedNewFourSc{} and \scopeItemWtHoStrongGroupNoSharedNewFourSc{} \ciScopeItemWtHoStrongGroupNoSharedNewFourSc{} (2 seeds; main Sec.~5.4, S11).
For that encoder the group without a shared prefix has an interval above zero, also as a mean over children (\scopeTIntHoStrongGroupNoSharedNewFourSc{} \ciScopeTIntHoStrongGroupNoSharedNewFourSc); whether the public encoder gains as much in that group is not resolved (S11).
The $p$-value used throughout is that of an exact two-sided permutation test on the difference of child means with all five seeds.
With the child gains $D_k$ (Eq.~\eqref{eq:supp-childwt}), $\mathcal{S}$ the \nPermSplits{} sets of \nNewShared{} of the \nChildrenNew{} children, $\bar S$ the complement of $S$ and $S_{\mathrm{obs}}$ the shared-prefix group,
\begin{equation}
\begin{aligned}
T(S) &= \frac{1}{|S|}\sum_{k\in S}D_k-\frac{1}{|\bar S|}\sum_{k\in\bar S}D_k,\\
p &= \frac{1}{|\mathcal{S}|}\sum_{S\in\mathcal{S}}\mathbf{1}\bigl[\,|T(S)|\ge|T(S_{\mathrm{obs}})|\,\bigr].
\end{aligned}
\label{eq:supp-perm}
\end{equation}
Since $T(\bar S)=-T(S)$, the permutation distribution is symmetric, so a one-sided $p$ is half the two-sided one up to rounding (Table~\ref{tab:supp-pvar}).
Under the \strongreadout, $p=\permPChildMeanSeedsAllFiveTwoSidedStrongNewFourSc$ (the main text prints no $p$-value).
Under the \stdreadout the groups gain \gainPfxStdChildBSharedNewFourSc{} and \gainPfxStdChildBNoSharedNewFourSc{} \ciGainPfxStdChildBNoSharedNewFourSc{}
(item-weighted difference \gainPfxStdChildBDeltaNewFourSc; leave-one-out range \looMinStdChildBNewFour{} to \looMaxStdChildBNewFour; same test, $p=\permPChildMeanSeedsAllFiveTwoSidedStdNewFourSc$).
Table~\ref{tab:supp-pvar} lists the other variants (item-weighted statistic, fewer seeds; each one-sided $p$ is half the two-sided one up to rounding); all $p$-values are uncorrected; about \nPermStatsTried{} comparisons were reported for this split (a count of reported comparisons, not an exact family size).

\begin{table}[t]
\centering\scriptsize\setlength{\tabcolsep}{3.5pt}
\begin{tabular}{@{}llcccc@{}}
\toprule
Statistic & Seeds & \multicolumn{2}{c}{strong} & \multicolumn{2}{c}{standard} \\
\cmidrule(lr){3-4}\cmidrule(lr){5-6}
 & & 4AFC & 2AFC & 4AFC & 2AFC \\
\midrule
child means & 0--1 & \permPChildMeanSeedsZeroOneTwoSidedStrongNewFourSc & \permPChildMeanSeedsZeroOneTwoSidedStrongNewTwoSc & \permPChildMeanSeedsZeroOneTwoSidedStdNewFourSc & \permPChildMeanSeedsZeroOneTwoSidedStdNewTwoSc \\
child means & 0--2 & \permPChildMeanSeedsZeroToTwoTwoSidedStrongNewFourSc & \permPChildMeanSeedsZeroToTwoTwoSidedStrongNewTwoSc & \permPChildMeanSeedsZeroToTwoTwoSidedStdNewFourSc & \permPChildMeanSeedsZeroToTwoTwoSidedStdNewTwoSc \\
child means\textsuperscript{r} & 0--4 & \permPChildMeanSeedsAllFiveTwoSidedStrongNewFourSc & \permPChildMeanSeedsAllFiveTwoSidedStrongNewTwoSc & \permPChildMeanSeedsAllFiveTwoSidedStdNewFourSc & \permPChildMeanSeedsAllFiveTwoSidedStdNewTwoSc \\
item-weighted & 0--1 & \permPItemWtSeedsZeroOneTwoSidedStrongNewFourSc & \permPItemWtSeedsZeroOneTwoSidedStrongNewTwoSc & \permPItemWtSeedsZeroOneTwoSidedStdNewFourSc & \permPItemWtSeedsZeroOneTwoSidedStdNewTwoSc \\
item-weighted & 0--2 & \permPItemWtSeedsZeroToTwoTwoSidedStrongNewFourSc & \permPItemWtSeedsZeroToTwoTwoSidedStrongNewTwoSc & \permPItemWtSeedsZeroToTwoTwoSidedStdNewFourSc & \permPItemWtSeedsZeroToTwoTwoSidedStdNewTwoSc \\
item-weighted & 0--4 & \permPItemWtSeedsAllFiveTwoSidedStrongNewFourSc & \permPItemWtSeedsAllFiveTwoSidedStrongNewTwoSc & \permPItemWtSeedsAllFiveTwoSidedStdNewFourSc & \permPItemWtSeedsAllFiveTwoSidedStdNewTwoSc \\
\bottomrule
\end{tabular}
\caption{\textbf{Two-sided permutation $p$-values of the prefix-group difference} (\ChildB, LoRA gain on \NewSplit, shared minus not shared; exact permutation over the \nPermSplits{} splits;
descriptive, uncorrected). With two groups of \nNewShared{} children the permutation distribution is symmetric, so each one-sided $p$ (shared group larger) is half the two-sided one up to rounding. Statistic: difference of child means or item-weighted difference. \textsuperscript{r}Reference: Table~\ref{tab:supp-inf} and the text above use the difference of child means, all five seeds; the main text prints no $p$-value.}
\label{tab:supp-pvar}
\end{table}
The cumulative change from the frozen standard all-pairs readout is of similar size in both groups
(\gainPfxEndToEndChildBSharedNewFourSc{} \ciGainPfxEndToEndChildBSharedNewFourSc{} and \gainPfxEndToEndChildBNoSharedNewFourSc{} \ciGainPfxEndToEndChildBNoSharedNewFourSc);
the children with a shared prefix gain less from the frozen readout change
(\accPfxStdFrozenChildBSharedNewFourSc{} $\to$ \accPfxStrongFrozenChildBSharedNewFourSc{} vs \accPfxStdFrozenChildBNoSharedNewFourSc{} $\to$ \accPfxStrongFrozenChildBNoSharedNewFourSc)
and more from adaptation.
For frozen encoders the two groups do not differ by amounts whose 95\% intervals exclude zero, although these intervals are wide
(shared minus not shared, frozen standard readout, 4AFC): \WebL--\ChildB gap \gapPfxStdFrozenWebLChildBDeltaNewFourSc{} \ciGapPfxStdFrozenWebLChildBDeltaNewFourSc;
\ChildB home-only accuracy \excessPfxHomeStdChildBDeltaNewFourPool{} \ciExcessPfxHomeStdChildBDeltaNewFourPool;
\ChildB inflation \inflPfxStdChildBDeltaNewFour{} \ciInflPfxStdChildBDeltaNewFour.
The \WebB gain under the \strongreadout differs between the groups by \gainPfxStrongWebBDeltaNewFourSc{} \ciGainPfxStrongWebBDeltaNewFourSc.
\paragraph{Human-confirmed \NewSplit items} (descriptive; \nConfirmedNew{} items whose target two annotators confirmed; 4AFC, 95\% child-bootstrap intervals).
On these items LoRA gains \gainConfirmedStrongChildBNewFourSc{} \ciGainConfirmedStrongChildBNewFourSc{} for \ChildB under the \strongreadout (5 seeds; main Table~2),
an interval that includes zero, and \gainConfirmedStdChildBNewFourSc{} \ciGainConfirmedStdChildBNewFourSc{} under the \stdreadout;
\WebB gains \gainConfirmedStrongWebBNewFourSc{} \ciGainConfirmedStrongWebBNewFourSc{} and \gainConfirmedStdWebBNewFourSc{} \ciGainConfirmedStdWebBNewFourSc. The point estimate of \ChildB under the \strongreadout is below that on all \NewSplit test items (\gainTwoJudgeStrongNew), which lies inside its interval.
For the \strongreadout this check therefore neither confirms nor contradicts the gain; under the \stdreadout, the configuration registered first, the interval is above zero.

\section{Encoder provenance}\label{supp:provenance}
We use the native checkpoints of the public child-trained encoders~\cite{frank2026scaling}. Their exported weights omit the attention key bias of the native checkpoints;
all other weights are identical. With rotary position embeddings this bias is rotated per key position and does not cancel in the softmax,
so features from the export differ markedly from the native ones, and adding the bias back restores them. The encoders' authors also flag the export
and report their results with native weights. The web-trained encoders are unaffected.

\section{Ethics, data use and release}\label{supp:ethics}
\paragraph{Data use.} We use the BabyView recordings~\cite{long2025babyview} as shared on Databrary~\cite{sparks2025babyview} (volume 1882, doi:10.17910/b7.1882).
Databrary restricts them to authorised investigators and their affiliates, whose institutions have signed the Databrary Access Agreement;
the agreement limits use to non-commercial research and education and forbids attempts to re-identify or recontact participants.
We obtained the recordings as authorised users under this agreement and made no attempt to re-identify or contact anyone.
Every frame sent to the hosted model (Claude Sonnet~5.5; S4) had first been read by Qwen3.8-27B~\cite{qwenteam2026qwen38}, run locally, and confirmed to show no person.
The files carry Databrary's \emph{Learning Audiences} release level, under which authorised users may show clips or images in presentations
for informational or educational purposes. Like earlier work on BabyView and SAYCam~\cite{long2025babyview,frank2026scaling,sullivan2021saycam,vong2024grounded},
the main paper shows example frames: seven, from one child's recordings, in its Figs.~1 and~2.
We chose frames in which no person is visible (checked by eye; the six frames of main Fig.~2(a) also with automatic face detectors);
the last frame of Fig.~2(a) is tone-adjusted for print.
No frame from the recordings appears in this supplement, and all other figures show aggregate results or drawings.
\paragraph{Release.} By the camera-ready deadline we will release, to authorised users of the dataset, the trial and item lists of both axes, the referential-pair labels,
the verification and audit ratings, the evaluation code and the weights of the adapted and held-out encoders. The release contains no videos, frames or transcripts.
\SameHome is the protocol of main Sec.~4 together with these lists.
\paragraph{Ethics approval and consent.} The recordings were made by the dataset's authors, not by us.
Their dataset paper~\cite{long2025babyview} states that all data collection was approved under Stanford University Protocols \#20398 and \#72325,
that families gave consent for the data that are shared at the time of recording, and that families could retract any part of a recording
during the six months after it. Our study is a secondary analysis of these shared recordings: we recruited no participants, made no recordings
and had no contact with the families.

%% file: supp/tables/ranking.tex
\begin{table*}[t]
\centering\footnotesize\setlength{\tabcolsep}{4pt}
\begin{tabular}{@{}lcccc@{}}
\toprule
 & \multicolumn{2}{c}{Seen 4AFC} & \multicolumn{2}{c}{New 4AFC} \\
\cmidrule(lr){2-3}\cmidrule(lr){4-5}
Frozen encoder & same-child foils & pooled foils & same-child foils & pooled foils \\
\midrule
\ChildB & \accStdChildBSeenFourSc & \accStdChildBSeenFourPool & \accStdChildBNewFourSc & \accStdChildBNewFourPool \\
\ChildL & \accStdChildLSeenFourSc & \accStdChildLSeenFourPool & \accStdChildLNewFourSc & \accStdChildLNewFourPool \\
\WebB & \accStdWebBSeenFourSc & \accStdWebBSeenFourPool & \accStdWebBNewFourSc & \accStdWebBNewFourPool \\
\WebL & \accStdWebLSeenFourSc & \accStdWebLSeenFourPool & \accStdWebLNewFourSc & \accStdWebLNewFourPool \\
\midrule
\WebL $-$ \ChildB [95\%] & \gapRecSeenFourSc{} \ciGapRecSeenFourSc & \gapRecSeenFourPool{} \ciGapRecSeenFourPool & \gapRecNewFourSc{} \ciGapRecNewFourSc & \gapRecNewFourPool{} \ciGapRecNewFourPool \\
\bottomrule
\end{tabular}
\caption{\textbf{Web-trained encoders lead child-trained ones under both foil scopes} (descriptive; accuracy \%, 4AFC, chance 25\%; frozen encoder, \stdreadout on all pairs, 2 seeds).
Same-child foils: the \SameHome versions; pooled foils: our reimplementation of the pooled-foil protocol on the same items, whose foils may come from any child (main Sec.~4.1).
Both web-trained encoders lead both child-trained ones under both foil scopes, on both axes. Last row: paired difference in points, with a trained word readout, with 95\% child-bootstrap intervals;
on \Seen it is smaller with pooled foils, on \NewSplit about the same.}
\label{tab:supp-rank}
\end{table*}

%% file: supp/tables/reference.tex
\begin{table*}[t]
\centering\footnotesize\setlength{\tabcolsep}{4pt}
\begin{tabular}{@{}lrrrr@{}}
\toprule
Frozen encoder & Seen 2AFC & Seen 4AFC\textsuperscript{b} & New 4AFC & Konkle \\
\midrule
\ChildB & \accStdChildBSeenTwoSc{} & \accStdChildBSeenFourSc{} & \accStdChildBNewFourSc{} & \accStdChildBKonkle{} \\
\ChildL & \accStdChildLSeenTwoSc{} & \accStdChildLSeenFourSc{} & \accStdChildLNewFourSc{} & \accStdChildLKonkle{} \\
\WebB & \accStdWebBSeenTwoSc{} & \accStdWebBSeenFourSc{} & \accStdWebBNewFourSc{} & \accStdWebBKonkle{} \\
\WebL & \accStdWebLSeenTwoSc{} & \accStdWebLSeenFourSc{} & \accStdWebLNewFourSc{} & \accStdWebLKonkle{} \\
\midrule
\WebL $-$ \ChildB, protocol's named gap [95\%] & --- & \gapRecSeenFourSc{} \ciGapRecSeenFourSc & \gapRecNewFourSc{} \ciGapRecNewFourSc & --- \\
\bottomrule
\end{tabular}
\caption{\textbf{Frozen encoders on \SameHome and Konkle, and the protocol's named gap} (accuracy \%, same-child foils on the capped test items; \stdreadout on all pairs; mean of 2 seeds; chance 50 for 2AFC and 25 for 4AFC).
\textsuperscript{b}Secondary version (estimated item precision \precSeenFour{} against \precSeenTwo{} for Seen 2AFC).
Last row: the web--child gap that the protocol names for reporting, \WebL minus \ChildB with the \stdreadout on the 4AFC same-child versions (paired difference in points, 95\% child-bootstrap interval; positive: \WebL ahead).
Both web-trained encoders lead both child-trained ones on every column, and \ChildL is not better than \ChildB on any column (point estimates).
Zero-shot reference models: Table~\ref{tab:supp-zs}.}
\label{tab:supp-ref}
\end{table*}

%% file: supp/tables/a22_onesided.tex
\begin{table}[h]
\centering\scriptsize\setlength{\tabcolsep}{3pt}\renewcommand{\arraystretch}{1.15}
\begin{tabular}{@{}lcccc@{}}
\toprule
 & Seen 2AFC & Seen 4AFC & New 4AFC & New 2AFC \\
\midrule
\multicolumn{5}{@{}l}{\emph{All capped test items}} \\
\shortstack[l]{seeds 0--2, item-weighted\\\phantom{x}} & \shortstack{\oneSidedItemWtChildBSeedsZeroToTwoSeenTwoSc\\\ciOneSidedItemWtChildBSeedsZeroToTwoSeenTwoSc} & \shortstack{\oneSidedItemWtChildBSeedsZeroToTwoSeenFourSc\\\ciOneSidedItemWtChildBSeedsZeroToTwoSeenFourSc} & \shortstack{\oneSidedItemWtChildBSeedsZeroToTwoNewFourSc\\\ciOneSidedItemWtChildBSeedsZeroToTwoNewFourSc} & \shortstack{\oneSidedItemWtChildBSeedsZeroToTwoNewTwoSc\\\ciOneSidedItemWtChildBSeedsZeroToTwoNewTwoSc} \\[2pt]
\shortstack[l]{seeds 0--2, child mean\\($t$-interval)} & \shortstack{\oneSidedTIntChildBSeedsZeroToTwoSeenTwoSc\\\ciOneSidedTIntChildBSeedsZeroToTwoSeenTwoSc} & \shortstack{\oneSidedTIntChildBSeedsZeroToTwoSeenFourSc\\\ciOneSidedTIntChildBSeedsZeroToTwoSeenFourSc} & \shortstack{\oneSidedTIntChildBSeedsZeroToTwoNewFourSc\\\ciOneSidedTIntChildBSeedsZeroToTwoNewFourSc} & \shortstack{\oneSidedTIntChildBSeedsZeroToTwoNewTwoSc\\\ciOneSidedTIntChildBSeedsZeroToTwoNewTwoSc} \\[2pt]
\shortstack[l]{seeds 0--1, item-weighted\\\phantom{x}} & \shortstack{\oneSidedItemWtChildBSeedsZeroOneSeenTwoSc\\\ciOneSidedItemWtChildBSeedsZeroOneSeenTwoSc} & \shortstack{\oneSidedItemWtChildBSeedsZeroOneSeenFourSc\\\ciOneSidedItemWtChildBSeedsZeroOneSeenFourSc} & \shortstack{\oneSidedItemWtChildBSeedsZeroOneNewFourSc\\\ciOneSidedItemWtChildBSeedsZeroOneNewFourSc} & \shortstack{\oneSidedItemWtChildBSeedsZeroOneNewTwoSc\\\ciOneSidedItemWtChildBSeedsZeroOneNewTwoSc} \\[2pt]
\shortstack[l]{seeds 0--1, child mean\\($t$-interval)} & \shortstack{\oneSidedTIntChildBSeedsZeroOneSeenTwoSc\\\ciOneSidedTIntChildBSeedsZeroOneSeenTwoSc} & \shortstack{\oneSidedTIntChildBSeedsZeroOneSeenFourSc\\\ciOneSidedTIntChildBSeedsZeroOneSeenFourSc} & \shortstack{\oneSidedTIntChildBSeedsZeroOneNewFourSc\\\ciOneSidedTIntChildBSeedsZeroOneNewFourSc} & \shortstack{\oneSidedTIntChildBSeedsZeroOneNewTwoSc\\\ciOneSidedTIntChildBSeedsZeroOneNewTwoSc} \\[2pt]
\midrule
\multicolumn{5}{@{}l}{\emph{Audit sample (trial level; audit trials only)}} \\
\shortstack[l]{all audited trials,\\seeds 0--2} & \shortstack{\oneSidedAuditAllSeedsZeroToTwoSeenTwoSc\\\ciOneSidedAuditAllSeedsZeroToTwoSeenTwoSc} & \shortstack{\oneSidedAuditAllSeedsZeroToTwoSeenFourSc\\\ciOneSidedAuditAllSeedsZeroToTwoSeenFourSc} & \shortstack{\oneSidedAuditAllSeedsZeroToTwoNewFourSc\\\ciOneSidedAuditAllSeedsZeroToTwoNewFourSc} & \shortstack{\oneSidedAuditAllSeedsZeroToTwoNewTwoSc\\\ciOneSidedAuditAllSeedsZeroToTwoNewTwoSc} \\[2pt]
\shortstack[l]{audit-valid, seeds 0--2\\\phantom{x}} & \shortstack{\oneSidedAuditBothSeedsZeroToTwoSeenTwoSc\\\ciOneSidedAuditBothSeedsZeroToTwoSeenTwoSc} & \shortstack{\oneSidedAuditBothSeedsZeroToTwoSeenFourSc\\\ciOneSidedAuditBothSeedsZeroToTwoSeenFourSc} & \shortstack{\oneSidedAuditBothSeedsZeroToTwoNewFourSc\\\ciOneSidedAuditBothSeedsZeroToTwoNewFourSc} & \shortstack{\oneSidedAuditBothSeedsZeroToTwoNewTwoSc\\\ciOneSidedAuditBothSeedsZeroToTwoNewTwoSc} \\[2pt]
\shortstack[l]{audit-valid, seeds 0--2,\\child mean ($t$-interval)} & \shortstack{\oneSidedAuditTIntBothSeedsZeroToTwoSeenTwoSc\\\ciOneSidedAuditTIntBothSeedsZeroToTwoSeenTwoSc} & \shortstack{\oneSidedAuditTIntBothSeedsZeroToTwoSeenFourSc\\\ciOneSidedAuditTIntBothSeedsZeroToTwoSeenFourSc} & \shortstack{\oneSidedAuditTIntBothSeedsZeroToTwoNewFourSc\\\ciOneSidedAuditTIntBothSeedsZeroToTwoNewFourSc} & \shortstack{\oneSidedAuditTIntBothSeedsZeroToTwoNewTwoSc\\\ciOneSidedAuditTIntBothSeedsZeroToTwoNewTwoSc} \\[2pt]
\shortstack[l]{audit-valid, seeds 0--1\\\phantom{x}} & \shortstack{\oneSidedAuditBothSeedsZeroOneSeenTwoSc\\\ciOneSidedAuditBothSeedsZeroOneSeenTwoSc} & \shortstack{\oneSidedAuditBothSeedsZeroOneSeenFourSc\\\ciOneSidedAuditBothSeedsZeroOneSeenFourSc} & \shortstack{\oneSidedAuditBothSeedsZeroOneNewFourSc\\\ciOneSidedAuditBothSeedsZeroOneNewFourSc} & \shortstack{\oneSidedAuditBothSeedsZeroOneNewTwoSc\\\ciOneSidedAuditBothSeedsZeroOneNewTwoSc} \\[2pt]
\shortstack[l]{audit-valid, seeds 0--1,\\child mean ($t$-interval)} & \shortstack{\oneSidedAuditTIntBothSeedsZeroOneSeenTwoSc\\\ciOneSidedAuditTIntBothSeedsZeroOneSeenTwoSc} & \shortstack{\oneSidedAuditTIntBothSeedsZeroOneSeenFourSc\\\ciOneSidedAuditTIntBothSeedsZeroOneSeenFourSc} & \shortstack{\oneSidedAuditTIntBothSeedsZeroOneNewFourSc\\\ciOneSidedAuditTIntBothSeedsZeroOneNewFourSc} & \shortstack{\oneSidedAuditTIntBothSeedsZeroOneNewTwoSc\\\ciOneSidedAuditTIntBothSeedsZeroOneNewTwoSc} \\[2pt]
\midrule
\multicolumn{5}{@{}l}{\emph{Encoder pretrained without the test data, adapted (seeds 0--1, all capped test items)}} \\
\shortstack[l]{\ChildBho, item-weighted\\\phantom{x}} & \shortstack{\oneSidedItemWtHoChildSeedsZeroOneSeenTwoSc\\\ciOneSidedItemWtHoChildSeedsZeroOneSeenTwoSc} & \shortstack{\oneSidedItemWtHoChildSeedsZeroOneSeenFourSc\\\ciOneSidedItemWtHoChildSeedsZeroOneSeenFourSc} & \shortstack{\oneSidedItemWtHoChildSeedsZeroOneNewFourSc\\\ciOneSidedItemWtHoChildSeedsZeroOneNewFourSc} & \shortstack{\oneSidedItemWtHoChildSeedsZeroOneNewTwoSc\\\ciOneSidedItemWtHoChildSeedsZeroOneNewTwoSc} \\[2pt]
\shortstack[l]{\ChildBho, child mean\\($t$-interval)} & \shortstack{\oneSidedTIntHoChildSeedsZeroOneSeenTwoSc\\\ciOneSidedTIntHoChildSeedsZeroOneSeenTwoSc} & \shortstack{\oneSidedTIntHoChildSeedsZeroOneSeenFourSc\\\ciOneSidedTIntHoChildSeedsZeroOneSeenFourSc} & \shortstack{\oneSidedTIntHoChildSeedsZeroOneNewFourSc\\\ciOneSidedTIntHoChildSeedsZeroOneNewFourSc} & \shortstack{\oneSidedTIntHoChildSeedsZeroOneNewTwoSc\\\ciOneSidedTIntHoChildSeedsZeroOneNewTwoSc} \\[2pt]
\bottomrule
\end{tabular}
\caption{\textbf{Frozen \WebB minus adapted child-trained encoder, with a trained word readout} (gap analysis of main Sec.~6; descriptive; points; positive: the frozen web-trained encoder is ahead).
Both arms use the \strongreadout and the referential pairs; the adapted arm is the LoRA arm, the frozen arm is the frozen control of \WebB; paired per item, same trials.
Seeds 0--2 or 0--1 on both sides (\WebB has three seeds). Item-weighted: 95\% child-bootstrap interval; child mean: unweighted mean over children with at least ten items (ten trials in the audit subsets) with a $t$-interval over children.
Audit sample: the \nAuditTargetsSeen{} audited items per axis (trial level; \nAuditAccBothTrialsSeenTwoSc{} audit-valid trials on \Seen 2AFC and \nAuditAccBothTrialsNewFourSc{} on \NewSplit 4AFC); its levels differ from those of the full test set, so compare an audit-valid row with the all-audited row, not with the full-set rows.
\ChildBho: seeds 0--1 only.
Only the child-trained encoder is adapted and the web-trained one stays frozen, so the comparison does not measure how much of the gap freezing causes.
Main Table~3 prints the first row and the like-for-like rows.}
\label{tab:supp-onesided}
\end{table}

%% file: supp/tables/gap_stages.tex
\begin{table}[h]
\centering\scriptsize\setlength{\tabcolsep}{2pt}\renewcommand{\arraystretch}{1.25}
\begin{tabular}{@{}lcccc@{}}
\toprule
 & Seen 2AFC & Seen 4AFC & New 4AFC & New 2AFC \\
\midrule
\shortstack[l]{standard frozen\\\phantom{x}} & \shortstack{\gtItemWtGapStdSeedsZeroOneSeenTwoSc{}\\\ciGtItemWtGapStdSeedsZeroOneSeenTwoSc{}} & \shortstack{\gtItemWtGapStdSeedsZeroOneSeenFourSc{}\\\ciGtItemWtGapStdSeedsZeroOneSeenFourSc{}} & \shortstack{\gtItemWtGapStdSeedsZeroOneNewFourSc{}\\\ciGtItemWtGapStdSeedsZeroOneNewFourSc{}} & \shortstack{\gtItemWtGapStdSeedsZeroOneNewTwoSc{}\\\ciGtItemWtGapStdSeedsZeroOneNewTwoSc{}} \\[3pt]
\shortstack[l]{strong frozen\\\phantom{x}} & \shortstack{\gtItemWtGapStrongSeedsZeroOneSeenTwoSc{}\\\ciGtItemWtGapStrongSeedsZeroOneSeenTwoSc{}} & \shortstack{\gtItemWtGapStrongSeedsZeroOneSeenFourSc{}\\\ciGtItemWtGapStrongSeedsZeroOneSeenFourSc{}} & \shortstack{\gtItemWtGapStrongSeedsZeroOneNewFourSc{}\\\ciGtItemWtGapStrongSeedsZeroOneNewFourSc{}} & \shortstack{\gtItemWtGapStrongSeedsZeroOneNewTwoSc{}\\\ciGtItemWtGapStrongSeedsZeroOneNewTwoSc{}} \\[3pt]
\shortstack[l]{strong + LoRA\\\phantom{x}} & \shortstack{\gtItemWtGapLoraStrongSeedsZeroOneSeenTwoSc{}\\\ciGtItemWtGapLoraStrongSeedsZeroOneSeenTwoSc{}} & \shortstack{\gtItemWtGapLoraStrongSeedsZeroOneSeenFourSc{}\\\ciGtItemWtGapLoraStrongSeedsZeroOneSeenFourSc{}} & \shortstack{\gtItemWtGapLoraStrongSeedsZeroOneNewFourSc{}\\\ciGtItemWtGapLoraStrongSeedsZeroOneNewFourSc{}} & \shortstack{\gtItemWtGapLoraStrongSeedsZeroOneNewTwoSc{}\\\ciGtItemWtGapLoraStrongSeedsZeroOneNewTwoSc{}} \\[3pt]
\midrule
\shortstack[l]{LoRA step:\\child gain $-$ web gain} & \shortstack{\gtItemWtDidStrongSeedsZeroOneSeenTwoSc{}\\\ciGtItemWtDidStrongSeedsZeroOneSeenTwoSc{}} & \shortstack{\gtItemWtDidStrongSeedsZeroOneSeenFourSc{}\\\ciGtItemWtDidStrongSeedsZeroOneSeenFourSc{}} & \shortstack{\gtItemWtDidStrongSeedsZeroOneNewFourSc{}\\\ciGtItemWtDidStrongSeedsZeroOneNewFourSc{}} & \shortstack{\gtItemWtDidStrongSeedsZeroOneNewTwoSc{}\\\ciGtItemWtDidStrongSeedsZeroOneNewTwoSc{}} \\[3pt]
\bottomrule
\end{tabular}
\caption{\textbf{\WebB minus \ChildB at three stages, with a trained word readout, and the difference in the LoRA step} (descriptive). Accuracy difference (points; positive: \WebB ahead) with the frozen \stdreadout, the frozen \strongreadout and the \strongreadout with LoRA; last row: \ChildB gain minus \WebB gain from LoRA (negative: the \WebB gain is larger). Seen = \Seen, New = \NewSplit. Seeds 0 and 1 on both sides in every row (the frozen \stdreadout has two seeds; main Table~3 uses seeds 0--2). Cells: item-weighted estimate and its 95\% child-bootstrap interval.}
\label{tab:supp-gap}
\end{table}

%% file: supp/tables/gap_child.tex
\begin{table}[h]
\centering\scriptsize\setlength{\tabcolsep}{2pt}\renewcommand{\arraystretch}{1.25}
\begin{tabular}{@{}lcccc@{}}
\toprule
 & Seen 2AFC & Seen 4AFC & New 4AFC & New 2AFC \\
\midrule
\shortstack[l]{standard frozen\\\phantom{x}} & \shortstack{\gtTIntGapStdSeedsZeroOneSeenTwoSc{}\\\ciGtTIntGapStdSeedsZeroOneSeenTwoSc{}} & \shortstack{\gtTIntGapStdSeedsZeroOneSeenFourSc{}\\\ciGtTIntGapStdSeedsZeroOneSeenFourSc{}} & \shortstack{\gtTIntGapStdSeedsZeroOneNewFourSc{}\\\ciGtTIntGapStdSeedsZeroOneNewFourSc{}} & \shortstack{\gtTIntGapStdSeedsZeroOneNewTwoSc{}\\\ciGtTIntGapStdSeedsZeroOneNewTwoSc{}} \\[3pt]
\shortstack[l]{strong frozen\\\phantom{x}} & \shortstack{\gtTIntGapStrongSeedsZeroOneSeenTwoSc{}\\\ciGtTIntGapStrongSeedsZeroOneSeenTwoSc{}} & \shortstack{\gtTIntGapStrongSeedsZeroOneSeenFourSc{}\\\ciGtTIntGapStrongSeedsZeroOneSeenFourSc{}} & \shortstack{\gtTIntGapStrongSeedsZeroOneNewFourSc{}\\\ciGtTIntGapStrongSeedsZeroOneNewFourSc{}} & \shortstack{\gtTIntGapStrongSeedsZeroOneNewTwoSc{}\\\ciGtTIntGapStrongSeedsZeroOneNewTwoSc{}} \\[3pt]
\shortstack[l]{strong + LoRA\\\phantom{x}} & \shortstack{\gtTIntGapLoraStrongSeedsZeroOneSeenTwoSc{}\\\ciGtTIntGapLoraStrongSeedsZeroOneSeenTwoSc{}} & \shortstack{\gtTIntGapLoraStrongSeedsZeroOneSeenFourSc{}\\\ciGtTIntGapLoraStrongSeedsZeroOneSeenFourSc{}} & \shortstack{\gtTIntGapLoraStrongSeedsZeroOneNewFourSc{}\\\ciGtTIntGapLoraStrongSeedsZeroOneNewFourSc{}} & \shortstack{\gtTIntGapLoraStrongSeedsZeroOneNewTwoSc{}\\\ciGtTIntGapLoraStrongSeedsZeroOneNewTwoSc{}} \\[3pt]
\midrule
\shortstack[l]{LoRA step:\\child gain $-$ web gain} & \shortstack{\gtTIntDidStrongSeedsZeroOneSeenTwoSc{}\\\ciGtTIntDidStrongSeedsZeroOneSeenTwoSc{}} & \shortstack{\gtTIntDidStrongSeedsZeroOneSeenFourSc{}\\\ciGtTIntDidStrongSeedsZeroOneSeenFourSc{}} & \shortstack{\gtTIntDidStrongSeedsZeroOneNewFourSc{}\\\ciGtTIntDidStrongSeedsZeroOneNewFourSc{}} & \shortstack{\gtTIntDidStrongSeedsZeroOneNewTwoSc{}\\\ciGtTIntDidStrongSeedsZeroOneNewTwoSc{}} \\[3pt]
\bottomrule
\end{tabular}
\caption{\textbf{Child-level inference for Table~\ref{tab:supp-gap}} (descriptive). \WebB minus \ChildB accuracy with a trained word readout (points; positive: \WebB ahead) at the same three stages; last row: \ChildB gain minus \WebB gain from LoRA (negative: the \WebB gain is larger). Seen = \Seen, New = \NewSplit. Seeds 0 and 1 on both sides in every row. Cells: unweighted mean over children with at least 10 items and its $t$-interval over children (95\%).}
\label{tab:supp-gapchild}
\end{table}

%% file: supp/tables/gap_logit.tex
\begin{table}[h]
\centering\scriptsize\setlength{\tabcolsep}{2pt}\renewcommand{\arraystretch}{1.25}
\begin{tabular}{@{}lcccc@{}}
\toprule
 & Seen 2AFC & Seen 4AFC & New 4AFC & New 2AFC \\
\midrule
\shortstack[l]{standard frozen\\\phantom{x}\\\phantom{x}} & \shortstack{\logitItemWtGapStdPubSeedsZeroOneSeenTwoSc{}\\\ciLogitItemWtGapStdPubSeedsZeroOneSeenTwoSc{}\\(\gtItemWtGapStdSeedsZeroOneSeenTwoSc{})} & \shortstack{\logitItemWtGapStdPubSeedsZeroOneSeenFourSc{}\\\ciLogitItemWtGapStdPubSeedsZeroOneSeenFourSc{}\\(\gtItemWtGapStdSeedsZeroOneSeenFourSc{})} & \shortstack{\logitItemWtGapStdPubSeedsZeroOneNewFourSc{}\\\ciLogitItemWtGapStdPubSeedsZeroOneNewFourSc{}\\(\gtItemWtGapStdSeedsZeroOneNewFourSc{})} & \shortstack{\logitItemWtGapStdPubSeedsZeroOneNewTwoSc{}\\\ciLogitItemWtGapStdPubSeedsZeroOneNewTwoSc{}\\(\gtItemWtGapStdSeedsZeroOneNewTwoSc{})} \\[3pt]
\shortstack[l]{strong frozen\\\phantom{x}\\\phantom{x}} & \shortstack{\logitItemWtGapStrongPubSeedsZeroOneSeenTwoSc{}\\\ciLogitItemWtGapStrongPubSeedsZeroOneSeenTwoSc{}\\(\gtItemWtGapStrongSeedsZeroOneSeenTwoSc{})} & \shortstack{\logitItemWtGapStrongPubSeedsZeroOneSeenFourSc{}\\\ciLogitItemWtGapStrongPubSeedsZeroOneSeenFourSc{}\\(\gtItemWtGapStrongSeedsZeroOneSeenFourSc{})} & \shortstack{\logitItemWtGapStrongPubSeedsZeroOneNewFourSc{}\\\ciLogitItemWtGapStrongPubSeedsZeroOneNewFourSc{}\\(\gtItemWtGapStrongSeedsZeroOneNewFourSc{})} & \shortstack{\logitItemWtGapStrongPubSeedsZeroOneNewTwoSc{}\\\ciLogitItemWtGapStrongPubSeedsZeroOneNewTwoSc{}\\(\gtItemWtGapStrongSeedsZeroOneNewTwoSc{})} \\[3pt]
\shortstack[l]{strong + LoRA\\\phantom{x}\\\phantom{x}} & \shortstack{\logitItemWtGapLoraPubSeedsZeroOneSeenTwoSc{}\\\ciLogitItemWtGapLoraPubSeedsZeroOneSeenTwoSc{}\\(\gtItemWtGapLoraStrongSeedsZeroOneSeenTwoSc{})} & \shortstack{\logitItemWtGapLoraPubSeedsZeroOneSeenFourSc{}\\\ciLogitItemWtGapLoraPubSeedsZeroOneSeenFourSc{}\\(\gtItemWtGapLoraStrongSeedsZeroOneSeenFourSc{})} & \shortstack{\logitItemWtGapLoraPubSeedsZeroOneNewFourSc{}\\\ciLogitItemWtGapLoraPubSeedsZeroOneNewFourSc{}\\(\gtItemWtGapLoraStrongSeedsZeroOneNewFourSc{})} & \shortstack{\logitItemWtGapLoraPubSeedsZeroOneNewTwoSc{}\\\ciLogitItemWtGapLoraPubSeedsZeroOneNewTwoSc{}\\(\gtItemWtGapLoraStrongSeedsZeroOneNewTwoSc{})} \\[3pt]
\midrule
\shortstack[l]{LoRA step:\\child $-$ web} & \shortstack{\logitItemWtLoraDidStrongPubSeedsZeroOneSeenTwoSc{}\\\ciLogitItemWtLoraDidStrongPubSeedsZeroOneSeenTwoSc{}} & \shortstack{\logitItemWtLoraDidStrongPubSeedsZeroOneSeenFourSc{}\\\ciLogitItemWtLoraDidStrongPubSeedsZeroOneSeenFourSc{}} & \shortstack{\logitItemWtLoraDidStrongPubSeedsZeroOneNewFourSc{}\\\ciLogitItemWtLoraDidStrongPubSeedsZeroOneNewFourSc{}} & \shortstack{\logitItemWtLoraDidStrongPubSeedsZeroOneNewTwoSc{}\\\ciLogitItemWtLoraDidStrongPubSeedsZeroOneNewTwoSc{}} \\
\bottomrule
\end{tabular}
\caption{\textbf{The \WebB minus \ChildB gap on a chance-corrected logit scale, with a trained word readout} (descriptive; the 12 version-by-stage cells). $L = \ln\frac{q}{1-q}$ with $q$ the chance-corrected proportion $(a-c)/(100-c)$ of the accuracy $a$ (clipped to [0.005, 0.995]; $c$ = chance). Rows 1--3: gap in $L$ with its 95\% child-bootstrap interval, and in parentheses the same gap in accuracy points; last row: \ChildB minus \WebB LoRA step in $L$ (negative: the \WebB step is larger). Seen = \Seen, New = \NewSplit. Seeds 0 and 1 on both sides. Item-weighted estimate.}
\label{tab:supp-gaplogit}
\end{table}

%% file: supp/tables/a22_levels.tex
\begin{table}[h]
\centering\scriptsize\setlength{\tabcolsep}{3pt}\renewcommand{\arraystretch}{1.15}
\begin{tabular}{@{}lcccc@{}}
\toprule
 & Seen 2AFC & Seen 4AFC & New 4AFC & New 2AFC \\
\midrule
\multicolumn{5}{@{}l}{\emph{Trained word readout (\strongreadout), accuracy \%, seeds 0--2}} \\
\ChildB, frozen & \shortstack{\accLevelStrongChildBSeedsZeroToTwoSeenTwoSc\\\ciAccLevelStrongChildBSeedsZeroToTwoSeenTwoSc} & \shortstack{\accLevelStrongChildBSeedsZeroToTwoSeenFourSc\\\ciAccLevelStrongChildBSeedsZeroToTwoSeenFourSc} & \shortstack{\accLevelStrongChildBSeedsZeroToTwoNewFourSc\\\ciAccLevelStrongChildBSeedsZeroToTwoNewFourSc} & \shortstack{\accLevelStrongChildBSeedsZeroToTwoNewTwoSc\\\ciAccLevelStrongChildBSeedsZeroToTwoNewTwoSc} \\[2pt]
\WebB, frozen & \shortstack{\accLevelStrongWebBSeedsZeroToTwoSeenTwoSc\\\ciAccLevelStrongWebBSeedsZeroToTwoSeenTwoSc} & \shortstack{\accLevelStrongWebBSeedsZeroToTwoSeenFourSc\\\ciAccLevelStrongWebBSeedsZeroToTwoSeenFourSc} & \shortstack{\accLevelStrongWebBSeedsZeroToTwoNewFourSc\\\ciAccLevelStrongWebBSeedsZeroToTwoNewFourSc} & \shortstack{\accLevelStrongWebBSeedsZeroToTwoNewTwoSc\\\ciAccLevelStrongWebBSeedsZeroToTwoNewTwoSc} \\[2pt]
\ChildB, adapted & \shortstack{\accLevelLoraChildBSeedsZeroToTwoSeenTwoSc\\\ciAccLevelLoraChildBSeedsZeroToTwoSeenTwoSc} & \shortstack{\accLevelLoraChildBSeedsZeroToTwoSeenFourSc\\\ciAccLevelLoraChildBSeedsZeroToTwoSeenFourSc} & \shortstack{\accLevelLoraChildBSeedsZeroToTwoNewFourSc\\\ciAccLevelLoraChildBSeedsZeroToTwoNewFourSc} & \shortstack{\accLevelLoraChildBSeedsZeroToTwoNewTwoSc\\\ciAccLevelLoraChildBSeedsZeroToTwoNewTwoSc} \\[2pt]
\WebB, adapted & \shortstack{\accLevelLoraWebBSeedsZeroToTwoSeenTwoSc\\\ciAccLevelLoraWebBSeedsZeroToTwoSeenTwoSc} & \shortstack{\accLevelLoraWebBSeedsZeroToTwoSeenFourSc\\\ciAccLevelLoraWebBSeedsZeroToTwoSeenFourSc} & \shortstack{\accLevelLoraWebBSeedsZeroToTwoNewFourSc\\\ciAccLevelLoraWebBSeedsZeroToTwoNewFourSc} & \shortstack{\accLevelLoraWebBSeedsZeroToTwoNewTwoSc\\\ciAccLevelLoraWebBSeedsZeroToTwoNewTwoSc} \\[2pt]
\midrule
\multicolumn{5}{@{}l}{\emph{\WebB minus \ChildB, child mean ($t$-interval), seeds 0--2}} \\
both frozen & \shortstack{\gtTIntGapStrongSeedsZeroToTwoSeenTwoSc\\\ciGtTIntGapStrongSeedsZeroToTwoSeenTwoSc} & \shortstack{\gtTIntGapStrongSeedsZeroToTwoSeenFourSc\\\ciGtTIntGapStrongSeedsZeroToTwoSeenFourSc} & \shortstack{\gtTIntGapStrongSeedsZeroToTwoNewFourSc\\\ciGtTIntGapStrongSeedsZeroToTwoNewFourSc} & \shortstack{\gtTIntGapStrongSeedsZeroToTwoNewTwoSc\\\ciGtTIntGapStrongSeedsZeroToTwoNewTwoSc} \\[2pt]
both adapted & \shortstack{\gtTIntGapLoraStrongSeedsZeroToTwoSeenTwoSc\\\ciGtTIntGapLoraStrongSeedsZeroToTwoSeenTwoSc} & \shortstack{\gtTIntGapLoraStrongSeedsZeroToTwoSeenFourSc\\\ciGtTIntGapLoraStrongSeedsZeroToTwoSeenFourSc} & \shortstack{\gtTIntGapLoraStrongSeedsZeroToTwoNewFourSc\\\ciGtTIntGapLoraStrongSeedsZeroToTwoNewFourSc} & \shortstack{\gtTIntGapLoraStrongSeedsZeroToTwoNewTwoSc\\\ciGtTIntGapLoraStrongSeedsZeroToTwoNewTwoSc} \\[2pt]
\midrule
\multicolumn{5}{@{}l}{\emph{Class-mean prototypes (no trained word readout), accuracy \%}} \\
\ChildB, original & \shortstack{\protoAccPubChildSeenTwoSc\\\ciProtoAccPubChildSeenTwoSc} & \shortstack{\protoAccPubChildSeenFourSc\\\ciProtoAccPubChildSeenFourSc} & \shortstack{\protoAccPubChildNewFourSc\\\ciProtoAccPubChildNewFourSc} & \shortstack{\protoAccPubChildNewTwoSc\\\ciProtoAccPubChildNewTwoSc} \\[2pt]
\WebB, original & \shortstack{\protoAccPubWebSeenTwoSc\\\ciProtoAccPubWebSeenTwoSc} & \shortstack{\protoAccPubWebSeenFourSc\\\ciProtoAccPubWebSeenFourSc} & \shortstack{\protoAccPubWebNewFourSc\\\ciProtoAccPubWebNewFourSc} & \shortstack{\protoAccPubWebNewTwoSc\\\ciProtoAccPubWebNewTwoSc} \\[2pt]
\ChildB, adapted & \shortstack{\protoAccTunedPubChildSeenTwoSc\\\ciProtoAccTunedPubChildSeenTwoSc} & \shortstack{\protoAccTunedPubChildSeenFourSc\\\ciProtoAccTunedPubChildSeenFourSc} & \shortstack{\protoAccTunedPubChildNewFourSc\\\ciProtoAccTunedPubChildNewFourSc} & \shortstack{\protoAccTunedPubChildNewTwoSc\\\ciProtoAccTunedPubChildNewTwoSc} \\[2pt]
\WebB, adapted & \shortstack{\protoAccTunedPubWebSeenTwoSc\\\ciProtoAccTunedPubWebSeenTwoSc} & \shortstack{\protoAccTunedPubWebSeenFourSc\\\ciProtoAccTunedPubWebSeenFourSc} & \shortstack{\protoAccTunedPubWebNewFourSc\\\ciProtoAccTunedPubWebNewFourSc} & \shortstack{\protoAccTunedPubWebNewTwoSc\\\ciProtoAccTunedPubWebNewTwoSc} \\[2pt]
\midrule
\multicolumn{5}{@{}l}{\emph{\WebB minus \ChildB with class-mean prototypes, child mean ($t$-interval)}} \\
both original & \shortstack{\diffProtoTIntWebMinusPubChildSeenTwoSc\\\ciDiffProtoTIntWebMinusPubChildSeenTwoSc} & \shortstack{\diffProtoTIntWebMinusPubChildSeenFourSc\\\ciDiffProtoTIntWebMinusPubChildSeenFourSc} & \shortstack{\diffProtoTIntWebMinusPubChildNewFourSc\\\ciDiffProtoTIntWebMinusPubChildNewFourSc} & \shortstack{\diffProtoTIntWebMinusPubChildNewTwoSc\\\ciDiffProtoTIntWebMinusPubChildNewTwoSc} \\[2pt]
both adapted & \shortstack{\diffProtoTIntTunedWebMinusPubChildSeenTwoSc\\\ciDiffProtoTIntTunedWebMinusPubChildSeenTwoSc} & \shortstack{\diffProtoTIntTunedWebMinusPubChildSeenFourSc\\\ciDiffProtoTIntTunedWebMinusPubChildSeenFourSc} & \shortstack{\diffProtoTIntTunedWebMinusPubChildNewFourSc\\\ciDiffProtoTIntTunedWebMinusPubChildNewFourSc} & \shortstack{\diffProtoTIntTunedWebMinusPubChildNewTwoSc\\\ciDiffProtoTIntTunedWebMinusPubChildNewTwoSc} \\[2pt]
\bottomrule
\end{tabular}
\caption{\textbf{Levels and child-mean intervals behind main Table~3} (gap analysis of main Sec.~6; descriptive).
Top: accuracy of the four arms of the like-for-like comparison with the \strongreadout (referential pairs; seeds 0--2 on both sides; item-weighted, 95\% child-bootstrap intervals), and the \WebB minus \ChildB difference as the unweighted mean over children with at least ten items with a $t$-interval over children
(positive: \WebB ahead; the item-weighted differences are in main Table~3).
Bottom: accuracy of class-mean prototypes built from the referential training frames of each encoder (original encoders: one evaluation, no seed; adapted encoders: seeds 0--1, the LoRA encoders of the \strongreadout arm, prototypes in each adapted encoder's own feature space)
and the child-mean version of the prototype differences of main Table~3.
Prototypes are not a trained word readout, and the order of the encoders with them differs from that with a trained word readout (main Sec.~6.3).}
\label{tab:supp-levels}
\end{table}

%% file: supp/tables/remedies.tex
\begin{table}[t]
\centering\scriptsize\setlength{\tabcolsep}{3pt}
\begin{tabular}{@{}lccc@{}}
\toprule
Change & $\Delta$ Seen [CI] & $\Delta$ New [CI] & $\Delta$ Konkle \\
\midrule
\multicolumn{4}{@{}l}{\emph{\ChildB}} \\
same-home negatives & \gainDiagSameHomeNegChildBSeen{}~\ciGainDiagSameHomeNegChildBSeen{} & \gainDiagSameHomeNegChildBNew{}~\ciGainDiagSameHomeNegChildBNew{} & \gainDiagSameHomeNegChildBKonkle{} \\
per-home centring & \gainDiagHomeCenteringChildBSeen{}~\ciGainDiagHomeCenteringChildBSeen{} & \gainDiagHomeCenteringChildBNew{}~\ciGainDiagHomeCenteringChildBNew{} & \gainDiagHomeCenteringChildBKonkle{} \\
whitening & \gainDiagWhiteningChildBSeen{}~\ciGainDiagWhiteningChildBSeen{} & \gainDiagWhiteningChildBNew{}~\ciGainDiagWhiteningChildBNew{} & \gainDiagWhiteningChildBKonkle{} \\
object crops & \gainDiagObjectCropsChildBSeen{}~\ciGainDiagObjectCropsChildBSeen{} & \gainDiagObjectCropsChildBNew{}~\ciGainDiagObjectCropsChildBNew{} & \gainDiagObjectCropsChildBKonkle{} \\
ridge map to web (ceiling) & \gainDiagLinearMapChildBSeen{}~\ciGainDiagLinearMapChildBSeen{} & \gainDiagLinearMapChildBNew{}~\ciGainDiagLinearMapChildBNew{} & \gainDiagLinearMapChildBKonkle{} \\
\midrule
\multicolumn{4}{@{}l}{\emph{\WebB}} \\
same-home negatives & \gainDiagSameHomeNegWebBSeen{}~\ciGainDiagSameHomeNegWebBSeen{} & \gainDiagSameHomeNegWebBNew{}~\ciGainDiagSameHomeNegWebBNew{} & \gainDiagSameHomeNegWebBKonkle{} \\
per-home centring & \gainDiagHomeCenteringWebBSeen{}~\ciGainDiagHomeCenteringWebBSeen{} & \gainDiagHomeCenteringWebBNew{}~\ciGainDiagHomeCenteringWebBNew{} & \gainDiagHomeCenteringWebBKonkle{} \\
whitening & \gainDiagWhiteningWebBSeen{}~\ciGainDiagWhiteningWebBSeen{} & \gainDiagWhiteningWebBNew{}~\ciGainDiagWhiteningWebBNew{} & \gainDiagWhiteningWebBKonkle{} \\
object crops & \gainDiagObjectCropsWebBSeen{}~\ciGainDiagObjectCropsWebBSeen{} & \gainDiagObjectCropsWebBNew{}~\ciGainDiagObjectCropsWebBNew{} & \gainDiagObjectCropsWebBKonkle{} \\
\bottomrule
\end{tabular}
\caption{\textbf{Readout-side remedies on a frozen encoder.} Paired differences (points) against the frozen \stdreadout (referential pairs) of the same encoder, 2 seeds, 95\% child-bootstrap intervals. Seen = \Seen (2AFC), New = \NewSplit (4AFC); $\Delta$ Konkle: change in accuracy on the 60 Konkle test categories (no interval). The ridge map to web features is a registered ceiling, not a remedy (it uses a web-trained encoder), and is defined for \ChildB only; the other four rows are the registered remedies.}
\label{tab:supp-readout}
\end{table}

%% file: supp/tables/zeroshot.tex
\begin{table}[t]
\centering\footnotesize\setlength{\tabcolsep}{4pt}
\begin{tabular}{@{}lrrrr@{}}
\toprule
Model & Seen 2AFC & Seen 4AFC\textsuperscript{b} & New 4AFC & Konkle \\
\midrule
\multicolumn{5}{@{}l}{\emph{Frozen, standard readout, all pairs (Table~\ref{tab:supp-ref})}} \\
\ChildB & \accStdChildBSeenTwoSc{} & \accStdChildBSeenFourSc{} & \accStdChildBNewFourSc{} & \accStdChildBKonkle{} \\
\ChildL & \accStdChildLSeenTwoSc{} & \accStdChildLSeenFourSc{} & \accStdChildLNewFourSc{} & \accStdChildLKonkle{} \\
\WebB & \accStdWebBSeenTwoSc{} & \accStdWebBSeenFourSc{} & \accStdWebBNewFourSc{} & \accStdWebBKonkle{} \\
\WebL & \accStdWebLSeenTwoSc{} & \accStdWebLSeenFourSc{} & \accStdWebLNewFourSc{} & \accStdWebLKonkle{} \\
\midrule
\multicolumn{5}{@{}l}{\emph{Zero-shot (image--text similarity, released model)}} \\
CLIP ViT-L/14 & \accTopZsClipSeenTwoSc{} & \accTopZsClipSeenFourSc{} & \accTopZsClipNewFourSc{} & \accKonkleZsClip{} \\
PE-Core-L\textsuperscript{c} & \accTopZsPeSeenTwoSc{} & \accTopZsPeSeenFourSc{} & \accTopZsPeNewFourSc{} & n/s \\
SigLIP~2 & \accTopZsSiglipSeenTwoSc{} & \accTopZsSiglipSeenFourSc{} & \accTopZsSiglipNewFourSc{} & n/s \\
\bottomrule
\end{tabular}
\caption{\textbf{Zero-shot reference models and frozen encoders on \SameHome and Konkle} (descriptive; accuracy \%, same-child foils on the capped test items; chance 50 for 2AFC and 25 for 4AFC).
Frozen encoder rows: mean of 2 seeds, as in Table~\ref{tab:supp-ref}. Zero-shot models are scored on the same trials without any training on our data and are not paired with an adapted arm.
Konkle, zero-shot: CLIP is at ceiling; n/s: not scored (S8).
\textsuperscript{b}Secondary version (estimated item precision \precSeenFour{} against \precSeenTwo{} for Seen 2AFC).
\textsuperscript{c}Community port of the weights, not checked against the official release.}
\label{tab:supp-zs}
\end{table}

%% file: supp/tables/ssl_acc.tex
\begin{table}[t]
\centering\footnotesize\setlength{\tabcolsep}{2.5pt}
\begin{tabular}{@{}lccc@{}}
\toprule
 & Seen 2AFC & New 4AFC & Konkle \\
\midrule
stock (no ref.\ loss) & \accSslStockStrongSeenTwoSc & \accSslStockStrongNewFourSc & \accKonkleSslStockStrong \\
$+$ referential loss & \accSslRefStrongSeenTwoSc & \accSslRefStrongNewFourSc & \accKonkleSslRefStrong \\
\quad ref.\ $-$ stock & \diffSslDOneStrongSeenTwoSc{}~\ciDiffSslDOneStrongSeenTwoSc & \diffSslDOneStrongNewFourSc{}~\ciDiffSslDOneStrongNewFourSc & \diffSslDOneStrongKonkle \\
stock, then LoRA & \accSslPostHocStockSeenTwoSc & \accSslPostHocStockNewFourSc & --- \\
$+$ larger weight\textsuperscript{a} & \accSslSensLargeStrongSeenTwoSc & \accSslSensLargeStrongNewFourSc & \accKonkleSslSensLargeStrong \\
\bottomrule
\end{tabular}
\caption{\textbf{Referential loss inside pretraining: accuracies} (frozen \strongreadout; ViT-S trained on the frame pool of S11; mean of two fork seeds; \ciLevelSslDOne\% child-bootstrap interval on the difference row; Konkle without interval).
The ViT-S design is only indirectly relevant to the ViT-B results. Registered reading: \emph{harmful}. The referential loss is added with its weight kept. Stock, then LoRA: stock adapted with LoRA in the registered \stdreadout configuration, then a fresh \strongreadout.
\textsuperscript{a}Referential loss with a larger weight; fork seed 0 only, no verdict; the stock reference of the sensitivity row in Table~\ref{tab:supp-ssl} is stock fork seed 0, not the two-seed mean listed here.}
\label{tab:supp-sslacc}
\end{table}